%% file: main.tex
\documentclass[10pt,twocolumn,letterpaper]{article}
\PassOptionsToPackage{table}{xcolor}
  \usepackage[pagenumbers]{cvpr}
\usepackage[T1]{fontenc}
\usepackage[utf8]{inputenc}
\usepackage{microtype}
\usepackage{graphicx}
\usepackage{amsmath,amssymb}
\usepackage{booktabs}
\usepackage{multirow}
\usepackage{float}
\usepackage{colortbl}
\usepackage{algorithm}
\usepackage[noend]{algpseudocode}

\definecolor{deep}{RGB}{74,55,145}
\definecolor{thinrule}{RGB}{200,190,228}
\definecolor{oursblue}{RGB}{237,232,250}
\definecolor{headtint}{RGB}{233,228,246}
\colorlet{rule}{deep}
\makeatletter
\def\cvprsection{\@startsection{section}{1}{\z@}{-10pt plus -2pt minus -2pt}{7pt}{\large\bf\color{deep}\nobreak}}
\def\cvprsubsection{\@startsection{subsection}{2}{\z@}{-8pt plus -2pt minus -2pt}{5pt}{\elvbf\color{deep}\nobreak}}
\makeatother
\AtBeginDocument{\let\plainparagraph\paragraph\renewcommand{\paragraph}[1]{\plainparagraph{\color{deep}#1}}}
\makeatletter
\renewcommand\paragraph{\@startsection{paragraph}{4}{\z@}{4pt plus 1.5pt minus 1pt}{-.6em}{\normalsize\bfseries}}
\makeatother
\newcommand{\tabstyle}{\renewcommand{\arraystretch}{1.14}\arrayrulecolor{rule}}
\newcommand{\toplinex}{\arrayrulecolor{rule}\specialrule{0.9pt}{0pt}{0pt}}
\newcommand{\botlinex}{\arrayrulecolor{rule}\specialrule{0.9pt}{0pt}{0pt}}
\newcommand{\midlinex}{\arrayrulecolor{rule}\specialrule{0.45pt}{0pt}{0pt}}
\newcommand{\thinlinex}{\arrayrulecolor{thinrule}\specialrule{0.4pt}{0pt}{0pt}\arrayrulecolor{rule}}
\newcommand{\hd}[1]{\textbf{\color{deep}#1}}
\newcommand{\rowtop}{\rule{0pt}{1.16em}}
\newcommand{\rowbot}{\rule[-.56em]{0pt}{.56em}}
\newcommand{\bandstrut}{\rule[-.44em]{0pt}{1.52em}}
\newcommand{\yes}{\textcolor{darkgreen}{\checkmark}}
\newcommand{\no}{\textcolor{lossred}{\boldmath$\times$}}
\newcommand{\open}{\textcolor{black!55}{$\circ$}}
\newcommand{\nodata}{\textcolor{black!40}{--}}

\definecolor{darkgreen}{RGB}{20,110,40}
\definecolor{lossred}{RGB}{176,30,40}
\newcommand{\best}[1]{\textbf{#1}}
\newcommand{\up}[1]{{\color{darkgreen}#1}}
\newcommand{\down}[1]{{\color{lossred}#1}}
\newcommand{\chg}[1]{{\footnotesize\color{darkgreen}#1}}
\newcommand{\chgdown}[1]{{\footnotesize\color{lossred}#1}}
\newcommand{\ci}[1]{{\scriptsize\color{black!60}[#1]}}

\newcommand{\keepheading}{\par\begingroup\dimen0=\pagegoal\advance\dimen0-\pagetotal\ifdim\dimen0<6\baselineskip\ifdim\pagegoal<\maxdimen\vfil\penalty-10000 \fi\fi\endgroup}

\newcommand{\pix}{$\pi^3$X}
\newcommand{\Rot}{\mathbf{R}}
\newcommand{\cen}{\mathbf{c}}
\newcommand{\pt}{\mathbf{X}}
\input{tables}

\definecolor{cvprblue}{RGB}{103,70,176}
\usepackage[pagebackref,breaklinks,colorlinks,allcolors=cvprblue]{hyperref}

\makeatletter
\AtBeginDocument{\def\theHALG@line{\thealgorithm.\arabic{ALG@line}}}
\DeclareRobustCommand\headinglink{\Hy@raisedlink{\hyper@anchorstart{\@currentHref}\hyper@anchorend}}
\AtBeginDocument{\let\plainrefstep\hyper@refstepcounter\let\plainseccnt\@seccntformat
  \def\hyper@refstepcounter#1{\ifcsname cvpr#1\endcsname\begingroup\let\Hy@raisedlink\@gobble\plainrefstep{#1}\endgroup\else\plainrefstep{#1}\fi}
  \def\@seccntformat#1{\protect\headinglink\plainseccnt{#1}}}
\makeatother

\definecolor{ink}{RGB}{30,25,51}
\newcommand{\titleraise}{6pt}
\newcommand{\titlename}{\vphantom{The Camera That Never Moved:}\smash{\raisebox{\titleraise}{\raisebox{-8.5pt}{\includegraphics{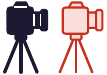}}\hspace{8pt}\fontsize{24}{24}\selectfont\color{ink}The Camera That {\color{cvprblue}Never Moved:}}}}
\title{\titlename\\{\color{ink}How Wrong Focal Lengths Create False Motion in Feed-Forward 3D Models}}
\author{Sammam Mahdi\textsuperscript{1,\textdagger}\qquad\quad Fariha Binta Salim\textsuperscript{1}\qquad\quad Xiaomin Lin\textsuperscript{2}\\
{\normalsize \textsuperscript{1}BRAC University, Dhaka, Bangladesh\qquad \textsuperscript{2}University of South Florida, Tampa, FL, USA}\\
{\small\ttfamily \{sammam.mahdi, fariha.binta.salim\}@g.bracu.ac.bd\qquad xlin2@usf.edu}\\
{\small \textsuperscript{\textdagger}Corresponding author.}}
\makeatletter
\patchcmd{\@maketitle}{\vskip .375in}{\vskip 10pt}{}{\ClassError{main}{title block of the template has changed}{}}
\patchcmd{\@maketitle}{\vspace*{24pt}}{\vspace*{12pt}}{}{\ClassError{main}{title block of the template has changed}{}}
\patchcmd{\@maketitle}{\vspace*{12pt}
   \end{center}}{\vspace*{0pt}
   \end{center}}{}{\ClassError{main}{title block of the template has changed}{}}
\makeatother

\usepackage{placeins}
\begin{document}
\maketitle
\begin{abstract}
\input{sec/0_abstract}
\end{abstract}
\input{sec/1_intro}
\input{sec/2_related}
\input{sec/3_geometry}
\input{sec/4_still}
\input{sec/5_focal}
\input{sec/6_cause}
\input{sec/7_repair}
\input{sec/8_discussion}
\input{sec/9_conclusion}
\label{endmain}\par
\input{sec/10_llm}
{
    \small
    \bibliographystyle{ieeenat_fullname}
    \bibliography{refs}
}
\input{sec/X_supp}
\end{document}

%% file: tables.tex
\newcommand{\TabStill}{%
  \tabstyle\renewcommand{\arraystretch}{1.08}
  \begin{tabular*}{\textwidth}{@{\hspace{3pt}\extracolsep{\fill}}llc>{\columncolor{oursblue}}cc>{\columncolor{oursblue}}cc>{\columncolor{oursblue}}cc>{\columncolor{oursblue}}c@{\hspace{3pt}}}
    \toplinex
    \rowtop  &  & \multicolumn{2}{c}{\hd{\pix{}}} & \multicolumn{2}{c}{\hd{VGGT}} & \multicolumn{2}{c}{\hd{DA3}} & \multicolumn{2}{c}{\hd{MapAnything}} \\
    \cmidrule[0.35pt](lr){3-4}\cmidrule[0.35pt](lr){5-6}\cmidrule[0.35pt](lr){7-8}\cmidrule[0.35pt](lr){9-10}
    \rowbot \hd{Camera} & \hd{Images} & \hd{Transl.} & \hd{$R^2$} & \hd{Transl.} & \hd{$R^2$} & \hd{Transl.} & \hd{$R^2$} & \hd{Transl.} & \hd{$R^2$} \\
    \midlinex
    \rowtop Zoom & digital zoom $1.95\times$, tripod & \hphantom{1.1}\llap{18} & \hphantom{96}\llap{96}\,\rlap{\ci{95, 98}}\hphantom{\ci{95, 98}} & \hphantom{1.0}\llap{4} & \hphantom{94}\llap{94}\,\rlap{\ci{91, 98}}\hphantom{\ci{15, 102}} & \hphantom{1.5}\llap{22} & \hphantom{80}\llap{80}\,\rlap{\ci{69, 92}}\hphantom{\ci{$-$2, 47}} & \hphantom{16.0}\llap{24} & \hphantom{93}\llap{93}\,\rlap{\ci{91, 96}}\hphantom{\ci{91, 96}} \\
     & zoom lens, $2\times$ & \hphantom{1.1}\llap{20} & \hphantom{96}\llap{74}\,\rlap{\ci{62, 84}}\hphantom{\ci{95, 98}} & \hphantom{1.0}\llap{3} & \hphantom{94}\llap{65}\,\rlap{\ci{15, 102}}\hphantom{\ci{15, 102}} & \hphantom{1.5}\llap{46} & \hphantom{80}\llap{60}\,\rlap{\ci{53, 66}}\hphantom{\ci{$-$2, 47}} & \hphantom{16.0}\llap{33} & \hphantom{93}\llap{55}\,\rlap{\ci{42, 65}}\hphantom{\ci{91, 96}} \\
    \thinlinex
    Rotation & tripod, $42^\circ$ FoV & \hphantom{1.1}\llap{1.1} & \hphantom{96}\llap{39}\,\rlap{\ci{31, 47}}\hphantom{\ci{95, 98}} & \hphantom{1.0}\llap{1.0} & \hphantom{94}\llap{35}\,\rlap{\ci{2, 78}}\hphantom{\ci{15, 102}} & \hphantom{1.5}\llap{1.5} & \hphantom{80}\llap{22}\,\rlap{\ci{$-$2, 47}}\hphantom{\ci{$-$2, 47}} & \hphantom{16.0}\llap{5.1} & \hphantom{93}\llap{68}\,\rlap{\ci{60, 78}}\hphantom{\ci{91, 96}} \\
     & tripod, $22^\circ$ FoV & \hphantom{1.1}\llap{1.7} & \hphantom{96}\llap{64}\,\rlap{\ci{38, 99}}\hphantom{\ci{95, 98}} & \hphantom{1.0}\llap{1.3} & \hphantom{94}\llap{41}\,\rlap{\ci{14, 79}}\hphantom{\ci{15, 102}} & \hphantom{1.5}\llap{4.2} & \hphantom{80}\llap{14}\,\rlap{\ci{$-$9, 40}}\hphantom{\ci{$-$2, 47}} & \hphantom{16.0}\llap{8.2} & \hphantom{93}\llap{69}\,\rlap{\ci{61, 77}}\hphantom{\ci{91, 96}} \\
    \rowbot  & views of one image, narrow FoV & \hphantom{1.1}\llap{4.8} & \hphantom{96}\llap{62}\,\rlap{\ci{40, 91}}\hphantom{\ci{95, 98}} & \hphantom{1.0}\llap{3.6} & \hphantom{94}\llap{71}\,\rlap{\ci{60, 86}}\hphantom{\ci{15, 102}} & \hphantom{1.5}\llap{8.2} & \hphantom{80}\llap{47}\,\rlap{\ci{29, 69}}\hphantom{\ci{$-$2, 47}} & \hphantom{16.0}\llap{16.0} & \hphantom{93}\llap{77}\,\rlap{\ci{68, 88}}\hphantom{\ci{91, 96}} \\
    \botlinex
  \end{tabular*}}

\newcommand{\TabWeight}{%
  \tabstyle\renewcommand{\arraystretch}{1.08}
  \begin{tabular*}{\columnwidth}{@{\hspace{3pt}\extracolsep{\fill}}lccccc@{\hspace{3pt}}}
    \toplinex
    \rowtop \hd{Rotation} & \hd{9.9$^\circ$} & \hd{5.0$^\circ$} & \hd{2.5$^\circ$} & \hd{1.3$^\circ$} & \hd{0.6$^\circ$} \\
    \rowbot $\sigma$ & 0.36\% & 0.52\% & 0.90\% & 1.66\% & 3.21\% \\
    \midlinex
    \rowtop \pix{} & \hphantom{89}\llap{89}\rlap{\,/\,\emph{88}}\hphantom{\,/\,\emph{88}} & \hphantom{77}\llap{77}\rlap{\,/\,\emph{77}}\hphantom{\,/\,\emph{77}} & \hphantom{58}\llap{58}\rlap{\,/\,\emph{55}}\hphantom{\,/\,\emph{55}} & \hphantom{33}\llap{33}\rlap{\,/\,\emph{29}}\hphantom{\,/\,\emph{29}} & \hphantom{12}\llap{12}\rlap{\,/\,\emph{11}}\hphantom{\,/\,\emph{11}} \\
    VGGT & \hphantom{89}\llap{72}\rlap{\,/\,\emph{78}}\hphantom{\,/\,\emph{88}} & \hphantom{77}\llap{64}\rlap{\,/\,\emph{64}}\hphantom{\,/\,\emph{77}} & \hphantom{58}\llap{51}\rlap{\,/\,\emph{41}}\hphantom{\,/\,\emph{55}} & \hphantom{33}\llap{28}\rlap{\,/\,\emph{18}}\hphantom{\,/\,\emph{29}} & \hphantom{12}\llap{10}\rlap{\,/\,\emph{6}}\hphantom{\,/\,\emph{11}} \\
    DA3 & \hphantom{89}\llap{70}\rlap{\,/\,\emph{70}}\hphantom{\,/\,\emph{88}} & \hphantom{77}\llap{53}\rlap{\,/\,\emph{52}}\hphantom{\,/\,\emph{77}} & \hphantom{58}\llap{33}\rlap{\,/\,\emph{29}}\hphantom{\,/\,\emph{55}} & \hphantom{33}\llap{15}\rlap{\,/\,\emph{12}}\hphantom{\,/\,\emph{29}} & \hphantom{12}\llap{4}\rlap{\,/\,\emph{4}}\hphantom{\,/\,\emph{11}} \\
    \rowbot MapAnything & \hphantom{89}\llap{13}\rlap{\,/\,\emph{10}}\hphantom{\,/\,\emph{88}} & \hphantom{77}\llap{5}\rlap{\,/\,\emph{5}}\hphantom{\,/\,\emph{77}} & \hphantom{58}\llap{1}\rlap{\,/\,\emph{2}}\hphantom{\,/\,\emph{55}} & \hphantom{33}\llap{0}\rlap{\,/\,\emph{0}}\hphantom{\,/\,\emph{29}} & \hphantom{12}\llap{0}\rlap{\,/\,\emph{0}}\hphantom{\,/\,\emph{11}} \\
    \botlinex
  \end{tabular*}}

\newcommand{\TabRepair}{%
  \tabstyle\renewcommand{\arraystretch}{1.08}
  \begin{tabular*}{\textwidth}{@{\hspace{3pt}\extracolsep{\fill}}lcc>{\columncolor{oursblue}}ccc@{\hspace{3pt}}}
    \toplinex
    \rowtop  & \hd{As} & \hd{Closed form} & \hd{Second pass} & \hd{Bundle adjustment} & \hd{Second pass +} \\
     & \hd{estimated} & \hd{(Eq.~\ref{eq:repair})} & \hd{(Alg.~\ref{alg:twice})} & \hd{(SIFT)} & \hd{bundle adjustment} \\
    \rowbot \emph{Requires} & -- & -- & \emph{second pass} & \emph{correspondences} & \emph{both} \\
    \midlinex
    \rowtop \pix{} & \hphantom{57.5}\llap{57.5} & \hphantom{60.7}\llap{60.7}\,\hphantom{\chg{$+$3.2}}\llap{\chg{$+$3.2}}\,\rlap{\ci{$+$1.7, $+$4.7}$^\ast$}\hphantom{\ci{$+$1.7, $+$4.7}} & \hphantom{66.2}\llap{66.2}\,\hphantom{\chg{$+$8.7}}\llap{\chg{$+$8.7}}\,\rlap{\ci{$+$7.2, $+$10.2}}\hphantom{\ci{$+$7.2, $+$10.2}} & \hphantom{66.8}\llap{66.8}\,\hphantom{\chg{$+$31.7}}\llap{\chg{$+$9.3}}\,\rlap{\ci{$+$7.3, $+$11.2}}\hphantom{\ci{$+$26.4, $+$36.9}} & \hphantom{\best{68.9}}\llap{\best{68.9}}\,\hphantom{\chg{$+$11.4}}\llap{\chg{$+$11.4}}\,\rlap{\ci{$+$9.6, $+$13.1}}\hphantom{\ci{$+$28.1, $+$38.0}} \\
    VGGT & \hphantom{57.5}\llap{57.8} & \hphantom{60.7}\llap{60.7}\,\hphantom{\chg{$+$3.2}}\llap{\chg{$+$2.9}}\,\rlap{\ci{$+$1.4, $+$4.5}}\hphantom{\ci{$+$1.7, $+$4.7}} & \nodata & \hphantom{66.8}\llap{\best{65.6}}\,\hphantom{\chg{$+$31.7}}\llap{\chg{$+$7.8}}\,\rlap{\ci{$+$5.2, $+$10.4}}\hphantom{\ci{$+$26.4, $+$36.9}} & \nodata \\
    DA3 & \hphantom{57.5}\llap{58.1} & \hphantom{60.7}\llap{56.7}\,\hphantom{\chg{$+$3.2}}\llap{\chgdown{$-$1.3}}\,\rlap{\ci{$-$1.9, $-$0.8}}\hphantom{\ci{$+$1.7, $+$4.7}} & \nodata & \hphantom{66.8}\llap{\best{65.6}}\,\hphantom{\chg{$+$31.7}}\llap{\chg{$+$7.5}}\,\rlap{\ci{$+$5.3, $+$9.6}}\hphantom{\ci{$+$26.4, $+$36.9}} & \nodata \\
    \rowbot MapAnything & \hphantom{57.5}\llap{25.0} & \hphantom{60.7}\llap{27.8}\,\hphantom{\chg{$+$3.2}}\llap{\chg{$+$2.8}}\,\rlap{\ci{$+$1.7, $+$3.9}}\hphantom{\ci{$+$1.7, $+$4.7}} & \hphantom{66.2}\llap{32.2}\,\hphantom{\chg{$+$8.7}}\llap{\chg{$+$7.2}}\,\rlap{\ci{$+$5.5, $+$8.9}}\hphantom{\ci{$+$7.2, $+$10.2}} & \hphantom{66.8}\llap{56.7}\,\hphantom{\chg{$+$31.7}}\llap{\chg{$+$31.7}}\,\rlap{\ci{$+$26.4, $+$36.9}}\hphantom{\ci{$+$26.4, $+$36.9}} & \hphantom{\best{68.9}}\llap{\best{58.1}}\,\hphantom{\chg{$+$11.4}}\llap{\chg{$+$33.0}}\,\rlap{\ci{$+$28.1, $+$38.0}}\hphantom{\ci{$+$28.1, $+$38.0}} \\
    \botlinex
  \end{tabular*}}

%% file: sec/0_abstract.tex
When a camera on a tripod zooms in, a feed-forward 3D model estimates that the camera moved forward.
Such models predict camera poses, depth maps and focal lengths from a few images in a single forward pass, but when a pose is wrong, its cause usually remains unknown.
We show that an incorrect focal length explains most of the false translation of a static camera under zoom, and part of its pose error under rotation.
The reason is geometric: with a wrong focal length, the images of a static camera are consistent only with a camera that moves.
This false motion follows from the depth and the focal lengths that the same model estimates, so it can be predicted without any fitted parameter.
On real tripod images with a 1.95$\times$ digital zoom, the prediction explains 80 to 96\% of the squared translation error of VGGT, \pix{}, DA3 and MapAnything, and with an optical zoom lens 55 to 74\%.
For moving cameras that look at one point, the estimated focal lengths predict 73 to 90\% of the squared position error.
The relation is causal: when we change the input focal length of one image by 3\%, \pix{} and MapAnything move this camera as predicted.
The focal length error in turn has a systematic origin: in three of the models, the estimate is a weighted combination of single-view and multi-view cues, and the weight follows how well the images constrain the focal length.
The same geometry finally gives a correction without ground truth, because images from one lens share one focal length.
With the mean of its own estimates as input to a second forward pass, \pix{} gains 8.7 and MapAnything 7.2 points of pose AUC@5$^\circ$ on 602 real image sets, and 7.2 and 4.7 points on 742 held-out sets.

%% file: sec/1_intro.tex
\section{Introduction}
\label{sec:intro}

\begin{figure}[t]
\centering
\includegraphics[width=\columnwidth]{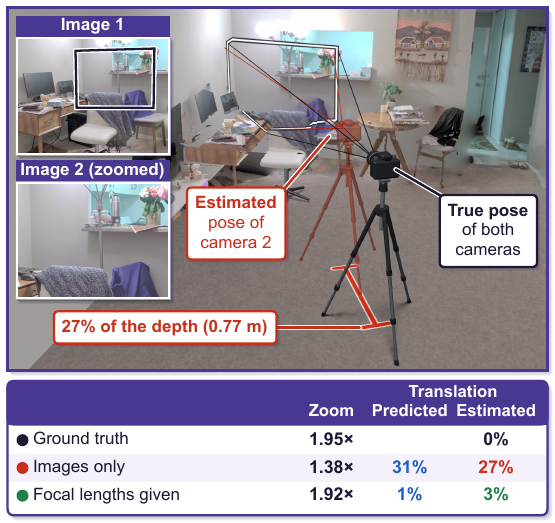}
\caption{\textbf{A zoom is estimated as a forward translation.} \pix{} places the second camera (red) 27\% of the scene depth ahead of the first, although the tripod did not move. From the model's own depth and focal lengths we predict 31\%. The room is a laser scan \citep{diode}, in which the tripod and missing parts are drawn.}
\label{fig:teaser}
\end{figure}

When a camera on a tripod takes an image, zooms in and takes another one, only its focal length changes.
A feed-forward 3D model that receives these two images nevertheless estimates that the camera moved forward (Figure~\ref{fig:teaser}).
The false motion is large: for a lens that zooms from 24 to 50\,mm, \pix{} \citep{pi3} estimates on average a translation of 23\% of the scene depth, and DA3 \citep{da3} one of 56\% (Table~\ref{tab:s:zoomfactor}).

From a few images, such models provide depth, focal length and camera pose in a single forward pass, either directly or in the form of point maps and viewing rays \citep{dust3r,vggt,pi3,da3,mapanything}.
Images with different focal lengths are a common input, because phones switch between lenses, and in one study 7 to 32\% of 5{,}000 phone images were digitally zoomed \citep{zoomdepth2}.
If a model misinterprets such a zoom, the wrong pose gives no indication of its cause, but the error has a structure: it grows with the part of the zoom that the estimated focal lengths miss.
VGGT \citep{vggt}, which recovers 93\% of a zoom, moves the camera by 4\% of the depth, whereas \pix{}, which recovers 66\%, moves it by 18\% (Table~\ref{tab:s:zoom}).

An incorrect focal length explains this structure (Section~\ref{sec:geometry}).
A longer focal length magnifies the image, and so does a camera that moves closer, so the part of a zoom that is missing in the estimated focal lengths must appear as a forward translation.
A rotation behaves similarly: interpreted with a wrong focal length, it requires a different angle and, in front of a flat scene, a lateral translation.
The size of these false motions follows from the scene depth and the focal lengths, which the model estimates itself, so its pose errors can be predicted from its own outputs.

While the underlying geometry is classical, our finding is that feed-forward models follow it with their own depth and focal lengths, closely enough that individual pose errors and the response to a changed focal length can be predicted, and that the poses can be corrected without ground truth.

\paragraph{Contributions.}
\begin{enumerate}
\item \textbf{False motion follows from the wrong focal length.} One equation without free parameters explains most of the squared translation error of four models under zoom and part of it under rotation (Table~\ref{tab:still}). For moving cameras that look at one point, the estimated focal lengths predict 73 to 90\% of the squared position error (Section~\ref{sec:moving}).
\item \textbf{Origin of the focal length error.} In \pix{}, VGGT and DA3 the estimated focal length is a weighted mean of a single-view and a multi-view cue, and one parameter per model predicts the weight from how well the images constrain the focal length (Table~\ref{tab:weight}). For moving cameras, all four rely strongly on the single-view cue (Section~\ref{sec:information}).
\item \textbf{An intervention on the focal length.} When we change only the input focal length of one image, by 3\%, \pix{} and MapAnything move this camera as predicted and hardly any other. Over all interventions, the equation explains 77 to 89\% of the squared change in position, for static and for moving cameras (Section~\ref{sec:cause}, Tables~\ref{tab:s:response} and~\ref{tab:s:responsemoving}).
\item \textbf{A correction without ground truth.} A shared focal length for all images of a lens improves the poses of three models in closed form (Section~\ref{sec:repair}, Table~\ref{tab:repair}). As input to a second pass, it improves the two models that accept focal lengths by 4.7 to 8.7 points of pose AUC@5$^\circ$, also on 742 held-out sets (Table~\ref{tab:s:heldout}).
\end{enumerate}

%% file: sec/2_related.tex
\section{Related work}
\label{sec:related}

\paragraph{Feed-forward 3D models.}
DUSt3R \citep{dust3r} and MASt3R \citep{mast3r} reconstruct a scene from pairs of images, and VGGT \citep{vggt}, \pix{} \citep{pi3}, Depth Anything~3 \citep{da3}, MapAnything \citep{mapanything} and Fast3R \citep{fast3r} process many images at once.
\citet{d4rt} note that many such models ``do not support changing camera intrinsics within a video'', but give no measurement.
We measure and explain what these models then estimate.

\paragraph{Cues used by these models.}
A single image already suggests a depth, and when this depth disagrees with the parallax between the images, the models keep it and change the camera pose instead \citep{pictureparallax,pictorialbias,parallaxblind}.
For a camera that orbits a scene, \citet{pictorialbias} derive the resulting errors of baseline and rotation.
These works study an incorrect \emph{depth} with moving cameras, whereas we study an incorrect \emph{focal length}, first with static cameras, for which an incorrect depth alone causes no pose error; one equation contains both effects (Section~\ref{sec:equation}).
Inside the models, image correspondences emerge in the middle layers of VGGT \citep{wherepose,deepblocks}, probes suggest that DUSt3R largely encodes depth and intrinsics of an image before the images interact \citep{insidedust3r}, and the features of VGGT and $\pi^3$ reveal a failed pose better than their outputs \citep{vggtknow}.

\paragraph{Zoom and forward motion.}
That a change of focal length is difficult to separate from a translation along the optical axis is a classical ambiguity \citep{cheong2004}, and the camera motions that leave the focal length undetermined are known \citep{kahl2000}.
For a learned pose model, \citet{reloc3r} show two image pairs with a 3 to 4$\times$ zoom for which the estimated translation is inaccurate.
Many metric depth models place the scene too close when a single image is zoomed, and much of this depth error has been traced to the focal length that the model itself estimates \citep{zoomdepth,zoomdepth2}.
We show that the same shortfall causes a \emph{pose} error, the false motion of a static camera, which we predict and remove.
By contrast, if all images are cropped around their centre alike, the poses barely change \citep{cropcamera}.

\paragraph{Shared intrinsics and second passes.}
Reconstruction pipelines commonly use one focal length for all images of a camera, which they take from the first image \citep{fast3r}, optimise jointly \citep{mast3rsfm,keystone}, or set to the median while the relative poses are kept \citep{globalsfm}.
We show which pose error this sharing removes, and correct the estimated poses for it without image correspondences.
Our second pass is related to models that are run again on their own poses and point maps \citep{geopilot} or on a coarse depth map \citep{pow3r}, and to models that are trained to use their own field of view or viewing rays \citep{loft,grace}.
We instead feed back a single number through an existing input.

%% file: sec/3_geometry.tex
\section{From focal length error to false motion}
\label{sec:geometry}

\subsection{Setup and notation}
\label{sec:notation}

A model receives images $1, 2, \dots, n$ of one scene and predicts for each image $j$ a depth map $\hat Z_j$, a focal length $\hat f_j$ in pixels, and a camera pose with rotation $\hat{\Rot}_j$ and position $\hat{\cen}_j$ relative to camera~1.
A hat denotes an estimate of the model, and symbols without a hat denote true values.
Pixel coordinates $(x,y)$ are relative to the principal point, and lengths to the scene depth, the median depth of image~1.

A point $(X, Y, Z)$ in the camera frame projects to
\begin{equation}
x = f\,\frac{X}{Z}, \qquad y = f\,\frac{Y}{Z}.
\label{eq:pinhole}
\end{equation}
Both a longer focal length $f$ and a smaller depth $Z$ therefore magnify the image, which links focal length and pose.

\subsection{Zoom and forward translation}
\label{sec:zoom}

When a static camera increases its focal length by the factor $s = f_2/f_1$, the image is magnified by the same factor, $x_2 = s\,x_1$ (Eq.~\ref{eq:pinhole}).
If the model underestimates the zoom, $\hat s = \hat f_2/\hat f_1 < s$, the remaining magnification must come from the camera pose.
A forward translation by $t$ magnifies the image of a point at depth $Z$ by $Z/(Z-t)$, and both factors together must give the observed magnification:
\begin{equation}
\underbrace{\;s\;}_{\substack{\text{true}\\ \text{zoom}}}
\;=\;
\underbrace{\;\hat s\;}_{\substack{\text{estimated}\\ \text{zoom}}}
\;\cdot\;
\underbrace{\frac{Z}{Z-t}}_{\substack{\text{forward}\\ \text{translation}}} .
\label{eq:balance}
\end{equation}
Solving for the translation gives
\begin{equation}
t = \Big(1 - \frac{\hat s}{s}\Big)\,Z .
\label{eq:step}
\end{equation}
For example, \pix{} recovers on average 66\% of a $1.95\times$ zoom on a log scale, so $\hat s = 1.95^{0.66} = 1.55$.
Eq.~\ref{eq:step} then predicts 20\% of the depth, close to the estimated 18\% (Table~\ref{tab:s:zoom}).

\subsection{Rotation and lateral translation}
\label{sec:rotation}

A wrong focal length also matters when the true focal length is constant and the camera rotates.
For a small rotation $\theta$ about the vertical axis, a point $(x,y)$ moves to first order by
\begin{equation}
\Delta x = \underbrace{f\,\theta}_{\text{uniform shift}} + \underbrace{\frac{x^2}{f}\,\theta}_{\text{perspective}},
\qquad
\Delta y = \frac{x\,y}{f}\,\theta .
\label{eq:turn}
\end{equation}
The first term is a uniform shift that contains only the product $f\theta$, so a longer focal length with a smaller angle gives the same shift.
Only the small perspective term, which grows towards the image borders, separates the two.

A model that estimates $\hat f$ has to explain the same image motion with this value.
It can combine a different angle $\hat\theta$ with a lateral translation $t$, which moves the points of a fronto-parallel plane at depth $Z$ by $\hat f\,t/Z$:
\begin{equation}
\underbrace{\Big(\hat f + \frac{x^2}{\hat f}\Big)\hat\theta}_{\text{estimated rotation}}
+ \underbrace{\hat f\,\frac{t}{Z}}_{\text{lateral translation}}
= \underbrace{\Big(f + \frac{x^2}{f}\Big)\theta}_{\text{true rotation}} .
\label{eq:turnbalance}
\end{equation}
Since this must hold for every $x$, the terms in $x^2$ determine the angle, and the remaining terms the translation:
\begin{equation}
\hat\theta = \frac{\hat f}{f}\,\theta,
\qquad
t = \Big(\frac{f}{\hat f} - \frac{\hat f}{f}\Big)\,\theta\,Z .
\label{eq:slide}
\end{equation}
In front of a plane, a different angle and a lateral translation thus compensate a focal length error completely.
With depth variation they cannot, because a translation moves near points further than distant ones.
The false translation then shrinks with the relative depth variation (closed form in Supplementary~\ref{supp:flat}), and the error remains in the rotation.

\subsection{Predicting the estimated pose}
\label{sec:prediction}

\begin{figure*}[t]
\centering
\includegraphics[width=\textwidth]{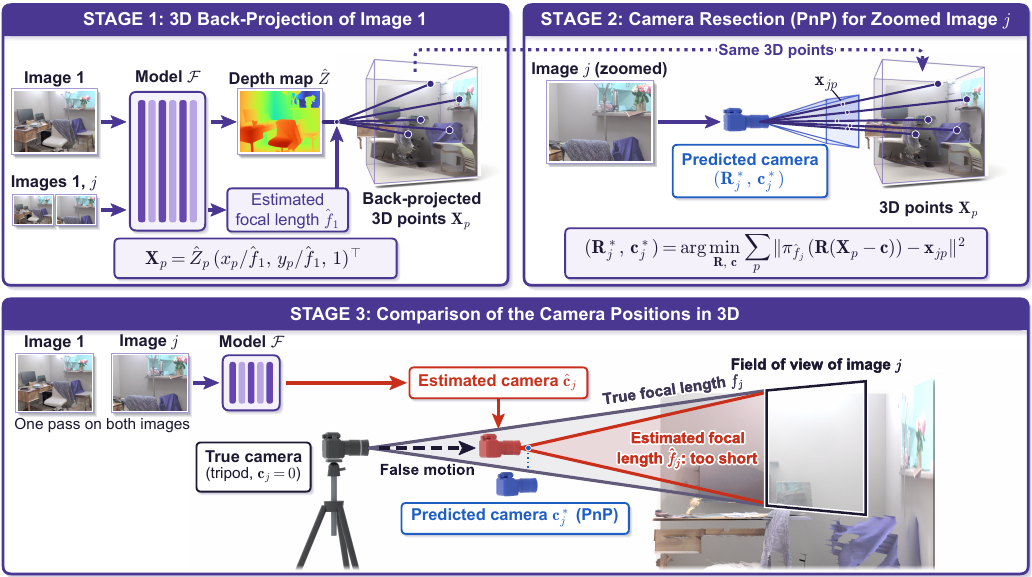}
\caption{\textbf{Predicting the camera pose of a model from its own estimates.} \textbf{Stage~1:} the depth map (from image~1 alone) and the focal length (from all images) back-project each pixel $p$ to a 3D point $\pt_p$ (Eq.~\ref{eq:lift}). \textbf{Stage~2:} resection at the estimated focal length $\hat f_j$ gives the predicted camera (blue, Eq.~\ref{eq:resection}). \textbf{Stage~3:} we compare it with the camera that the model estimates (red). For clarity, the blue camera is drawn below its actual position (dot).}
\label{fig:test}
\end{figure*}

For real scenes we replace the plane by the depth map of the model itself and solve for the pose numerically (Figure~\ref{fig:test}).
The model first processes image~1 \emph{alone}, so its depth map $\hat Z$ cannot depend on the other images.
Each pixel $p$ of image~1 is then back-projected with this depth and with the focal length $\hat f_1$ that the model estimates from all images:
\begin{equation}
\pt_p = \hat Z_p \,\Big(\frac{x_p}{\hat f_1},\; \frac{y_p}{\hat f_1},\; 1\Big)^{\!\top} .
\label{eq:lift}
\end{equation}
The predicted pose is the one that minimises the reprojection error of these points in image~$j$:
\begin{equation}
(\Rot^*_j, \cen^*_j) = \arg\min_{\Rot,\,\cen}\; \sum_p \big\| \pi_{\hat f_j}\!\big(\Rot\,(\pt_p - \cen)\big) - \mathbf{x}_{jp} \big\|^2 .
\label{eq:resection}
\end{equation}
Here $\pi_{\hat f_j}$ is the projection of Eq.~\ref{eq:pinhole} with the focal length that the model estimates for image~$j$, and $\mathbf{x}_{jp}$ is the true correspondence of pixel $p$ in image~$j$.
This is camera resection, or Perspective-n-Point (PnP), and a star denotes our prediction.
\emph{No quantity in it is fitted to the estimated poses.}

We compare predicted and estimated positions over all images of a test by the uncentred coefficient of determination
\begin{equation}
R^2 = 1 - \frac{\sum_j \|\hat{\cen}_j - \cen^*_j\|^2}{\sum_j \|\hat{\cen}_j\|^2} .
\label{eq:share}
\end{equation}
For a static camera the true translation is zero, so $\hat{\cen}_j$ is the translation error.
At $R^2=100\%$ the error is fully predicted, and at $R^2=0$ assuming no error would be as good.

\subsection{Linearisation and its consequences}
\label{sec:equation}

For small errors Eq.~\ref{eq:resection} becomes linear, which separates the causes of a pose error.
Let $e_j = \log(\hat f_j/f_j)$ be the focal length error of image~$j$, and let $\mathbf{z}$ be the relative error of the depth map.
The rotation and position errors of camera~$j$ are
\begin{equation}
\begin{pmatrix}\delta\boldsymbol{\omega}_j\\ \delta\cen_j\end{pmatrix}
=
\underbrace{\mathbf{A}_j\, e_1}_{\substack{\text{shared}\\ \text{focal error}}}
+
\underbrace{\mathbf{B}_j\,(e_j - e_1)}_{\substack{\text{individual}\\ \text{focal error}}}
+
\underbrace{\mathbf{C}_j\,\mathbf{z}}_{\substack{\text{depth}\\ \text{error}}} ,
\label{eq:law}
\end{equation}
where $\mathbf{A}_j$, $\mathbf{B}_j$ and $\mathbf{C}_j$ follow from the scene and the true pose (Supplementary~\ref{supp:law}).
For a camera that orbits a scene with large depth variation, the last term reproduces the formula of \citet{pictorialbias} for an incorrect depth (Supplementary~\ref{supp:orbit}).
Two consequences matter for this paper.

\emph{First}, $\mathbf{C}_j = 0$ for a static camera: an error of the depth map, however large, cannot cause a false motion by itself, so static cameras isolate the effect of the focal length.

\emph{Second}, consistent focal lengths matter more than correct ones.
At a field of view (FoV) of 42$^\circ$ and typical depth variation, a difference of 1\% between two images moves the camera by 0.9\% of the depth, whereas a shared error of 1\% moves it by only 0.01\% and rotates it by 0.04$^\circ$ after a rotation of 5$^\circ$.

%% file: sec/4_still.tex
\section{Predicting the pose errors}
\label{sec:still}

\subsection{Experimental setup}
\label{sec:setup}

\paragraph{Models.}
We evaluate VGGT, \pix{}, DA3 (Large) and MapAnything with their released weights, frozen, on images of $518\times392$ pixels.
\pix{} extends $\pi^3$, which was initialised from VGGT \citep{pi3}, so we count the two as one model family.

\paragraph{Evaluation.}
In Sections~\ref{sec:zoomresults} to~\ref{sec:controls} the camera is static, so the true translation is zero, and the true correspondences $\mathbf{x}_{jp}$ follow from a homography, without depth.
Metrics and criteria were fixed before the evaluation, and Table~\ref{tab:s:criteria} shows which criteria each model met.
Intervals are 95\% jackknife intervals over scenes (scans for DIODE).
No model lists our datasets among its training data (Supplementary~\ref{supp:data}).

\subsection{Zoom}
\label{sec:zoomresults}

\begin{table*}[t]
\centering
\small
\setlength{\tabcolsep}{4.6pt}
\TabStill
\caption{\textbf{False motion of static cameras.} \emph{Transl.}: estimated translation in \% of the scene depth (zoom: mean forward translation; rotation: RMS); the true value is zero. $R^2$: share of the squared translation error in \% that is predicted from the model's own depth and focal lengths (Eqs.~\ref{eq:resection} and~\ref{eq:share}), with 95\% intervals. The rows contain 414 and 82 image pairs, and 480, 822 and 1{,}782 sets of four images.}
\label{tab:still}
\end{table*}

\begin{figure*}[t]
\centering
\includegraphics[width=\textwidth]{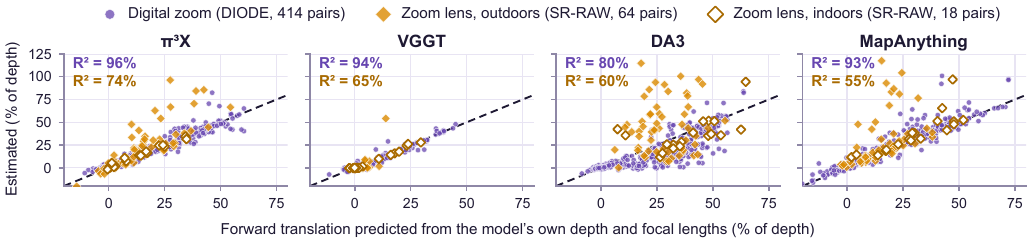}
\caption{\textbf{Predicted and estimated false forward motion under zoom.} Each point is one image pair, and the true translation is zero. On the dashed line, the estimate equals the prediction. $R^2$ as in Table~\ref{tab:still}; 11 of 1{,}984 points lie outside the axes.}
\label{fig:zoom}
\end{figure*}

\paragraph{Protocol.}
For digital zoom we use 414 image pairs from 18 scans (6 scenes) of DIODE \citep{diode}, captured from a tripod.
The second image is a crop of another exposure at full resolution, so its focal length is 1.95 times longer, as in the lossless zoom of a phone.
For optical zoom we use 82 pairs from 41 scenes of SR-RAW \citep{zoomtolearn}, in which a lens zooms from 24 to 50 or 35 to 70\,mm (Supplementary~\ref{supp:zoom}).

\paragraph{False motion.}
All four models estimate a translation that did not occur (Table~\ref{tab:still}): under digital zoom the camera moves forward by 4\% (VGGT) to 24\% (MapAnything) of the scene depth, and under optical zoom by 3\% (VGGT) to 46\% (DA3).
If the order of the two images is reversed, the camera moves backward, as the geometry requires (Table~\ref{tab:s:zoomsplit}).
The false motion grows with the zoom factor, for \pix{} from 1.6\% of the depth at $1.25\times$ to 62.8\% at $3\times$, and practically vanishes for two identical images (Table~\ref{tab:s:zoomfactor}).
In \pix{}, VGGT and DA3 a zoom lens causes the same false motion as a digital zoom of the same scene (correlation over the scenes 0.97 to 0.98), whereas MapAnything moves further with the lens.

\paragraph{Prediction.}
The size of this false motion follows from the model's own estimates.
On the tripod images the prediction explains 80 to 96\% of the squared translation error (Figure~\ref{fig:zoom}), and where the estimated translation exceeds 1\% of the depth, it also gives the direction, with a median deviation of only 7 to 12$^\circ$.
With the optical zoom lens it explains 55 to 74\%: it is accurate indoors (83 to 96\%) and less so outdoors, where \pix{}, DA3 and MapAnything move further than predicted (47 to 72\%) and VGGT hardly moves (Supplementary~\ref{supp:zoom}).
The translation supplies the magnification that the focal lengths miss (Eq.~\ref{eq:balance}, Figure~\ref{fig:s:balance}): indoors, the zoom estimated by \pix{} accounts in the median for only 34\% of the observed magnification on a log scale, but zoom and translation together for 99\% (Table~\ref{tab:s:magnification}).

\paragraph{True focal lengths as input.}
If the focal lengths cause the false motion, it should disappear when they are correct.
With the true focal lengths as input, the error of \pix{} and MapAnything falls to 9\% and 33\% under digital zoom, and to 6\% and 16\% under optical zoom (Table~\ref{tab:s:zoom}).

\subsection{Rotation}
\label{sec:rotresults}

\paragraph{Protocol.}
On the tripod images of DIODE we form 480 sets of four images with a FoV of 42$^\circ$, and 822 sets with a FoV of 22$^\circ$, cropped as a longer lens would show them.
We also render 1{,}782 sets as views of one image, with a FoV of 26$^\circ$ or 17.5$^\circ$, from 99 images of 11 ETH3D scenes \citep{eth3d}; this is exact, as a rotation causes no parallax (Supplementary~\ref{supp:rotation}).

\paragraph{Result.}
At a FoV of 42$^\circ$ the false translation is small, 1.0 to 5.1\% of the depth, and the prediction explains 68\% of its square for MapAnything, 39\% for \pix{} and 35\% for VGGT, while for DA3 the interval includes zero (Table~\ref{tab:still}).
In the views of one image, whose FoV is narrow, all four models move the camera further, by 3.6 to 16.0\%, and the prediction explains 47 to 77\%.
Only for DA3 does a flat scene with one fitted scale factor explain this motion better than the model's own depth (Supplementary~\ref{supp:rotation}).

\paragraph{Narrow field of view.}
The false motion grows because a narrow FoV contains little perspective, so that the images hardly constrain the focal length: on the tripod, the models estimate only 57 to 93\% of its true value at 22$^\circ$ (Table~\ref{tab:s:focalshare}).
As Eq.~\ref{eq:slide} predicts, the estimated rotation is wrong as well, and its error grows from 0.46--2.27$^\circ$ (RMS) at 42$^\circ$ to 0.91--3.06$^\circ$ at 22$^\circ$.
For \pix{}, VGGT and MapAnything the prediction explains 66 to 84\% of the squared rotation error and 41 to 69\% of the squared translation error, whereas for DA3 it explains neither (Supplementary~\ref{supp:rotation}).
With the true focal length as input, the false motion of \pix{} and MapAnything shrinks to 16--46\% in all tests (Table~\ref{tab:s:rotation}).

\paragraph{Shared and individual errors.}
As Eq.~\ref{eq:law} predicts, most of this lateral translation and part of the rotation error come from the focal length error that all images share: without it, only 30 to 46\% and 33 to 68\% remain in the four models.
The individual differences cause forward translation instead, clearly in \pix{} and MapAnything (Supplementary~\ref{supp:twoerrors}).

\paragraph{Consistency of pose, depth and focal length.}
If an estimated pose is the correct solution for an incorrect focal length, it must fit the images better than the true pose does.
We test this with the reprojection error at the model's own depth and focal length.
At a FoV of 22$^\circ$ the error of the estimated poses is only 19 to 37\% of that of the true poses in all four models, including DA3, which divides the image motion differently between rotation and translation.
Likewise, the focal length that fits these poses best is the estimated one, not the true one (slope 0.92 to 1.00, Supplementary~\ref{supp:consistent}).

\subsection{Contribution of the depth map}
\label{sec:controls}

A control with the depth map of another image separates the roles of depth and focal length.
Under digital zoom the focal lengths carry most of the effect, since the prediction still explains 71 to 91\% with this other depth (Table~\ref{tab:s:zoomfit}).
The model's own depth nevertheless adds information: where the two predictions differ, the estimated camera is closer to the one from its own depth in 64 to 76\% of the cases (chance: 50\%, $p<.001$).
Under rotation at a narrow FoV it is 65 to 81\% ($p<.001$), whereas at 42$^\circ$ and with the zoom lens the comparison is clear only for MapAnything (Table~\ref{tab:s:closer}).
Crops with less depth variation also cause more false translation, as Section~\ref{sec:rotation} predicts (Supplementary~\ref{supp:depth}).

\subsection{Moving cameras}
\label{sec:moving}

\paragraph{Protocol.}
The same relation can be tested when the camera really moves.
We use 101 sets of four images from ten ETH3D scenes, each with a FoV of 42$^\circ$ and of 22$^\circ$, in which the cameras look at one point of the scene with 3 to 35$^\circ$ between their viewing directions.
Because of the parallax, the images now also determine the depth, so the prediction is a bundle adjustment on the true correspondences with free depth and the focal lengths fixed to the model's estimates.

\paragraph{Result.}
In all four models, the estimated focal lengths predict 73 to 90\% of the squared position error at 42$^\circ$ and 73 to 87\% at 22$^\circ$, whereas the focal lengths of another set predict at most 39\%.
As for static cameras, the estimated poses fit the images better than the true ones (Supplementary~\ref{supp:moving}).
On other camera paths, the focal lengths predict less (Section~\ref{sec:discussion}).

%% file: sec/5_focal.tex
\section{Origin of the focal length error}
\label{sec:focal}

Since the pose errors follow from the focal length errors, we now examine where the latter come from.

\subsection{Image sets with conflicting cues}
\label{sec:conflict}

A model can infer the focal length from two sources.
The \emph{single-view cue} is the appearance of one image: a wide-angle image of a room looks different from a telephoto image.
The \emph{multi-view cue} is the image motion: when a camera rotates, the perspective term in Eq.~\ref{eq:turn} depends on the focal length.
In ordinary images both cues agree and cannot be separated, so we construct sets in which they conflict.
Image~1 is a real image with focal length $F$, and the others are views of a camera that rotates about its centre and has the focal length $0.8F$ or $1.25F$.
Image~1 is identical in both sets, so only the other images can change its estimated focal length.
We define the \emph{multi-view weight} as the change of this estimate relative to the change of the focal length in the other images:
\begin{equation}
w = \frac{\log \hat f_1^{\,(1.25F)} - \log \hat f_1^{\,(0.8F)}}{\log 1.25F - \log 0.8F} .
\label{eq:weight}
\end{equation}
A model with $w=1$ relies on the multi-view cue only, and a model with $w=0$ on the single-view cue only.

\subsection{Weighted cue combination}
\label{sec:mix}

In \pix{}, VGGT and DA3 the estimated focal length is well described by a weighted mean on a log scale,
\begin{equation}
\log \hat f = \underbrace{w\,\log f_{\text{multi}}}_{\text{multi-view cue}} + \underbrace{(1-w)\,\log f_{\text{single}}}_{\text{single-view cue}} ,
\label{eq:mix}
\end{equation}
where $f_{\text{single}}$ is the focal length that the model estimates from the image alone.
On 132 images from 11 ETH3D scenes the multi-view weight is 78\% (\pix{}), 65\% (VGGT) and 55\% (DA3), and the single-view weight is 18, 32 and 33\% (Table~\ref{tab:s:cues}).
The multi-view cue helps: three rotated views reduce the error of $\hat f$ from 9.3--16.4\% to 2.5--6.3\% (Table~\ref{tab:s:focalviews}).

\paragraph{Differences between the models.}
MapAnything behaves differently: its multi-view weight is only 5\%, so its estimate follows the single-view cue.
Its false motion in these views is nevertheless explained by the same equation (85\%, Table~\ref{tab:s:rotation}) and is the largest of the four, so the effect on the pose does not depend on the origin of the focal length error.
The weight also depends on the size of a model: in DA3 it grows from 10\% (Small) to 46\% (Base) and 70\% (Large) at a rotation of 10$^\circ$ (Supplementary~\ref{supp:versions}).

\subsection{The weight follows the available information}
\label{sec:information}

\begin{table}[t]
\centering
\small
\setlength{\tabcolsep}{5pt}
\TabWeight
\caption{\textbf{Multi-view weight for decreasing rotation.} $w$ in \%, measured on 66 images\,/\,\emph{predicted} by Eq.~\ref{eq:fusion} from one parameter per model, determined beforehand at 5.0$^\circ$ in a separate experiment (for MapAnything afterwards). $\sigma$: Cram\'er--Rao bound of the focal length.}
\label{tab:weight}
\end{table}

A small rotation hardly constrains the focal length, so a model that combines its cues well should then rely more on the single image.
We quantify the constraint by the Cram\'er--Rao bound $\sigma$, the smallest standard error with which 150 correspondences with half a pixel of noise determine the focal length; it grows from 0.36\% at a rotation of 10$^\circ$ to 3.21\% at 0.6$^\circ$.
The optimal combination of two independent estimates with standard errors $\sigma$ and $a$ is inverse-variance weighting \citep{ernst}, with the weight
\begin{equation}
w = \frac{1}{1 + \sigma^2/a^2} .
\label{eq:fusion}
\end{equation}
We determine the one parameter $a$ of each of the three models at a single rotation.
Eq.~\ref{eq:fusion} then predicts the weight in seven other conditions, three of them with an additional roll, with a mean error of 2 (\pix{}), 6 (VGGT) and 2 (DA3) percentage points, while the measured weight falls from 70--89\% at 10$^\circ$ to 4--12\% at 0.6$^\circ$ (Table~\ref{tab:weight}, Figure~\ref{fig:s:weight}).
A rule based on the magnitude of the image motion instead has an error of 14 to 18 points.
The models are not optimal, however, because the weight mainly follows the two images with the largest rotation between them: ten more views within the same range raise it by only 7 to 10 points, whereas the information in all images predicts 28 to 36 (Supplementary~\ref{supp:cues}).

\paragraph{From the cues to the pose.}
Together with the geometry of Section~\ref{sec:geometry}, the weight allows us to predict the pose error from image~1 alone.
With the focal lengths from Eqs.~\ref{eq:mix} and~\ref{eq:fusion}, and thus without any output for the set, the prediction still explains 28 to 49\% of the squared translation error of \pix{}, VGGT and DA3 in the narrow views of one image.

\paragraph{Real image sets.}
To measure the weights for moving cameras, we rotate all images of a set by 180$^\circ$, which changes the single-view cue but not the geometry between the images.
In 1{,}086 sets from 51 scenes, the single-view cue keeps a weight of 62 to 74\% with two images and of 43 to 64\% with eight.
In \pix{}, VGGT and DA3 it is lower where the images constrain the focal length better (Supplementary~\ref{supp:realsets}).

\paragraph{Consequence for zoom.}
The single-view cue also explains why a zoom is recovered only partly: single images recover 19 to 77\% of it, and the pair 41 to 93\% (Table~\ref{tab:s:zoom}).

%% file: sec/6_cause.tex
\section{Intervention on the focal length}
\label{sec:cause}

The agreement between prediction and estimate does not yet show that the pose depends on the focal length.
We therefore intervene: we change one focal length and observe the pose.

\paragraph{Protocol.}
\pix{} and MapAnything accept a focal length as input for every image of a set.
We run them on sets of four images and repeat the forward pass with a 3\% longer or shorter focal length for \emph{one} of the images, or for all of them, in 180 tripod sets from 18 scans and in 126 sets with moving cameras from 46 scenes of five datasets.
Constant errors cancel between the two outputs, so no ground-truth poses are needed.
If one focal length becomes 3\% longer, the camera of this image must move backward by just under 3\% of the depth, and no other camera may move (Eq.~\ref{eq:law}).
Since the models adopt only 73 to 81\% of this change, the prediction uses the change of the estimated focal lengths.

\paragraph{Result.}
Over all these changes, the equation explains 89\% (\pix{}) and 81\% (MapAnything) of the squared change in position for static cameras, and 80\% and 77\% for moving cameras.
When one focal length changes, the other cameras move by only 6 to 11\% as much as the camera of this image.
The response is smaller than predicted, because static cameras move only 0.73 to 0.79 times as far as the estimated focal lengths require.
For moving cameras, the change in rotation is not predicted (Supplementary~\ref{supp:response}).

\paragraph{Role of the depth.}
The position also depends on the depth: with the model's own depth map, the squared prediction error is 38\% (\pix{}) and 39\% (MapAnything) lower than with that of a single other set (Table~\ref{tab:s:response}).
If we change the scene in the input depth maps, moving cameras follow this change (61 and 66\% explained, Supplementary~\ref{supp:depth}).

\paragraph{Models without focal length input.}
For VGGT and DA3, which accept no focal length, we use a weaker test: we enlarge or reduce the image by 4\% and predict the motion from the part of this change that the model does not attribute to the focal length.
The equation still explains 64\% (VGGT) and 83\% (DA3) for static cameras, but for moving cameras the intervals are too wide for a conclusion (Tables~\ref{tab:s:response} and~\ref{tab:s:responsemoving}).
Both also follow a changed depth: if shuffled image blocks make a scene look flat, the new depth predicts 75 and 62\% of the change in position, although VGGT does not meet all criteria of this test (Supplementary~\ref{supp:depth}).

\begin{table*}[t]
\centering
\small
\TabRepair
\caption{\textbf{A shared focal length improves the poses.} Pose AUC@5$^\circ$ in \% on 602 sets of 8 images, five datasets with equal weight. Small: change with its 95\% interval over 66 scenes, scans and sequences. $^\ast$Developed on \pix{}. Bold: best per model. --: no focal length input.}
\label{tab:repair}
\end{table*}

\paragraph{Excluding a learned bias.}
The models could simply have learned that images with a longer focal length are captured from further away.
A longer focal length for \emph{all} images would then move all cameras backward.
Instead, static cameras almost keep their positions and rotate slightly, as Eq.~\ref{eq:law} predicts (91 and 84\% explained, Table~\ref{tab:s:response}).

%% file: sec/7_repair.tex
\section{Correction without ground truth}
\label{sec:repair}

Since consistent focal lengths matter more than correct ones (Section~\ref{sec:equation}), the poses can be improved without ground truth: images from one lens share one focal length, so we replace the individual estimates by a common one, in closed form or in a second forward pass.

\paragraph{Closed form.}
We replace the focal lengths $\hat f_j$ of a set by their geometric mean $\bar f$.
To keep the reprojection unchanged, each camera then moves along its optical axis $\mathbf{a}_j$ (Eq.~\ref{eq:balance}):
\begin{equation}
\cen'_j = \hat{\cen}_j - D_j \Big(\frac{\bar f}{\hat f_j} - 1\Big)\,\mathbf{a}_j,
\qquad
D_j = \frac{\sum_p r_p^2/\hat Z_p}{\sum_p r_p^2/\hat Z_p^2} .
\label{eq:repair}
\end{equation}
Here $D_j$ is the least-squares mean depth of image~$j$, and $r_p$ is the distance of pixel $p$ from the principal point.

\paragraph{Second pass.}
A model that accepts focal lengths can apply the correction itself: it runs a second time, with the mean of its own focal lengths as input for all images (Algorithm~\ref{alg:twice}).

\begin{algorithm}[t]
\caption{Second pass with a shared focal length}
\label{alg:twice}
\begin{algorithmic}[1]
\Require images $I_1,\dots,I_n$ of one lens, frozen model $\mathcal{F}$ that accepts focal lengths
\State $\{\hat f_j\} \gets \mathcal{F}(I_1,\dots,I_n)$ \Comment{first pass, images only}
\State $\bar f \gets \exp\big(\tfrac1n\sum_j \log \hat f_j\big)$ \Comment{geometric mean}
\State \Return $\mathcal{F}(I_1,\dots,I_n;\ f_j = \bar f\ \text{for all } j)$
\end{algorithmic}
\end{algorithm}

\subsection{Results on moving cameras}
\label{sec:repairresults}

\paragraph{Protocol.}
We use 602 sets of 8 images from ETH3D and its camera rig \citep{eth3d}, DTU \citep{dtu}, TUM RGB-D \citep{tumrgbd} and 7-Scenes \citep{sevenscenes}, in which all images of a set share one focal length.
We report the pose AUC@5$^\circ$, based on the larger of the rotation error and the translation direction error of an image pair.

\paragraph{Closed form.}
The closed form clearly improves three models, \pix{} by 3.2, VGGT by 2.9 and MapAnything by 2.8 points (Table~\ref{tab:repair}), although VGGT loses on DTU.
DA3 loses 1.3 points: its focal lengths differ by only 0.7\% within a set, which leaves little to correct.
As controls, the opposite sign and the mean of another set lower the AUC (Table~\ref{tab:s:controls}).

\paragraph{Second pass.}
The second pass improves the poses far more, and on all five datasets (Supplementary~\ref{supp:perdataset}): \pix{} rises from 57.5 to 66.2 and MapAnything from 25.0 to 32.2.
The true focal lengths would give 68.3 and 36.6, the individual estimates only 60.5 and 26.3 (Table~\ref{tab:s:controls}), so most of the gain comes from sharing one value.
With static cameras, the false translation falls to 43--68\% (Table~\ref{tab:s:staticpass}).

\paragraph{Comparison with bundle adjustment.}
Bundle adjustment with SIFT correspondences \citep{sift} and the solver of COLMAP \citep{colmap} improves \pix{} to 66.8, on par with the second pass, but it is better at 1$^\circ$, at 3$^\circ$ and in position, and it is ahead for the other models (Supplementary~\ref{supp:perdataset}).
Keystone \citep{keystone}, which uses learned correspondences, is on par as well (416 sets, Table~\ref{tab:s:keystone}).
Second pass and bundle adjustment complement each other: in the 438 sets with enough SIFT correspondences the bundle adjustment is better (73.6 against 69.9), and in the others only the second pass helps, by 7.4 points.
Bundle adjustment, too, relies on the shared focal length, which adds 7.1--7.6 points (Table~\ref{tab:s:perdataset}).

\paragraph{Held-out sets.}
On 742 sets not used for development (Supplementary~\ref{supp:heldout}), the second pass improves \pix{} by 7.2 and MapAnything by 4.7 points.
The closed form improves the same three models, although the interval of VGGT includes zero, and DA3 loses 0.9 points.
Bundle adjustment is ahead on these sets, for \pix{} by 7.2 points.

%% file: sec/8_discussion.tex
\section{Discussion and limitations}
\label{sec:discussion}

\paragraph{Limitation of the correction.}
A shared focal length requires images from one lens at a fixed zoom, and it keeps the error that all images share: the mean is still off by 16\% (MapAnything) and 4\% (\pix{}) in the median of the 602 sets.

\paragraph{Moving cameras.}
Focal length errors do not explain every pose error of a moving camera.
True focal lengths as input remove 91\% of the squared position error of \pix{} in the sets of Section~\ref{sec:moving} and 73\% on DTU, but hardly any on TUM RGB-D (3\%), where other causes must dominate (Supplementary~\ref{supp:moving}).
Across DTU, TUM RGB-D and 7-Scenes, the errors of focal length and depth together predict at most 17\% of the squared position error (Supplementary~\ref{supp:realsets}).

\paragraph{Exceptions and scope.}
Two observations are not explained by our equation: the motion of DA3 on the rotating tripod, which is predicted only in some of its versions (Supplementary~\ref{supp:versions}), and the additional motion of three models with a zoom lens outdoors (Table~\ref{tab:s:zoomsplit}).
The internal computation of the pose also remains open.
In VGGT, pose and focal length become consistent before the camera head (Supplementary~\ref{supp:inside}); \pix{} and MapAnything respond to a changed focal length largely without new information from the other images (Supplementary~\ref{supp:held}); and at a FoV of 22$^\circ$ the last block of all four models encodes a better focal length than their outputs (Supplementary~\ref{supp:features}).
All results refer to sets of 2 to 13 images without strong distortion.

%% file: sec/9_conclusion.tex
\section{Conclusion}
\label{sec:conclusion}

When a static camera zooms, feed-forward 3D models estimate that it moved, mainly because their focal length is wrong; under rotation, the same error explains part of the false motion.
This false motion follows from the geometry of image formation, so it can be predicted from the models' own estimates.
Known focal lengths should therefore be given to a model as input, and if they are unknown, a second pass with the mean estimate of a lens improves the poses without ground truth, by 4.7 to 7.2 points of AUC@5$^\circ$ on held-out sets.
Pose, depth and focal length of such models should also be evaluated together, because an error in one of them explains errors in the others.

%% file: sec/10_llm.tex
\section*{LLM Usage Statement}
Large language models assisted the preparation of this paper under the supervision of the authors.
They served two purposes, drafting and editing, which are both declared in the submission form; the tool was ChatGPT (OpenAI).
For drafting, the authors provided outlines, derivations and tables of results, from which some passages were generated and then edited by the authors.
For editing, existing text was revised to make it more concise, clearer and consistent in its terminology.
Each generated or edited passage was read, corrected and approved by the authors before it was included.
The research problem, the conceptual framework, the hypotheses, the theoretical results and the design of the evaluation had been developed by the authors before generative AI was used.
No ideas or hypotheses originated from AI, nor was it used to search for or select related work, to derive or verify proofs, or to produce any of the reported results.
Each citation was checked against its source, and all reported numbers come from the reported experiments.
The authors take full responsibility for the manuscript, including its claims, results and artifacts.

%% file: sec/X_supp.tex
\clearpage
\maketitlesupplementary
\appendix
\setcounter{table}{0}\renewcommand{\thetable}{S\arabic{table}}
\setcounter{figure}{0}\renewcommand{\thefigure}{S\arabic{figure}}\renewcommand{\theHfigure}{S\arabic{figure}}
\input{supp_tables}
\renewcommand{\topfraction}{.95}\renewcommand{\dbltopfraction}{.95}\renewcommand{\bottomfraction}{.6}\renewcommand{\textfraction}{.05}
\setlength{\textfloatsep}{12pt plus 2pt minus 2pt}\setlength{\dbltextfloatsep}{12pt plus 2pt minus 2pt}\setlength{\floatsep}{10pt plus 2pt minus 2pt}\setlength{\dblfloatsep}{10pt plus 2pt minus 2pt}\setlength{\intextsep}{11pt plus 2pt minus 2pt}
\renewcommand{\floatpagefraction}{.85}\renewcommand{\dblfloatpagefraction}{.85}\setcounter{topnumber}{4}\setcounter{dbltopnumber}{4}\setcounter{totalnumber}{8}\renewcommand{\topfraction}{.95}\renewcommand{\bottomfraction}{.9}\setcounter{bottomnumber}{4}

\captionsetup{skip=6pt}
\raggedbottom
\makeatletter\setlength{\@fptop}{0pt}\setlength{\@fpbot}{0pt plus 1fil}\makeatother
\section{Method and implementation}
\label{supp:A}

\subsection{Notation}
\label{supp:notation}
Table~\ref{tab:s:notation} collects the symbols of the paper.
\begin{table}[H]
\centering
\small
\setlength{\tabcolsep}{4pt}
\tabstyle
\begin{tabular*}{\columnwidth}{@{\hspace{3pt}}l@{\extracolsep{\fill}}>{\raggedright\arraybackslash}p{6.15cm}@{\hspace{3pt}}}
\toplinex
\rowtop\rowbot\hd{Symbol} & \hd{Meaning} \\
\midlinex
\rowtop$f_j$, $\hat f_j$ & true and estimated focal length of image~$j$ \\
$e_j$ & focal length error $\log(\hat f_j/f_j)$ \\
$\hat Z$, $\mathbf{z}$ & estimated depth map of image~1; its relative error \\
$\hat{\Rot}_j$, $\hat{\cen}_j$ & estimated rotation and position of camera~$j$ \\
$\Rot^*_j$, $\cen^*_j$ & predicted rotation and position (Eq.~\ref{eq:resection}) \\
$\pt_p$, $\mathbf{x}_{jp}$ & back-projected pixel $p$; its correspondence in image~$j$ \\
$s$, $\hat s$ & true and estimated zoom factor \\
$\theta$, $t$ & rotation angle; translation \\
$\mathbf{A}_j$, $\mathbf{B}_j$, $\mathbf{C}_j$ & effect of the shared focal error, the individual focal error and the depth error (Eq.~\ref{eq:law}) \\
$w$ & multi-view weight (Eq.~\ref{eq:weight}) \\
$\sigma$, $a$ & Cram\'er--Rao bound of the focal length; standard error of the single-view cue (Eq.~\ref{eq:fusion}) \\
$\bar f$, $D_j$ & geometric mean of the focal lengths; weighted mean depth (Eq.~\ref{eq:repair})\rowbot \\
\botlinex
\end{tabular*}
\caption{Notation of Sections~\ref{sec:geometry} to~\ref{sec:repair}.}
\label{tab:s:notation}
\end{table}

\subsection{Derivation of the linear model}
\label{supp:law}

We derive Eq.~\ref{eq:law} by linearising the reprojection for small errors.
Let $\pt_p = (X,Y,Z)^\top$ be a point in the frame of camera~1, and $\mathbf{Y}_p = \Rot_j(\pt_p-\cen_j)$ the same point in the frame of camera~$j$.
Camera~$j$ observes it in the direction $\mathbf{q}_p = (Y_x, Y_y)^\top/Y_z$, at the pixel $\mathbf{x}_{jp} = f_j\,\mathbf{q}_p$.

\paragraph{Errors of the inputs.}
The model estimates $\hat f_1 = f_1 e^{e_1}$ and $\hat f_j = f_j e^{e_j}$, and its depth map is $\hat Z_p = Z_p(1+z_p)$.
By Eq.~\ref{eq:lift} the back-projected point is, to first order,
\begin{equation}
\hat{\pt}_p = \pt_p - e_1\,\bar{\pt}_p + z_p\,\pt_p, \qquad \bar{\pt}_p = (X, Y, 0)^\top .
\end{equation}
A longer focal length of image~1 moves the point towards the optical axis, and a larger depth along its viewing ray.

\paragraph{Reprojection constraint.}
We look for the pose at which the back-projected points project to $\mathbf{x}_{jp}$ with the focal length $\hat f_j$, that is, in the direction $\mathbf{q}_p(1-e_j)$.
If this pose differs from the true one by the rotation $\delta\boldsymbol\omega$ and the position $\delta\cen$, the point moves in the frame of camera~$j$ by
\begin{equation}
\delta\mathbf{Y}_p = \delta\boldsymbol\omega\times\mathbf{Y}_p - \Rot_j\,\delta\cen - e_1\Rot_j\bar{\pt}_p + z_p\Rot_j\pt_p .
\end{equation}
Its direction changes by $\mathbf{G}_p\,\delta\mathbf{Y}_p$ with the Jacobian of the projection
\begin{equation}
\mathbf{G}_p = \frac{1}{Y_z}\begin{pmatrix}1&0&-q_x\\0&1&-q_y\end{pmatrix}.
\end{equation}
Setting this equal to $-e_j\mathbf{q}_p$ gives two linear equations per point:
\begin{equation}
\mathbf{G}_p\big(\delta\boldsymbol\omega\times\mathbf{Y}_p - \Rot_j\delta\cen\big)
= e_1\mathbf{G}_p\Rot_j\bar{\pt}_p - e_j\mathbf{q}_p - z_p\mathbf{G}_p\Rot_j\pt_p .
\label{eq:s:lin}
\end{equation}

\paragraph{The three terms.}
Let $\mathbf{M}_j$ be the matrix of the left side for all points, and $\mathbf{M}_j^+$ its pseudo-inverse.
With $e_j = e_1 + (e_j-e_1)$, least squares gives Eq.~\ref{eq:law} with
\begin{equation}
\begin{aligned}
\mathbf{A}_j &= \mathbf{M}_j^+\big(\mathbf{G}_p\Rot_j\bar{\pt}_p - \mathbf{q}_p\big)_p, \qquad
\mathbf{B}_j = -\mathbf{M}_j^+\big(\mathbf{q}_p\big)_p,\\
\mathbf{C}_j\mathbf{z} &= -\mathbf{M}_j^+\big(z_p\,\mathbf{G}_p\Rot_j\pt_p\big)_p .
\end{aligned}
\end{equation}

\paragraph{Static cameras.}
For a static camera $\cen_j = 0$, and therefore $\Rot_j\pt_p = \mathbf{Y}_p$.
A depth error then moves a point along its own viewing ray, which does not change its projection ($\mathbf{G}_p\mathbf{Y}_p = 0$).
Hence $\mathbf{C}_j = 0$, and a depth error alone causes no pose error.
If the camera does not rotate either, $\mathbf{G}_p\bar{\pt}_p = \mathbf{q}_p$ and thus $\mathbf{A}_j = 0$, so under zoom only the difference between the two focal length errors matters.

\subsection{Translation under zoom}
\label{supp:step}

For a pure zoom Eq.~\ref{eq:s:lin} reduces to $(t/Z_p)\,\mathbf{q}_p = -(e_j-e_1)\,\mathbf{q}_p$ for a forward translation $t$.
For a fronto-parallel plane this agrees with Eq.~\ref{eq:step} for small errors.
In a real scene, points at different depths require different translations, and least squares gives
\begin{equation}
t = -(e_j-e_1)\,D, \qquad D = \frac{\sum_p r_p^2/Z_p}{\sum_p r_p^2/Z_p^2}, \qquad r_p = \|\mathbf{q}_p\| .
\end{equation}
If the zoom is underestimated, $e_j<e_1$, and the camera moves forward.
The closed-form correction (Eq.~\ref{eq:repair}) reverses exactly this translation.

\begin{table*}[t]
\centering
\small
\setlength{\tabcolsep}{4pt}
\tabstyle
\begin{tabular*}{\textwidth}{@{\hspace{3pt}\extracolsep{\fill}}>{\raggedright\arraybackslash}p{2.55cm}>{\raggedright\arraybackslash}p{3.95cm}>{\raggedright\arraybackslash}p{2.05cm}>{\raggedright\arraybackslash}p{3.85cm}>{\raggedright\arraybackslash}p{1.95cm}l@{\hspace{3pt}}}
\toplinex
\rowtop\rowbot\hd{Dataset} & \hd{Capture} & \hd{Resolution} & \hd{Reference} & \hd{Used here} & \hd{Input FoV} \\
\midlinex
\rowtop DIODE \citep{diode}, validation & static tripod, indoors and outdoors, laser scanner (FARO S350) & $1024\times768$ & focal length from homographies (ours); rotation from the viewing angles in the file names; laser depth & 18 scans, 6 scenes & 42$^\circ$, 22$^\circ$ \\
SR-RAW \citep{zoomtolearn}, test & static camera, 24--240\,mm zoom lens, indoors and outdoors & $4240\times2832$ & zoom factor and rotation from correspondences (ours) & 41 scenes & 66--18$^\circ$ \\
ETH3D \citep{eth3d}, high resolution & DSLR images, indoors and outdoors & \mbox{$\approx6200\times4130$} & calibration; poses registered to a laser scan & 13\,+\,11 scenes & 17.5--77$^\circ$ \\
ETH3D rig \citep{eth3d}, training\,+\,test & video of a camera rig at 13.6\,Hz, two of its four cameras & $\approx930\times515$, $\approx733\times468$ & calibration; poses registered to a laser scan & 5\,+\,5 scenes, 2 cameras & 43--64$^\circ$ \\
DTU \citep{dtu} & objects, 49 calibrated camera positions, fixed lighting (no.\ 3) & $640\times512$ & calibration and poses of the dataset & 25\,+\,22 scans & 25$^\circ$ \\
TUM RGB-D \citep{tumrgbd} & hand-held Kinect, indoor video & $640\times480$ & calibration; motion capture & 8 sequences & 61--63$^\circ$ \\
7-Scenes \citep{sevenscenes} & hand-held Kinect, indoor video & $640\times480$ & nominal focal length (525\,px); poses from KinectFusion & 14\,+\,30 sequences, 7 rooms\rowbot & 62$^\circ$ \\
\botlinex
\end{tabular*}
\caption{Datasets. Resolution: of the images from which we crop; the input of all models is $518\times392$ pixels. Input FoV: horizontal FoV of this input. After the plus sign: held-out sets (Section~\ref{supp:heldout}).}
\label{tab:s:data}
\end{table*}

\begin{table*}[t]
\centering
\STScale
\caption{Scale of the experiments. Scenes: scans for DIODE and DTU; for the correction, sequences of one room and the two cameras of the rig count separately, but not for the held-out sets. Images: per set. Five datasets: ETH3D, ETH3D rig, DTU, TUM RGB-D and 7-Scenes. Forward passes include the estimates from single images and all controls; \emph{images only}: VGGT and DA3; \emph{input $f$}: \pix{} and MapAnything, which also receive focal lengths. For the moving cameras, one further set was run and excluded, because one of its images lies on its side. Passes with further versions of the images that are not evaluated here are not counted. $^\dagger$Not run for MapAnything, whose total is 957 lower. $^\ast$These sets also provide the views with different $f$ in Table~\ref{tab:s:rotation}. The camera head of VGGT was evaluated another 14{,}688 times (Table~\ref{tab:s:head}), and each further version of DA3 11{,}399 times (Table~\ref{tab:s:versions}).}
\label{tab:s:scale}
\end{table*}

\subsection{Effect of the depth variation}
\label{supp:flat}

Eq.~\ref{eq:slide} holds for a plane, whereas in a scene with depth variation only a part of its lateral translation remains, which we now derive.
The camera rotates about its vertical axis by $\theta$, and both images share the focal length error $e$.
Let the solution have the rotation error $(\theta-\gamma)e$ and the translation $\tau e$.
By Eq.~\ref{eq:s:lin}, the residual of a point is then, to first order in $\theta$, $e$ times
\begin{equation}
\begin{pmatrix} 2\theta - \gamma\,(1+q_x^2) - \tau/Z \\ \gamma\,q_xq_y \end{pmatrix}
\end{equation}
up to the sign of the second row.
For a plane it vanishes with $\gamma=0$ and $\tau = 2\theta Z$, which is Eq.~\ref{eq:slide} for small errors.
Now let $1/Z$ vary between the points with the relative standard deviation $\rho$, independently of $\mathbf{q}$.
Minimising the mean square over $\tau$ and $\gamma$ gives the translation of the plane times
\begin{equation}
\frac{1}{1+\rho^2/r_0^2}, \qquad
r_0^2 = \frac{\mathrm{Var}(q_x^2)+\overline{q_x^2q_y^2}}{\big(1+\overline{q_x^2}\big)^2},
\label{eq:s:flat}
\end{equation}
where a term $\rho^2$ beside $\rho^2/r_0^2$ is neglected.
The constant $r_0$ depends only on the FoV and the rotation axis; for views with a FoV of 49.6$^\circ$ it is about 0.08 for horizontal and 0.06 for vertical rotations.
A scene whose inverse depth varies by only a few per cent thus behaves like a plane, whereas in a typical room the translation is small and the error stays in the rotation.

\subsection{Orbiting cameras}
\label{supp:orbit}

The same analysis reproduces the result of \citet{pictorialbias} for an incorrect depth.
A camera orbits a point at distance~1 by a small angle $\theta$, so its baseline is $\theta$ as well.
Let $1/Z = 1+u$ with the standard deviation $\rho$ of $u$, and let the model estimate the relief $u/\alpha$ instead of $u$.
The estimated baseline is then
\begin{equation}
1 - (1-\alpha)\,\frac{\rho^2}{\rho^2+r_0^2}
\end{equation}
times the true one (for $\alpha$ near 1).
For large depth variation, $\rho\gg r_0$, this factor is $\alpha$, and since the centre of the scene stays fixed, the rotation is off by $|1-\alpha|\,\theta$, which is their formula.

\subsection{Computing the prediction}
\label{supp:procedure}

The prediction of Eq.~\ref{eq:resection} uses points on a regular grid in image~1 (108 for rotation, 1{,}036 for zoom) and solves for six unknowns per camera.
Pixels near the image border and correspondences outside image~$j$ are discarded.

\paragraph{Moving cameras.}
\label{supp:tie}
For moving cameras the correspondences also constrain the depth, so the depth map does not have to be fixed.
In Sections~\ref{supp:response} and~\ref{supp:realsets} we therefore use a bundle adjustment with a depth prior, which minimises over the poses and the log depths $\ell_p$
\begin{equation}
\sum_{j,p} \frac{\|\mathbf{r}_{jp}\|^2}{(1\,\text{px})^2} + \sum_p \frac{(\ell_p - \ell^0_p - m)^2}{\tau^2},
\end{equation}
where $\mathbf{r}_{jp}$ are the reprojection errors at the model's focal lengths, $\ell^0_p$ its own log depths of image~1, and $m$ one free scale.
For $\tau\to0$ the depth map is fixed, which gives Eq.~\ref{eq:resection}, and for $\tau\to\infty$ the bundle adjustment is unconstrained.
We use $\tau=0.03$, which was chosen on separate scenes.
The prediction in Section~\ref{sec:moving} uses the unconstrained bundle adjustment, which needs no depth of the model.

\subsection{Models and implementation}
\label{supp:models}

We use the released weights of VGGT-1B, \pix{}, DA3-Large (first release) and MapAnything without any training or fine-tuning.
All models run in evaluation mode with 16-bit floating point (bfloat16) on images of $518\times392$ pixels, one image set at a time, on one NVIDIA RTX 5060\,Ti (16\,GB) with PyTorch 2.11.
\begin{itemize}
\item \emph{Focal length.} VGGT and DA3 estimate a horizontal and a vertical FoV per image, which we convert to $f_x$ and $f_y$. \pix{} and MapAnything output viewing rays, to which we fit $f_x$, $f_y$ and the principal point by linear least squares over all pixels. Where we report one focal length, it is the geometric mean of $f_x$ and $f_y$.
\item \emph{Focal length as input.} \pix{} and MapAnything receive the viewing rays of a pinhole camera with the given focal length and its principal point in the image centre.
\item \emph{Reference image.} DA3 selects a reference image if a set has three or more images. We set it to image~1, except in the correction, where we keep the default selection.
\end{itemize}

\subsection{Datasets}
\label{supp:data}

Table~\ref{tab:s:data} describes the datasets, and Table~\ref{tab:s:scale} lists the scale of every experiment.
Images are selected by geometry and file order only, never by the output of a model.
None of the four models lists DIODE, SR-RAW, ETH3D, DTU, TUM RGB-D or 7-Scenes among its training datasets \citep{vggt,pi3,da3,mapanything}, although some of them are evaluated on these datasets.
ETH3D is released under CC BY-NC-SA 4.0, DIODE under the MIT licence, SR-RAW under CC BY-NC 4.0 and TUM RGB-D under CC BY 4.0; the weights of \pix{} and MapAnything are released under CC BY-NC 4.0.
For the static cameras of DIODE and SR-RAW, criteria and settings were developed on 2 further scans and 9 further scenes, which are excluded from all results.

\paragraph{Calibration of DIODE.}
All images of a scan share one camera position, so any two are related by a homography.
We match SIFT features between images whose nominal directions differ by less than 25$^\circ$ and fit the homographies with MAGSAC.
The focal lengths of the scan and the rotation of every image are then estimated jointly by robust least squares, with a median residual of 0.08 to 0.18 pixels.
The estimated rotations agree with the viewing angles in the file names within 0.03$^\circ$ (median 0.003$^\circ$), so all experiments use the estimated focal lengths with these angles.

\paragraph{Image sets with moving cameras.}
Each set has 8 images of one camera at a fixed interval, in file or time order.
The interval is 1 or 2 images for ETH3D (65 sets), 4, 8 or 16 frames for the rig (180), 1, 3 or 6 positions for DTU (225), and 10, 20 or 40 frames for TUM RGB-D (60) and 7-Scenes (72).
The first images of the sets are evenly spaced over the sequence.
We crop the images to the aspect ratio of the input and resize them with bicubic interpolation; the lens distortion of TUM RGB-D is not removed.

\subsection{Statistics}
\label{supp:stats}

All intervals are 95\% intervals of a leave-one-scene-out jackknife with Student's $t$, so an interval of a percentage can exceed 100\%; only Table~\ref{tab:s:magnification} and the pose errors in Table~\ref{tab:s:realsets} use a bootstrap over scenes.
Before the criteria of a test (Table~\ref{tab:s:criteria}) were fixed, its analysis had to give the correct result on simulated models. No criterion was set for the comparison of indoors and outdoors, for the direction of the translation under zoom, for the length and shape of the camera path, and for Tables~\ref{tab:s:magnification} and~\ref{tab:s:bound}.
The models are deterministic and frozen, so there is no variation over random seeds.
Separately written code reproduced $R^2$ for zoom and rotation from the raw outputs within 0.5 points (4 points at a FoV of 22$^\circ$), and the pose AUC of the correction within 0.03 points.

\section{Prediction of the pose errors}
\label{supp:B}

\subsection{Zoom in detail}
\label{supp:zoom}

\paragraph{Protocol, digital zoom.}
Image~1 of the 414 pairs is the central $1015\times768$ pixels of a DIODE image, reduced to $518\times392$ (FoV 42$^\circ$).
We take every second image with a suitable neighbour, which gives 7 to 12 images per scan and 207 in total.
Image~2 is sampled from a diagonal neighbour, a separate exposure, at one input pixel per original pixel (FoV 22$^\circ$), so its focal length is 1.95 times longer (1.94 horizontally and 1.96 vertically).
It is rotated by 4 to 13$^\circ$ against image~1, and two such views per image~1 give the 414 pairs.
Every model receives the pair, each image alone, the pair in reverse order, and image~1 with an exact enlargement of itself; \pix{} and MapAnything also receive the pair with the true focal lengths.
The control ``other depth'' uses the depth maps of eight other images of the scan.

\paragraph{Protocol, zoom lens.}
The 82 image pairs come from 41 scenes of SR-RAW (9 indoors, 32 outdoors), in which the lens zooms from 24 to 50\,mm ($2.19\times$) or from 35 to 70\,mm ($2.05\times$).
Images are cropped to the aspect ratio of the input and reduced to $518\times392$ pixels.
The focal lengths stored in the image files are too inaccurate, so we measure the true zoom factor and the small rotation (median 0.3$^\circ$ and 0.2$^\circ$) from the correspondences of each pair (median 908 and 1{,}109).
Model input and evaluation are the same as for the digital zoom, and both pairs of a scene count as one unit.
For comparison, the models also receive a digital zoom of the scene, with image~2 cropped from the original of image~1.

\paragraph{Protocol, zoom factor.}
To vary the zoom factor, we compute exact views with 1, 1.25, 1.5, 2 and 3 times the focal length from 33 images of 11 ETH3D scenes (3 per scene).
The models receive the first view paired with each of the others, and with itself (Table~\ref{tab:s:zoomfactor}).
For the zoom lens we add the pair from 50 to 100\,mm.

\paragraph{Results.}
Under digital zoom (Table~\ref{tab:s:zoom}), the predicted and the estimated direction differ in the median by 7$^\circ$ (\pix{}), 12$^\circ$ (VGGT), 10$^\circ$ (DA3) and 7$^\circ$ (MapAnything), where the estimated translation exceeds 1\% of the scene depth.
The estimated rotation between the two images is wrong as well, by 1.70 to 5.66$^\circ$ (RMS), and the prediction explains 25 to 61\% of this squared error.
If we use the six scenes of DIODE instead of the 18 scans as the statistical unit, all intervals of the digital zoom stay above 52\%.

On the outdoor images of DIODE, the digital zoom is predicted accurately for \pix{} and MapAnything, whereas for DA3 the interval includes zero (Table~\ref{tab:s:zoomsplit}). The cause of the additional motion with the zoom lens outdoors remains open.
With the zoom lens, a flat scene predicts the translation as well as the model's own depth does, within the intervals (Table~\ref{tab:s:zoomfit}).
Zooming also moves the optical centre of a lens slightly \citep{zoomtolearn}, but in our data by at most 5\% of the estimated translation.

\begin{table}[t]
\centering
\STZoom
\caption{Zoom of a static camera. Translation in \% of the scene depth; \emph{Est.\ zoom}: share of the zoom recovered from single images and from the pair, in \% (log scale); \emph{Error with true $f$}: RMS translation error with true focal lengths as input, in \% of the error without. --: no focal length input.}
\label{tab:s:zoom}
\end{table}

\begin{table}[t]
\centering
\STZoomFit
\caption{Prediction of the false translation under zoom. $R^2$ in \% with the model's own depth, with a flat scene, and with the depth of another image.}
\label{tab:s:zoomfit}
\end{table}

\begin{table}[t]
\centering
\STZoomFactor
\caption{Translation in \% of the scene depth by zoom factor. Left: 33 ETH3D images. Right: zoom lens, focal lengths in mm.}
\label{tab:s:zoomfactor}
\end{table}

\begin{table}[t]
\centering
\STZoomSplit
\caption{Zoom indoors and outdoors. Mean forward translation in \% of the scene depth, also for all pairs in reverse order (longer focal length first), and $R^2$ of the prediction in \%. The 82 pairs of the zoom lens come from 9 scenes indoors and 32 outdoors.}
\label{tab:s:zoomsplit}
\end{table}

\begin{table*}[t]
\centering
\STRotation
\caption{Rotation of a static camera. RMS translation in \% of the scene depth; $R^2$ in \% with the model's own depth, the depth of another image, and ground-truth depth. Table~\ref{tab:still} takes the views with a FoV of 26$^\circ$ and 17.5$^\circ$ together. \emph{Slope}: estimated per predicted translation (1: correct size); \emph{Error with true $f$}: RMS translation error with true $f$ as input, in \% of the error without (22$^\circ$: rotation by 4.2$^\circ$).}
\label{tab:s:rotation}
\end{table*}

\begin{table}[t]
\centering
\STCloser
\caption{How often the estimated camera is closer to the prediction from the model's own depth than to that from another depth, where the two predictions differ by at least 1\% of the scene depth (chance: 50\%). \emph{Views}: of one image.}
\label{tab:s:closer}
\end{table}

\begin{table}[t]
\centering
\STFocalShare
\caption{Estimated focal length of image~1 in \% of the true one (median). \emph{Views}: of one image.}
\label{tab:s:focalshare}
\end{table}

\subsection{Magnification}
\label{supp:magnification}

\paragraph{Protocol.}
This analysis uses the outputs for the 414 pairs of the digital zoom and the 82 pairs of the zoom lens.
We project the points of image~1 into image~2 with the estimated focal lengths, first without and then with the estimated translation.
The magnification of the projected points is divided by the magnification observed in the images, on a log scale, so 100\% means that the estimates reproduce the images (Eq.~\ref{eq:balance}).
As a control we insert the translation of another pair.
Intervals come from 4{,}000 bootstrap samples over scenes.

\begin{figure*}[t]
\centering
\includegraphics[width=\textwidth]{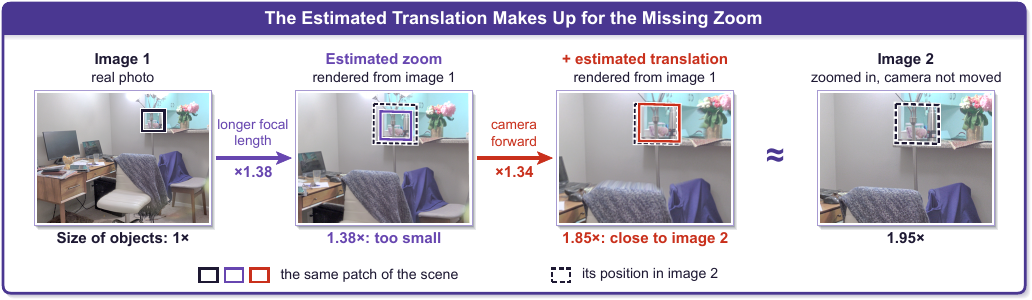}
\caption{\textbf{The estimated translation makes up for the missing zoom.} The camera on the tripod only zooms in (image pair of Figure~\ref{fig:teaser}). We render image~1 as the camera that \pix{} estimates for image~2 would see it. With the estimated focal length alone, all objects are too small (purple). \pix{} also estimates a forward translation, which enlarges them further (red). Both together nearly reproduce image~2, although the camera did not move.}
\label{fig:s:balance}
\end{figure*}

\paragraph{Results.}
Zoom and translation together account for 86 to 103\% of the observed magnification in every model and dataset (Table~\ref{tab:s:magnification}; Figure~\ref{fig:s:balance} shows an example).
Wherever the zoom is underestimated, the error is several times larger with the translation of another pair, so each translation matches the magnification that is missing in its own pair; only for DA3 with the zoom lens is this not the case.

\begin{table}[t]
\centering
\STMagnification
\caption{Share of the observed magnification (log scale, \%) explained by the estimated zoom alone and together with the estimated translation, and the median error of the sum in \%, with the translation of the same or another pair.}
\label{tab:s:magnification}
\end{table}

\subsection{Rotation in detail}
\label{supp:rotation}

\paragraph{Protocol, tripod, FoV 42$^\circ$.}
The 480 sets of four images come from 18 scans of DIODE (260 sets outdoors).
Image~1 is every image that has at least three others of its scan within a rotation of 21$^\circ$, and laser depth at half or more of 108 grid points.
The three images with the smallest rotation (14 to 20$^\circ$) complete the set.
The models receive image~1 alone, a pair, and the full set, and \pix{} and MapAnything also the full set with the true focal length.

\paragraph{Protocol, tripod, FoV 22$^\circ$.}
The 822 sets of four images come from the same 18 scans and are sampled at the original resolution.
Image~1 comes from one exposure, and the three rotated views from a diagonal neighbour.
The views are rotated by 4.2$^\circ$ or by 2.1$^\circ$ about three axes 120$^\circ$ apart, and 411 positions (214 outdoors) give 822 sets.
Model input and evaluation are the same as for 42$^\circ$, without the pair.

\paragraph{Protocol, views of one image.}
For views with one focal length we compute 1{,}980 sets of four views from 99 images of 11 ETH3D scenes (9 per scene), with one viewing direction at a FoV of 49.6$^\circ$ (198 sets), four at 26$^\circ$ (792) and five at 17.5$^\circ$ (990).
Three of the views are rotated against image~1 by 9.9$^\circ$ or 5.0$^\circ$ (at 17.5$^\circ$: 6.7$^\circ$ or 3.3$^\circ$) about three axes.
For views with different focal lengths we use 660 sets from 66 images of the same scenes (Section~\ref{supp:cues}).
The models receive image~1 alone and the set; for one focal length, \pix{} and MapAnything also receive the set with their own and with the true focal length (FoV 26$^\circ$ and 17.5$^\circ$).
The evaluation is the same as above; ``other depth'' is that of another viewing direction in the same image or, at 49.6$^\circ$, that of another image of the scene.
We also compare the translation with that of a flat scene times one factor, and the rotation error with a constant fraction of the rotation, both fitted to the estimates.

\paragraph{Results.}
On the tripod at a FoV of 42$^\circ$, the prediction is about as good with the ground-truth depth as with the model's own (Table~\ref{tab:s:rotation}).
The slope on tripod images is below 1 (for \pix{} at 22$^\circ$ its interval includes 1), which means that the models move less than predicted.
For VGGT, a few large errors dominate the sum of squares, so its intervals are wide: if we use the six scenes of DIODE instead of the 18 scans as the statistical unit, the interval of its $R^2$ includes zero at both FoVs, while those of \pix{} and MapAnything do not.
At 22$^\circ$ a constant fraction of the rotation predicts the rotation error of DA3 better than the equation does.
Other versions of DA3 behave differently on the tripod (Section~\ref{supp:versions}), so this does not concern the architecture as a whole.

In the views of one image, the rotation error at the two narrow FoVs is predicted for VGGT and MapAnything but not for DA3, and the interval of \pix{} includes zero.

\subsection{Consistency of pose, depth and focal length}
\label{supp:consistent}

\paragraph{Protocol.}
This analysis uses the outputs for the 480 and 822 tripod sets and for the 1{,}782 narrow views of one image of Section~\ref{supp:rotation}.
We compute the reprojection error of the 108 points for three poses: the estimated pose, the true pose, and the pose with the smallest reprojection error.
In addition, we search for the focal length with which the estimated poses fit the images best, and regress its error on the error of the estimated focal length.
A slope of 1 then means that the poses belong to the estimated focal length, and a slope of 0 that they belong to the true one.

\paragraph{Results.}
In the views of one image, too, the estimated poses of \pix{}, DA3 and MapAnything fit better than the true ones (Table~\ref{tab:s:consistent}).
For VGGT, one of the sets at 17.5$^\circ$ causes 78\% of the squared error in all 1{,}782 sets; without it, the error of the estimated poses is 24\% of that of the true poses.
DA3 can fit the images with other poses than the prediction because a rotation and a lateral translation cause nearly the same image motion at a narrow FoV.

\begin{table}[t]
\centering
\STConsistent
\caption{Reprojection error in pixels (median set) of the estimated (Est.), true (GT) and optimal (Opt.) poses at the model's own depth and focal length, its ratio over all sets, and the slope of the best-fitting focal length on the estimated one.}
\label{tab:s:consistent}
\end{table}

\subsection{Shared and individual focal length errors}
\label{supp:twoerrors}

\paragraph{Protocol.}
This analysis uses the outputs for the 822 tripod sets with a FoV of 22$^\circ$ and for the 1{,}782 views of one image with a FoV of 26$^\circ$ or 17.5$^\circ$.
By Eq.~\ref{eq:law}, the focal length error consists of a part that all images share and of individual differences.
We remove one of the two parts and solve for the poses again from the model's own output.
To remove the individual part, every image receives the focal length of image~1, and to remove the shared part, all focal lengths are scaled such that the one of image~1 is correct.
We report the remaining forward translation, lateral translation and rotation error.

\paragraph{Results.}
Besides \pix{} and MapAnything, the individual differences also cause forward translation in VGGT for the views of one image (Table~\ref{tab:s:twoerrors}), whereas for VGGT on the tripod the interval includes 100\% (no effect).
For DA3, removing the differences increases the forward translation, which is consistent with the failure of the closed-form correction for this model.

\begin{table}[t]
\centering
\STTwoErrors
\caption{Effect of the two parts of the focal length error, 822 tripod sets and 1{,}782 sets of views of one image. \emph{Size}: RMS of this part. \emph{Remaining error}: after removing the part (100: no effect).}
\label{tab:s:twoerrors}
\end{table}

\subsection{Moving cameras}
\label{supp:moving}

\paragraph{Protocol.}
The 101 sets come from ten scenes of ETH3D, at most 12 per scene, and the distances of the four cameras to the common point differ by less than a factor of 1.6.
Image~1 shares at least 20 points of the sparse reconstruction with every other image, and no image lies on its side relative to image~1.
The views are resampled around the common point from the original images.
The models receive every image alone and the set, and \pix{} and MapAnything also the set with their own focal lengths, with the mean of these, and with the true ones.
The prediction uses the true projections of the sparse points; as a control we use the focal lengths of a set from another scene (\emph{shuffled}).
True and estimated lengths are relative to the true and the estimated median depth of the points in image~1.
The criterion for the prediction was fixed after six scenes and tested on the other four.

\paragraph{Results.}
Besides the position error, the estimated focal lengths also predict the rotation error, though less accurately for MapAnything (Table~\ref{tab:s:moving}).
We also split the position error of each set into the length of the camera path relative to the scene depth and the rest, its shape.
\pix{}, VGGT and MapAnything follow the prediction in both parts (Table~\ref{tab:s:movingshape}), whereas in DA3 the length is predicted, but the shape, which is 12 to 17\% of its squared error, only weakly.
At the estimated focal lengths, the reprojection error of the estimated poses is 35 to 78\% of that of the true poses.
The second pass with the mean focal length improves both models at both FoVs, whereas one with the individual focal lengths does not (Table~\ref{tab:s:movinginput}).

\begin{table}[t]
\centering
\STAimed
\caption{Moving cameras that look at one point: 101 sets from ten scenes. \emph{Error}: RMS, position in \% of the scene depth. $R^2$ in \%, of the prediction from the model's own focal lengths and from those of another set (\emph{Shuffled}).}
\label{tab:s:moving}
\end{table}

\begin{table}[t]
\centering
\STAimedInput
\caption{Pose AUC@5$^\circ$ in \% on the 101 sets of Table~\ref{tab:s:moving} with focal lengths as input: none, the model's own of each image, their mean, and the true ones.}
\label{tab:s:movinginput}
\end{table}

\begin{table}[t]
\centering
\STAimedShape
\caption{Prediction of the camera path on the 101 sets of Table~\ref{tab:s:moving}: $R^2$ in \% for its length relative to the scene depth and for its shape.}
\label{tab:s:movingshape}
\end{table}

\paragraph{Other image sets.}
An error that remains when the true focal lengths are given has another cause. Table~\ref{tab:s:bound} therefore compares the position error with and without them, here and in the 602 sets of Section~\ref{sec:repair}.
For \pix{} the true focal lengths remove most of the error in the sets that look at one point, on DTU and on the rig.
On TUM RGB-D at most 38\% of the error can come from the focal lengths, on ETH3D the interval is too wide for a conclusion, and on 7-Scenes only the nominal focal length is known, which bundle adjustment estimates to be 3.3\% longer (median).
For MapAnything, the true focal lengths remove a third to two thirds of the error on DTU, TUM RGB-D and 7-Scenes, more than its focal length errors predict there (Section~\ref{supp:realsets}), which remains unexplained.

\begin{table}[t]
\centering
\STBound
\caption{RMS position error in \% of the camera distance, without (\emph{none}) and with the true focal lengths as input, and the reduction of the squared error in \%. Positions are aligned in scale. 101 sets of four images that look at one point and 602 sets of eight images.}
\label{tab:s:bound}
\end{table}

\keepheading
\section{Origin of the focal length error}
\label{supp:C}

\subsection{Cue weights}
\label{supp:cues}

\paragraph{Protocol, both cues.}
We use 132 images from 11 scenes of ETH3D, 12 per scene, evenly spaced in file order.
Image~1 is the central view with $F=560$ pixels (FoV 49.6$^\circ$).
Images 2 to 4 are views of a camera that rotates about its centre by about 5$^\circ$, about three axes 120$^\circ$ apart, computed as $\mathbf{x}_j=\mathbf{K}\Rot_j\mathbf{K}^{-1}\mathbf{x}_1$.
Two focal lengths are set independently to 0.8, 0.9, 1, 1.1 or $1.25F$: the one that the image content shows, and the one in $\mathbf{K}$ that relates the views.
The image is reduced before sampling, so that all views are equally sharp, and no view extends beyond the original image.
Each model processes 36 inputs per image, among them each image~1 alone and sets whose views rotate about the optical axis, which carries no information about the focal length (``uninformative'').
The multi-view weight is the slope of $\log\hat f_1$ when only the relation between the views changes (Eq.~\ref{eq:weight}), and the single-view weight is the slope when only the image content changes.
Since the rotated views could also influence the estimate through their own appearance, we measure this influence on each view alone; the lower bound in Table~\ref{tab:s:cues} subtracts it completely.

\paragraph{Protocol, rotation and number of views.}
To vary how well the images constrain the focal length, we use 66 of these images (6 per scene) with rotations of 9.9, 5.0, 2.5, 1.3 and 0.6$^\circ$, and 33 images (3 per scene) with one, three or six additional views.
The views are related by $0.8F$ or $1.25F$.
All angles refer to the focal length $F$: the image centre moves by the same number of pixels at every focal length, so 9.9$^\circ$ stands for 12.3$^\circ$ at $0.8F$ and for 8.0$^\circ$ at $1.25F$.
On the 66 images we repeat the three smallest rotations with an additional rotation of 8 to 15$^\circ$ about the optical axis.
The bound $\sigma$ assumes 150 correspondences per view with 0.5 pixels of noise, and unknown poses and depths.

\paragraph{Protocol, widest pair.}
To determine which of the images set the weight, we use 33 images (3 per scene), each with seven arrangements of 1 to 12 rotated views (Table~\ref{tab:s:bestpair}).
A view is rotated by 2.5$^\circ$ against image~1 (5$^\circ$ in one arrangement), and in a second version by half of this.
The arrangements differ in the number of images, in the largest rotation between any two images, and in the largest rotation against image~1.
We run \pix{}, VGGT and DA3, as MapAnything hardly uses this cue.
The measured weight is compared with Eq.~\ref{eq:fusion} for five definitions of $\sigma$: from the pair with the largest rotation, from the widest pair that contains image~1, from all images, from all images with the single-view cue averaged over all of them, and from the sum over all pairs.
For each definition, $a$ and an exponent of $\sigma/a$ are fitted to the 66 images above and then fixed, and the error is the RMS difference over all arrangements after subtracting the common offset.

\paragraph{Results.}
In \pix{}, VGGT and DA3 the focal length error decreases because the views rotate, since three uninformative views leave it nearly unchanged; in MapAnything these views account for about half of the decrease (Table~\ref{tab:s:focalviews}).
In \pix{}, VGGT and DA3 the multi-view weight rises clearly from one to three additional views, but from three to six only by 1 to 6 points (Table~\ref{tab:s:views}).

The arrangements in Table~\ref{tab:s:bestpair} explain why: averaged over both versions of each arrangement (2.5$^\circ$ and 1.25$^\circ$), two views in opposite directions raise the weight by 13 to 20 points over a single view, although neither is further from image~1, so pairs without image~1 count as well.
In all three models, the widest pair predicts the weights better than all images, the widest pair with image~1, or the sum over all pairs (Table~\ref{tab:s:bestpairfit}); using all images with an averaged single-view cue predicts them equally well within the intervals.
The widest pair does not determine the weight alone, however: four views close to image~1 lower it by about 5 points, and five more views in the same direction raise it by 3 to 4.

\paragraph{Scale of $a$.}
The predictions in Table~\ref{tab:weight} use the parameters $a=1.18\%$ (\pix{}), 0.79\% (VGGT) and 0.69\% (DA3).
They are not the actual single-view errors, which are 10 to 24 times larger (Table~\ref{tab:s:focalviews}): only the ratio $\sigma/a$ enters Eq.~\ref{eq:fusion}, so the scale of $a$ depends on the noise and the number of correspondences that $\sigma$ assumes.
Since the bounds of the sets with $0.8F$ and $1.25F$ differ (0.36\% and 0.76\% at 5$^\circ$), we predict the focal length of each set with Eqs.~\ref{eq:mix} and~\ref{eq:fusion} and derive the weight from the two predictions (Eq.~\ref{eq:weight}).
The predicted weights therefore differ slightly from Eq.~\ref{eq:fusion} at the $\sigma$ of Table~\ref{tab:weight}, which is the geometric mean of both bounds.

\begin{figure}[t]
\centering
\includegraphics[width=\columnwidth]{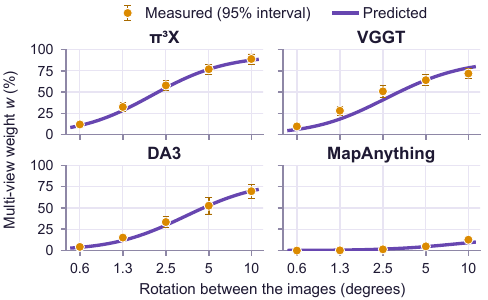}
\caption{Multi-view weight for five rotations, 66 images: measured (points, 95\% intervals) and predicted by Eq.~\ref{eq:fusion} (curves; for MapAnything computed afterwards), as in Table~\ref{tab:weight}.}
\label{fig:s:weight}
\end{figure}

\begin{table}[t]
\centering
\STCues
\caption{Weights of the two cues in the focal length of image~1, 132 ETH3D images. \emph{Neither}: remainder to 100\%. \emph{Lower bound}: of the multi-view weight.}
\label{tab:s:cues}
\end{table}

\begin{table}[t]
\centering
\STFocalViews
\caption{Error of the focal length of image~1, alone and with three added views, 132 ETH3D images. Uninformative: views that carry no information about the focal length.}
\label{tab:s:focalviews}
\end{table}

\begin{table}[t]
\centering
\STViews
\caption{Multi-view weight $w$ in \% by rotation angle and number of additional views (33 images; $^\ast$the 66 images of Table~\ref{tab:weight}). $\sigma$: Cram\'er--Rao bound for three views.}
\label{tab:s:views}
\end{table}

\begin{table}[t]
\centering
\STBestPair
\caption{Multi-view weight for seven arrangements of the added views, 33 ETH3D images. The views are rotated by 2.5$^\circ$ against image~1 (third row: 5$^\circ$). \emph{Max.}: largest rotation between any two images.}
\label{tab:s:bestpair}
\end{table}

\begin{table}[t]
\centering
\STBestPairFit
\caption{Error of the weight predicted by Eq.~\ref{eq:fusion} with $\sigma$ from different subsets of the images, for the arrangements of Table~\ref{tab:s:bestpair}.}
\label{tab:s:bestpairfit}
\end{table}

\subsection{Real image sets}
\label{supp:realsets}

\paragraph{Protocol, focal length.}
We use 362 sets of 8 images from 51 scenes: all sets of ETH3D, TUM RGB-D and 7-Scenes, every second set of the rig, and three sets per scan of DTU, one per interval (Section~\ref{supp:data}).
Each set is also reduced to its first four images and to the pair of images 1 and 4, which gives 1{,}086 sets.
The models receive every set, and every image alone, in three versions: original, rotated by 180$^\circ$, and mirrored as a control.
The single-view weight is the change of the focal length in the rotated set divided by the change for the single images.

\paragraph{Protocol, pose errors.}
For the pose errors we use the sets of DTU, TUM RGB-D and 7-Scenes, which have depth from a sensor (2{,}073 cameras).
A linearised bundle adjustment with a depth prior of 3\% (Section~\ref{supp:procedure}), applied to the depth maps of all images with one free scale each, predicts two pose errors: the one that the focal length errors cause, and the one that the errors of the single-view depth maps cause.
We regress the measured pose error on both predictions, and repeat the regression with the focal lengths of another set.
Intervals come from 1{,}000 bootstrap samples over 47 scans and sequences (25 of DTU, 8 of TUM RGB-D, 14 of 7-Scenes).

\paragraph{Results.}
The single-view weight increases with the Cram\'er--Rao bound $\sigma$ in \pix{}, VGGT and DA3, as Eq.~\ref{eq:fusion} predicts, while for MapAnything the interval of this increase includes zero (Table~\ref{tab:s:realsets}).
These sets do not suffice, however, to distinguish Eq.~\ref{eq:fusion} from a constant weight, so the equation itself is verified only on synthetic rotations.

The focal length errors contribute to the position errors of all four models, with 0.41 to 0.71 of the predicted size, and more than the focal lengths of another set do.
At the predicted size, however, focal length and depth together explain far less than in Section~\ref{supp:moving}, and for VGGT and DA3 the prediction is worse than assuming no error.
The depth prior does not cause this difference, because without it the focal lengths predict 25\% (four images) and 16\% (eight images) for \pix{}.
Whether the depth errors contribute too remains undetermined for VGGT, DA3 and MapAnything.

\begin{table*}[t]
\centering
\STRealSets
\caption{Real image sets with moving cameras: 1{,}086 sets from 51 scenes of five datasets. \emph{vs.\ $\sigma$}: its increase per standard deviation of the weight that Eq.~\ref{eq:fusion} predicts; \emph{Slope}: focal length error of the original sets per predicted error; \emph{Position}, \emph{Rotation}: pose error per error predicted from the focal lengths (0: none, 1: as predicted); \emph{$-$ shuffled}: difference to the focal lengths of another set.}
\label{tab:s:realsets}
\end{table*}

\subsection{Focal length in the hidden features}
\label{supp:features}

\paragraph{Protocol.}
The last block of a model may encode a more accurate focal length than the model outputs, which we test with linear readouts.
The features are the tokens of image~1 after the last block with attention between the images, pooled to eight vectors.
We train a ridge regression to the true focal length on 792 sets of four views, resampled from 132 images of 11 scenes of ETH3D with FoVs of 17.5 to 54$^\circ$, and choose the penalty by leaving scenes out.
The test sets are the tripod sets of DIODE under rotation, 480 with a FoV of 42$^\circ$ and 822 with 22$^\circ$, from 18 scans that are not used in the training.
We compare with the model's own focal length, and with the best of up to six regressions that are trained in the same way on its outputs (focal lengths, poses and depth map).
This best one is chosen on the test sets, which favours the outputs.
We report the mean absolute error of the log focal length of image~1, with intervals over the scans.

\paragraph{Results.}
At a FoV of 22$^\circ$ the last block gives a more accurate focal length than any readout of the outputs, in all four models (Table~\ref{tab:s:features}).
For \pix{}, DA3 and MapAnything it also adds information to the outputs over both FoVs, while for VGGT the interval includes 100\% (Table~\ref{tab:s:featuresgain}).
The features of another set give no improvement, and the features of image~1 processed alone are less accurate.
If all readouts are trained without narrow FoVs, the advantage at 22$^\circ$ remains for DA3 and MapAnything and is undetermined for \pix{} and VGGT.
At 42$^\circ$ the last block is not better than the outputs, and for \pix{}, VGGT and DA3 it is clearly worse than the model's own estimate.

As input to a second pass (Section~\ref{supp:staticpass}), this focal length also improves the poses at 22$^\circ$: it reduces the rotation error to 34\% (\pix{}) and 47\% (MapAnything), and the false translation to 39\% and 33\%.
At 42$^\circ$, however, it raises the rotation error of \pix{} to 197\%, so it is not a general correction.

\begin{table}[t]
\centering
\STFeatures
\caption{Focal length from hidden features, 1{,}302 tripod sets. Mean error of the model's own estimate, of the best readout of its outputs (\emph{Out.}, includes the estimate) and of the last multi-view block (\emph{Block}; \emph{Alone}: from image~1 alone).}
\label{tab:s:features}
\end{table}

\begin{table}[t]
\centering
\STFeaturesGain
\caption{Error of the readout from outputs and last block together (\emph{Both}) and from the block alone, in \% of the best readout of the outputs, 1{,}302 tripod sets. \emph{Wide only}: all trained above 26$^\circ$.}
\label{tab:s:featuresgain}
\end{table}

\section{Intervention and correction}
\label{supp:D}

\subsection{Intervention on the focal length}
\label{supp:response}

\paragraph{Protocol.}
For static cameras we use 180 of the tripod sets with a FoV of 42$^\circ$, 10 per scan of DIODE.
For moving cameras we use 126 sets of four images from 46 scenes: 13 sets of ETH3D, 16 of its rig, 46 of DTU, 27 of TUM RGB-D and 24 of 7-Scenes.
These are the first four images of the sets in Section~\ref{supp:data} whose rotations against image~1 are at most 45$^\circ$, with up to four sets per scene (two for DTU).
Six further scenes served for development, including the choice of $\tau$, and are excluded.

All images are first enlarged by 5\%, so that an image can later be reduced without an empty border.
For the intervention on the input, every image receives its true focal length, and we then change the focal length of one image by $\pm3\%$.
For the intervention on the image size, the models receive the images only, and we scale one image by $\pm4\%$.
Both are repeated for each of the four images and for all four together, and the response is half the difference between the outputs for the positive and the negative change.

The prediction uses Eq.~\ref{eq:law} with the depth map and the poses of the unchanged pass and with the change of the estimated focal lengths; for a scaled image, this is the part of the scale that the model does not attribute to the focal length.
For ``other depth'' we replace the depth map by that of another set.
For moving cameras we also use the bundle adjustment of Section~\ref{supp:procedure}, with a depth prior of 3\% and without a prior.
Four sets of MapAnything, whose unchanged pass has a rotation error above 10$^\circ$, are excluded; they change no $R^2$ in Tables~\ref{tab:s:response} and~\ref{tab:s:responsemoving} by over 2 points.

\begin{table}[t]
\centering
\STResponse
\caption{Intervention on the focal length with static cameras, 180 sets. The input focal length of one image or of all images changes by 3\%, or the size of the images by 4\%. $R^2$ of the predicted change in position in \%, with the depth map of the model itself (\emph{own}) or of another set (\emph{other}); \emph{Slope}: measured per predicted change; \emph{Other cameras}: their movement in \% of that of the changed one; \emph{$R^2$, rotation}: of the change in rotation when all images change.}
\label{tab:s:response}
\end{table}

\begin{table}[t]
\centering
\STResponseMoving
\caption{Intervention on the focal length with moving cameras, 126 sets, with the changes of Table~\ref{tab:s:response}. $R^2$ of the predicted change in position in \%, with a fixed depth map, a depth prior of 3\%, or an unconstrained depth.}
\label{tab:s:responsemoving}
\end{table}

\paragraph{Results.}
While Tables~\ref{tab:s:response} and~\ref{tab:s:responsemoving} pool all changes, the prediction for a single changed input focal length explains 91\% (\pix{}) and 83\% (MapAnything) of the squared change in position of its camera if this camera is static, and 94\% and 90\% if it moves.
A prediction from the change of the input alone already gives the direction of the motion.
Since the models adopt only a part of this change, however, it is 1.4 to 1.7 times too large and explains only 42\% and 26\% for static and 61\% and 26\% for moving cameras.
When the focal lengths of all four images change together, the positions hardly respond: static cameras move 10\% and 17\% as far as after a single change, and moving cameras 26\% and 24\%, a small motion that is not predicted.

Unlike a single other depth map, the average over eight predicts as well as the own depth for \pix{} and VGGT, and it is worse for DA3 and MapAnything only when the camera is static.
For moving cameras, a depth prior of 3\% explains more than a fixed or an unconstrained depth in \pix{} and MapAnything (Table~\ref{tab:s:responsemoving}), so these models behave as if they trusted their depth to about 3\%.
For VGGT and DA3 with moving cameras, a single set contributes almost half of the squared error of the prediction, so the intervals are wide.
For the change in rotation of moving cameras, $R^2$ is negative with a fixed depth, and with the depth prior no interval lies above zero.

\subsection{Dependence on the depth}
\label{supp:depth}

The prediction uses the depth map of the model itself.
We test this dependence in three ways: with crops in which the apparent depth varies strongly, with changed depth maps as input, and with images whose blocks are shuffled.

\paragraph{Protocol, crops.}
From each of 33 images of ETH3D, three from each of 11 scenes, we compute nine crops with a FoV of 17.5$^\circ$, whose viewing directions deviate from the image centre by up to 22$^\circ$ horizontally and 14$^\circ$ vertically.
The 297 crops cover a wide range of depth variation: according to the models, the standard deviation of the log depth is below 0.1 in 89 to 131 of them and above 0.3 in 25 to 81.
A model receives one crop together with one view of a camera that rotates about its centre by 5 or 10$^\circ$, related to the crop by $0.8F$ or $1.25F$ with $F=560$ pixels as in Section~\ref{supp:cues}, which gives four pairs per crop.
The prediction uses the depth that the model estimates for the crop \emph{alone}.
As controls we use the depth of the other crops of the image, and a flat scene whose translation is multiplied by one factor fitted to the estimates.

\paragraph{Results, crops.}
In all four models the depth of the crop predicts part of the false translation (Table~\ref{tab:s:crops}).
In \pix{} and VGGT the crop's own depth predicts clearly better than that of another crop, whereas for DA3 and MapAnything this difference is not significant (Table~\ref{tab:s:cropserror}).
It also predicts better than the flat scene with a fitted factor in all models except \pix{}, where this difference is not significant.
The two cues disagree strongly here, because the content of a crop implies a focal length 2.4 to 3.8 times longer than the motion between the views.

\begin{table}[t]
\centering
\STCrops
\caption{False lateral translation in 297 crops of 33 images, predicted with the depth of the crop itself or of the other crops of the image. \emph{Slope}: estimated per predicted translation.}
\label{tab:s:crops}
\end{table}

\begin{table}[t]
\centering
\STCropsError
\caption{Influence of the depth on the false translation, 297 crops. \emph{Error reduction}: decrease of the squared error when the crop's own depth replaces the depth of another crop, or a flat scene with a fitted factor. \emph{Rank correlation}: depth variation of the crop against the translation relative to a flat scene.}
\label{tab:s:cropserror}
\end{table}

\paragraph{Protocol, changed depth maps.}
Since \pix{} and MapAnything also accept depth maps, we can change the depth in these two models directly.
We use 72 static and 89 moving sets of Section~\ref{supp:response}, at most four per scan and two per scene.
The models receive the four images with their true focal lengths and with the four depth maps that they estimated themselves, and we change these maps in two ways.
In the first, the whole scene is bent by 5\% (slanted in one of two directions, or curved), so that the four maps still describe one scene; as a control, only the map of image~1 is bent, so that the maps contradict each other.
In the second, for static cameras, the depth variation of the scene is multiplied by 0.5 or 1.5, and the focal length of one image is increased by 3\%.

With moving cameras, a bent scene requires other poses for the same correspondences, and we compare this required change with the change of the estimated poses.
A static camera, in contrast, must keep its position for every scene.
In a further test without depth maps, the focal length of one image is increased by 3\% and the image is magnified accordingly, so that both agree and no camera has to move.

\paragraph{Results, changed depth maps.}
When the whole scene is bent, the position of moving cameras changes as this scene requires (Table~\ref{tab:s:told}), whereas the change in rotation is not significantly predicted in either model.
The static cameras confirm this dependence: with a longer focal length, their translation changes with the depth variation as the equation requires, although the measured effect is only 0.40 (\pix{}) and 0.81 (MapAnything) of the predicted one.
A consistently bent scene moves them only 23\% and 27\% as much as a single bent map.
If the image is magnified together with the focal length, \pix{} hardly moves, but MapAnything still moves about 40\% as much as without the magnification.
It adopts only 87\% (static) and 85\% (moving) of the change, and the equation explains 62\% and 42\% of the squared remaining motion by the missing part.

\begin{table}[t]
\centering
\STTold
\caption{Changed depth maps as input, 72 static and 89 moving sets. \emph{Scene vs.\ image~1 bent}: with the maps of all images bent consistently, relative to only one map bent. \emph{Slope}: measured per predicted change. \emph{Longer $f$ with matching image}: motion relative to a longer focal length alone.}
\label{tab:s:told}
\end{table}

\paragraph{Protocol, shuffled image blocks.}
VGGT and DA3 accept no depth maps, so we change the depth that a model estimates through the images themselves.
We use the 66 images of ETH3D (11 scenes) of Section~\ref{supp:cues}.
The models receive an image and three views of a camera that rotates about its centre by 5, 2.5 and 1.2$^\circ$, related to the image by $0.8F$ or $1.25F$.
We cut the image into blocks of $4\times4$ patches and shuffle them in the same way in all four views.
The correspondences between the views stay the same, but the layout of the scene is lost, and the models estimate a nearly flat scene.
In the control the blocks stay in place, and each receives its own brightness, so that the block borders are equally visible.

The change in position between shuffled images and control is predicted from the depth that the model estimates for each version of the image \emph{alone}, and for comparison from the depth of the control in both versions.
We also report two ratios.
The \emph{flat-scene share} is the estimated translation relative to the one that a flat scene requires at the same focal lengths, so it does not grow merely because the focal length gets worse.
The \emph{correspondence error} is the error of the movement of the image centre that the estimated cameras and focal lengths imply, relative to the true movement.

\paragraph{Results, shuffled image blocks.}
In \pix{}, VGGT and DA3 the new depth predicts the change in position, and the depth of the control predicts it clearly less (Table~\ref{tab:s:scrambled}).
MapAnything does not follow the new depth, as the depth of the control predicts its change better.
Only DA3 meets all criteria: the increase of the flat-scene share is not significant in \pix{} and VGGT, and for VGGT the change of the multi-view weight and the criterion for the correspondence error are undetermined as well.

Shuffling also affects the other cues.
The correspondence error grows to about three times its size in VGGT and to more than twice in MapAnything, so the matching between the images suffers in these two models.
In \pix{} and DA3 the multi-view weight $w$ falls, although the focal length estimated from the image alone gets worse, for which an optimal combination would raise it.
Shuffled images are not natural, so this test only complements the crops.

\begin{table}[t]
\centering
\STScrambled
\caption{Shuffled image blocks against blocks in place (control), 66 images. All values in \%, changes in points. \emph{Depth}, \emph{Corr.\ error}: variation of the depth estimated from the image alone, and correspondence error at a rotation of 5$^\circ$, both relative to the control. \emph{Share}: flat-scene share. \emph{Control's depth}: decrease of $R^2$ if the depth of the control is used for both versions.}
\label{tab:s:scrambled}
\end{table}

\subsection{Camera head of VGGT}
\label{supp:inside}

\paragraph{Protocol.}
To test whether the camera head of VGGT computes the pose from the focal length, we change the focal length inside this head.
The head receives one token per image and refines its own estimate in four iterations.
For the 180 static and 126 moving sets of Section~\ref{supp:response} we run the transformer once per set, and then the head repeatedly on the same tokens, each time with other focal lengths in the estimate that is fed back: one focal length changed by 10\%, the mean of the set for all images, or the true focal lengths.
We measure the share of the change that remains in the final focal length, the resulting translation relative to the prediction, and the rotation error.

\paragraph{Results.}
The head keeps about 65\% of the change of the focal length but does not translate the camera accordingly (Table~\ref{tab:s:head}), and neither the mean nor the true focal lengths reduce the rotation error, so this head does not compute the pose from the focal length.

\begin{table}[t]
\centering
\STHead
\caption{Intervention in the camera head of VGGT, on the sets of Tables~\ref{tab:s:response} and~\ref{tab:s:responsemoving}. First two rows: one focal length changed by 10\%. Last two rows: mean or true focal lengths for all images, rotation error in \% of the original.}
\label{tab:s:head}
\end{table}

\subsection{Exchange between the images}
\label{supp:held}

\paragraph{Protocol.}
We measure how much of the response to a changed focal length depends on new information from the other images.
The 72 static and 89 moving sets of Section~\ref{supp:depth} are enlarged as in Section~\ref{supp:response} and processed with their true focal lengths, and in a second forward pass one of the images 2 to 4 receives a 3\% longer focal length.
For comparison, we instead rotate the camera of this image by about 0.6$^\circ$, which shifts its content by half a patch (7 pixels).

In the attention between the images, the output for a token is a sum over the tokens of all images, which we split into the part from the other images and the part from the image itself.
In all blocks of the second pass we replace the outputs for the other images with those of the first pass, and for the changed image also the first part, the second part, or both.
We then measure the change in position of the changed camera, projected on the change without any replacement (100\%), and for the rotated image the share of its image motion that the estimated camera follows.

\paragraph{Results.}
If the changed image receives no new information from the other images, 82 to 88\% of the change in position remain (Table~\ref{tab:s:held}), so most of the response arises within this image.
The other images are not unnecessary, however, because the fixed parts still contain their contribution from the first pass.
The models differ in the remainder, which depends more on the image's own part in \pix{} and on the part from the other images in MapAnything.
The camera of a rotated image, in contrast, follows only 46 to 61\% of the rotation under the same condition.
There the fixed parts belong to different image content, so this does not show that a rotation requires a new comparison of the images.

\begin{table}[t]
\centering
\STHeld
\caption{Attention between the images with parts of its output fixed to the first pass, 72 static and 89 moving sets. The rows add to \emph{Other images} (their outputs are fixed) the part that the changed image receives from them, its own part, or both. 100\%: change without fixed outputs, or the full image motion of the rotation.}
\label{tab:s:held}
\end{table}

\begin{table*}[t]
\centering
\STPerDataset
\caption{Pose AUC in \% per dataset, 602 sets of 8 images. BA: bundle adjustment on SIFT correspondences; sets with too few keep the estimated poses. Gain: change of the mean AUC@5$^\circ$. Green, red: 95\% interval of the change above, below zero. Bold: best.}
\label{tab:s:perdataset}
\end{table*}

\subsection{Correction per dataset}
\label{supp:perdataset}

\paragraph{Protocol, correction.}
We use all 602 sets of 8 images (Section~\ref{supp:data}).
The AUC is computed per dataset from the 28 image pairs of each set and averaged over the datasets with equal weight.
AUC@1$^\circ$ is the share of pairs with an error below 1$^\circ$, and a reversed translation is an error.

\paragraph{Protocol, bundle adjustment.}
We extract up to 4{,}000 SIFT features from each $518\times392$ image and match all 28 pairs with a ratio test at 0.75.
The matches are verified with a fundamental matrix (RANSAC at 1 pixel), pairs with fewer than 30 matches are dropped, and the rest is linked to tracks, after subtracting the known offset of 0.25 pixels of the OpenCV implementation.
Points are triangulated from the estimated poses, and points, poses and focal length are then optimised with COLMAP (pycolmap 4.2.1) and a Cauchy loss of 0.5 pixels.
Three rounds keep correspondences within 16, 4 and 4 pixels whose rays meet at an angle of at least 1.5$^\circ$, and a set with fewer than 15 points in an image keeps its estimated poses.
The loss, the last threshold and the angle are the best of 12 combinations for \pix{} on every fourth set, which favours the bundle adjustment.
Per set, matching takes about 1\,s and the optimisation 0.5\,s on the CPU, and the second pass of \pix{} 1.7\,s on the GPU, including image loading.

\begin{table*}[t]
\centering
\STControls
\caption{Change of the mean pose AUC@5$^\circ$ in points with other focal lengths, 602 sets. Calibrated: ground truth. --: not applicable.}
\label{tab:s:controls}
\end{table*}

\begin{table*}[t]
\centering
\STKeystone
\caption{Comparison with Keystone on \pix{}, 416 sets of 8 images at $518\times392$ pixels. Pose AUC in \%, datasets with equal weight. BA as in Table~\ref{tab:s:perdataset}. Diff.: difference to Keystone with its 95\% interval; red: clearly below.}
\label{tab:s:keystone}
\end{table*}

\paragraph{Results.}
For \pix{} the bundle adjustment with a shared focal length is better on ETH3D, its rig and DTU, and the second pass on the hand-held videos of TUM RGB-D and 7-Scenes, so their combination gives the best mean (Table~\ref{tab:s:perdataset}).

At the stricter thresholds of 1$^\circ$ and 3$^\circ$ the second pass still improves both models, and the closed form improves three models at 3$^\circ$.
At 1$^\circ$ the closed form does not help VGGT ($+$0.3 [$-$1.5, 2.0]), whose AUC on DTU falls from 93.0 to 82.2.
The bundle adjustment of \pix{} is ahead of the second pass by 3.2 [0.5, 5.9] points at 3$^\circ$ and by 11.8 [8.0, 15.7] points at 1$^\circ$.
After a similarity alignment it also lowers the position error more, by 37\% (\pix{}) and 67\% (MapAnything) against 23\% and 22\%.

The images of TUM RGB-D keep their lens distortion, which the bundle adjustment does not model.
If we remove the distortion from the correspondences (median shift 2.9 pixels), the bundle adjustment gains 3.4 to 3.7 points on this dataset and reaches 65.3 for \pix{}, still below the second pass.

The second pass also lowers the median error of the 3D points on DTU, by 33\% [28, 38] for \pix{} and 3\% [1, 5] for MapAnything, whereas on TUM RGB-D (5\% [$-$1, 10] and 8\% [$-$4, 17]) the intervals include zero.
Individual focal lengths have the same effect on the points, so sharing one value improves only the poses.

\begin{table*}[t]
\centering
\STHeldOut
\caption{Pose AUC in \% on 742 held-out sets of 8 images. Gain: change of the mean AUC@5$^\circ$ with its 95\% interval, on all sets and on the 378 of DTU and 7-Scenes. Right: mean at other thresholds. Colours and BA as in Table~\ref{tab:s:perdataset}.}
\label{tab:s:heldout}
\end{table*}

\subsection{Controls of the correction}
\label{supp:controls}

\paragraph{Protocol.}
On the data of Section~\ref{supp:perdataset}, we reverse the sign of the closed form, or replace the mean focal length by that of another set of the same dataset or by the calibrated ones.
The second pass of \pix{} and MapAnything receives the individual or the calibrated focal lengths instead.

\paragraph{Results.}
The reversed sign and the mean of another set lower the AUC of all four models (Table~\ref{tab:s:controls}), so the gain of the closed form comes from the differences within a set.
The calibrated focal lengths improve only the second pass further, as the closed form does not change the rotations.

\subsection{Second pass for a static camera}
\label{supp:staticpass}

\paragraph{Protocol.}
We use the tripod sets of Section~\ref{supp:rotation}, 480 with a FoV of 42$^\circ$ and 822 with 22$^\circ$.
In the second pass, \pix{} and MapAnything receive their individual focal lengths, the mean of these, or the true focal length (at 22$^\circ$ on 411 of the sets).
We compare false translation and rotation error.

\paragraph{Results.}
Individual focal lengths reduce the false translation less than their mean, and not at all for MapAnything at 22$^\circ$ (Table~\ref{tab:s:staticpass}).
The rotation error falls by only 10 to 17\%, because it depends mainly on the focal length error that all images share (Table~\ref{tab:s:twoerrors}), which the mean keeps; the true focal length reduces it to 16 to 56\%.

\begin{table}[t]
\centering
\STStaticPass
\caption{Second pass for a static camera that rotates, 1{,}302 tripod sets of four images. \emph{First pass}: error over the three rotated cameras (root of the summed squares, mean over the sets). Right: errors of the second pass in \% of the first, with the model's individual focal lengths, their mean, or the true ones as input.}
\label{tab:s:staticpass}
\end{table}

\subsection{Comparison with Keystone}
\label{supp:keystone}

\paragraph{Protocol.}
We ran Keystone \citep{keystone} on 416 of the 602 sets: all sets of ETH3D (65) and DTU (225), 60 of the rig, 30 of TUM RGB-D and 36 of 7-Scenes.
It starts from the poses of \pix{} on the $518\times392$ images and uses its own learned correspondences and one shared camera, without removing the lens distortion of TUM RGB-D.
All methods are compared on these 416 sets with the measure of Section~\ref{supp:perdataset}, except that image pairs whose cameras are less than 2\,cm apart count by their rotation error only.

\paragraph{Results.}
Keystone and the bundle adjustment are ahead on ETH3D and its rig, and the second pass is ahead on TUM RGB-D and 7-Scenes (Table~\ref{tab:s:keystone}).

\subsection{Held-out image sets}
\label{supp:heldout}

\paragraph{Protocol.}
We use 742 sets of 8 images that did not contribute to the development of the correction: 184 from 11 further scenes of ETH3D, 180 from 5 further scenes of its rig, 198 from 22 further scans of DTU, and 180 from 30 further sequences of 7-Scenes in 5 rooms, at the intervals of Section~\ref{supp:data}.
Three of the models had processed the 364 sets of ETH3D and its rig once before, for another purpose, whereas the other 378 sets had never been used.
Method and measure are those of Section~\ref{supp:perdataset}, with intervals over 43 scenes, scans and rooms, and the criteria (AUC@5$^\circ$, Table~\ref{tab:s:criteria}) were set before the data was opened.

\paragraph{Results.}
The second pass improves both models also on the 378 sets of DTU and 7-Scenes alone, and at 1$^\circ$ and 3$^\circ$ (Table~\ref{tab:s:heldout}).
The closed form improves \pix{} at both of these thresholds and MapAnything at 3$^\circ$, whereas VGGT, which gains on three datasets, loses at 1$^\circ$ and on DTU, where its poses are almost correct.
On 7-Scenes, the bundle adjustment helps only MapAnything.

\begin{table}[t]
\centering
\STVersions
\caption{Versions of DA3. \emph{Transl.} and $R^2$ (translation \emph{tr.}, rotation \emph{rot.}) as in Table~\ref{tab:still}, but with one focal length per image (geometric mean of $f_x$ and $f_y$), so the rotation of Large at 22$^\circ$ differs slightly from Table~\ref{tab:s:rotation}. Multi-view weight in \%. \emph{Change}: of the AUC@5$^\circ$ with a shared focal length, in points.}
\label{tab:s:versions}
\end{table}

\section{Versions of DA3}
\label{supp:versions}

\paragraph{Protocol.}
DA3 is the only model whose false translation on the rotating tripod is not predicted.
To see whether this depends on the size or the training of the model, we compare four versions: DA3-Small, DA3-Base, the DA3-Large of all other experiments, and its release 1.1, which the authors retrained after fixing an error in the training.
Images and evaluation are those of the experiments on digital zoom (Section~\ref{supp:zoom}), rotation on the tripod (Section~\ref{supp:rotation}), multi-view weight (Section~\ref{supp:cues}) and closed-form correction (Section~\ref{supp:perdataset}).

\paragraph{Results.}
Under zoom the equation explains 80 to 95\% of the squared translation error in every version (Table~\ref{tab:s:versions}).
On the rotating tripod, the translation is partly predicted for Small and release 1.1 at both FoVs and for Base at 22$^\circ$, but not for Base at 42$^\circ$ nor for Large, and in no version does the model's own depth predict it better than a flat scene with a fitted factor.
The correction improves no version either: in Base, for example, the focal lengths of a set differ by 1.3\%, but the cameras do not follow them (slope 0.07 [$-$0.19, 0.34]).

\begin{table*}[t]
\centering
\STCriteria
\caption{Criteria for \pix{} ($\pi$), VGGT (V), DA3 (D) and MapAnything (M), fixed before each evaluation (Section~\ref{supp:stats}). \yes: met, that is, the whole 95\% interval lies on the required side (for moving cameras: the requirement holds in all four scenes that were tested after the criterion was fixed); \no: not met; \open: the interval includes the threshold; --: not applicable, or model used for development. \emph{Other depth}: depth map of another image.}
\label{tab:s:criteria}
\end{table*}

%% file: supp_tables.tex
\newcommand{\STZoom}{%
  \footnotesize\setlength{\tabcolsep}{1.5pt}\tabstyle\renewcommand{\arraystretch}{1}\renewcommand{\ci}[1]{{\fontsize{6}{7}\selectfont\color{black!60}[##1]}}%
  \begin{tabular*}{\columnwidth}{@{\hspace{3pt}\extracolsep{\fill}}lccccc@{\hspace{3pt}}}
    \toplinex
    \rowtop  & \multicolumn{2}{c}{\hd{Translation}} & \multicolumn{2}{c}{\hd{Est. zoom}} & \hd{Error with} \\
    \cmidrule[0.35pt](lr){2-3}\cmidrule[0.35pt](lr){4-5}
    \rowbot \hd{Model} & \hd{Forward} & \hd{RMS} & \hd{Single} & \hd{Pair} & \hd{true $f$} \\
    \midlinex
    \multicolumn{6}{@{}>{\columncolor{headtint}[0pt][0pt]}l@{}}{\bandstrut\hspace{3pt}\hd{Digital zoom, DIODE (414 pairs)}} \\
    \pix{} & \hphantom{18}\llap{18}\,\rlap{\ci{11, 24}}\hphantom{\ci{11, 24}} & \hphantom{27}\llap{27}\,\rlap{\ci{21, 32}}\hphantom{\ci{21, 32}} & \hphantom{59}\llap{59} & \hphantom{66}\llap{66} & \hphantom{33}\llap{9}\,\rlap{\ci{8, 10}}\hphantom{\ci{30, 36}} \\
    VGGT & \hphantom{18}\llap{4}\,\rlap{\ci{1, 6}}\hphantom{\ci{11, 24}} & \hphantom{27}\llap{11}\,\rlap{\ci{6, 15}}\hphantom{\ci{21, 32}} & \hphantom{59}\llap{77} & \hphantom{66}\llap{93} & \nodata \\
    DA3 & \hphantom{18}\llap{22}\,\rlap{\ci{14, 29}}\hphantom{\ci{11, 24}} & \hphantom{27}\llap{31}\,\rlap{\ci{24, 38}}\hphantom{\ci{21, 32}} & \hphantom{59}\llap{37} & \hphantom{66}\llap{41} & \nodata \\
    MapAnything & \hphantom{18}\llap{24}\,\rlap{\ci{16, 31}}\hphantom{\ci{11, 24}} & \hphantom{27}\llap{34}\,\rlap{\ci{27, 41}}\hphantom{\ci{21, 32}} & \hphantom{59}\llap{19} & \hphantom{66}\llap{56} & \hphantom{33}\llap{33}\,\rlap{\ci{30, 36}}\hphantom{\ci{30, 36}} \\
    \addlinespace[2pt]
    \multicolumn{6}{@{}>{\columncolor{headtint}[0pt][0pt]}l@{}}{\bandstrut\hspace{3pt}\hd{Zoom lens, SR-RAW (41 scenes)}} \\
    \pix{} & \hphantom{18}\llap{20}\,\rlap{\ci{14, 27}}\hphantom{\ci{11, 24}} & \hphantom{27}\llap{30}\,\rlap{\ci{22, 39}}\hphantom{\ci{21, 32}} & \hphantom{59}\llap{72} & \hphantom{66}\llap{71} & \hphantom{33}\llap{6}\,\rlap{\ci{5, 8}}\hphantom{\ci{30, 36}} \\
    VGGT & \hphantom{18}\llap{3}\,\rlap{\ci{0, 5}}\hphantom{\ci{11, 24}} & \hphantom{27}\llap{9}\,\rlap{\ci{4, 14}}\hphantom{\ci{21, 32}} & \hphantom{59}\llap{69} & \hphantom{66}\llap{96} & \nodata \\
    DA3 & \hphantom{18}\llap{46}\,\rlap{\ci{37, 55}}\hphantom{\ci{11, 24}} & \hphantom{27}\llap{58}\,\rlap{\ci{47, 71}}\hphantom{\ci{21, 32}} & \hphantom{59}\llap{23} & \hphantom{66}\llap{31} & \nodata \\
    \rowbot MapAnything & \hphantom{18}\llap{33}\,\rlap{\ci{25, 41}}\hphantom{\ci{11, 24}} & \hphantom{27}\llap{47}\,\rlap{\ci{36, 60}}\hphantom{\ci{21, 32}} & \hphantom{59}\llap{51} & \hphantom{66}\llap{66} & \hphantom{33}\llap{16}\,\rlap{\ci{12, 20}}\hphantom{\ci{30, 36}} \\
    \botlinex
  \end{tabular*}}

\newcommand{\STZoomFit}{%
  \footnotesize\setlength{\tabcolsep}{1.5pt}\tabstyle\renewcommand{\arraystretch}{1}\renewcommand{\ci}[1]{{\fontsize{6}{7}\selectfont\color{black!60}[##1]}}%
  \begin{tabular*}{\columnwidth}{@{\hspace{3pt}\extracolsep{\fill}}lccc@{\hspace{3pt}}}
    \toplinex
    \rowtop  & \multicolumn{3}{c}{\hd{$R^2$ of the prediction}} \\
    \cmidrule[0.35pt](lr){2-4}
    \rowbot \hd{Model} & \hd{Own depth} & \hd{Flat scene} & \hd{Other depth} \\
    \midlinex
    \multicolumn{4}{@{}>{\columncolor{headtint}[0pt][0pt]}l@{}}{\bandstrut\hspace{3pt}\hd{Digital zoom, DIODE (414 pairs)}} \\
    \pix{} & \hphantom{96}\llap{96}\,\rlap{\ci{95, 98}}\hphantom{\ci{15, 102}} & \hphantom{93}\llap{93}\,\rlap{\ci{91, 96}}\hphantom{\ci{91, 96}} & \hphantom{91}\llap{91}\,\rlap{\ci{89, 94}}\hphantom{\ci{89, 94}} \\
    VGGT & \hphantom{96}\llap{94}\,\rlap{\ci{91, 98}}\hphantom{\ci{15, 102}} & \hphantom{93}\llap{73}\,\rlap{\ci{58, 94}}\hphantom{\ci{91, 96}} & \hphantom{91}\llap{87}\,\rlap{\ci{81, 93}}\hphantom{\ci{89, 94}} \\
    DA3 & \hphantom{96}\llap{80}\,\rlap{\ci{69, 92}}\hphantom{\ci{15, 102}} & \hphantom{93}\llap{68}\,\rlap{\ci{52, 88}}\hphantom{\ci{91, 96}} & \hphantom{91}\llap{71}\,\rlap{\ci{59, 86}}\hphantom{\ci{89, 94}} \\
    MapAnything & \hphantom{96}\llap{93}\,\rlap{\ci{91, 96}}\hphantom{\ci{15, 102}} & \hphantom{93}\llap{88}\,\rlap{\ci{85, 93}}\hphantom{\ci{91, 96}} & \hphantom{91}\llap{87}\,\rlap{\ci{84, 90}}\hphantom{\ci{89, 94}} \\
    \addlinespace[2pt]
    \multicolumn{4}{@{}>{\columncolor{headtint}[0pt][0pt]}l@{}}{\bandstrut\hspace{3pt}\hd{Zoom lens, SR-RAW (41 scenes)}} \\
    \pix{} & \hphantom{96}\llap{74}\,\rlap{\ci{62, 84}}\hphantom{\ci{15, 102}} & \hphantom{93}\llap{84}\,\rlap{\ci{75, 91}}\hphantom{\ci{91, 96}} & \hphantom{91}\llap{70}\,\rlap{\ci{62, 77}}\hphantom{\ci{89, 94}} \\
    VGGT & \hphantom{96}\llap{65}\,\rlap{\ci{15, 102}}\hphantom{\ci{15, 102}} & \hphantom{93}\llap{70}\,\rlap{\ci{34, 97}}\hphantom{\ci{91, 96}} & \hphantom{91}\llap{67}\,\rlap{\ci{45, 86}}\hphantom{\ci{89, 94}} \\
    DA3 & \hphantom{96}\llap{60}\,\rlap{\ci{53, 66}}\hphantom{\ci{15, 102}} & \hphantom{93}\llap{66}\,\rlap{\ci{54, 75}}\hphantom{\ci{91, 96}} & \hphantom{91}\llap{53}\,\rlap{\ci{42, 63}}\hphantom{\ci{89, 94}} \\
    \rowbot MapAnything & \hphantom{96}\llap{55}\,\rlap{\ci{42, 65}}\hphantom{\ci{15, 102}} & \hphantom{93}\llap{62}\,\rlap{\ci{47, 73}}\hphantom{\ci{91, 96}} & \hphantom{91}\llap{49}\,\rlap{\ci{38, 59}}\hphantom{\ci{89, 94}} \\
    \botlinex
  \end{tabular*}}

\newcommand{\STZoomSplit}{%
  \footnotesize\setlength{\tabcolsep}{1.5pt}\tabstyle\renewcommand{\arraystretch}{1}\renewcommand{\ci}[1]{{\fontsize{6}{7}\selectfont\color{black!60}[##1]}}%
  \begin{tabular*}{\columnwidth}{@{\hspace{3pt}\extracolsep{\fill}}lccccc@{\hspace{3pt}}}
    \toplinex
    \rowtop  & \multicolumn{3}{c}{\hd{Forward translation (\%)}} & \multicolumn{2}{c}{\hd{$R^2$ of the prediction (\%)}} \\
    \cmidrule[0.35pt](lr){2-4}\cmidrule[0.35pt](lr){5-6}
    \rowbot \hd{Model} & \hd{Indoors} & \hd{Outdoors} & \hd{Reversed} & \hd{Indoors} & \hd{Outdoors} \\
    \midlinex
    \multicolumn{6}{@{}>{\columncolor{headtint}[0pt][0pt]}l@{}}{\bandstrut\hspace{3pt}\hd{Digital zoom, DIODE (200 pairs indoors, 214 outdoors)}} \\
    \pix{} & \hphantom{29}\llap{29} & \hphantom{11}\llap{8} & \hphantom{$-$26}\llap{$-$26} & \hphantom{97}\llap{97}\,\rlap{\ci{96, 98}}\hphantom{\ci{92, 100}} & \hphantom{92}\llap{92}\,\rlap{\ci{87, 97}}\hphantom{\ci{$-$176, 623}} \\
    VGGT & \hphantom{29}\llap{7} & \hphantom{11}\llap{0} & \hphantom{$-$26}\llap{$-$6} & \hphantom{97}\llap{95}\,\rlap{\ci{92, 98}}\hphantom{\ci{92, 100}} & \hphantom{92}\llap{65}\,\rlap{\ci{44, 95}}\hphantom{\ci{$-$176, 623}} \\
    DA3 & \hphantom{29}\llap{35} & \hphantom{11}\llap{9} & \hphantom{$-$26}\llap{$-$24} & \hphantom{97}\llap{88}\,\rlap{\ci{79, 98}}\hphantom{\ci{92, 100}} & \hphantom{92}\llap{20}\,\rlap{\ci{$-$1, 44}}\hphantom{\ci{$-$176, 623}} \\
    MapAnything & \hphantom{29}\llap{37} & \hphantom{11}\llap{11} & \hphantom{$-$26}\llap{$-$38} & \hphantom{97}\llap{94}\,\rlap{\ci{91, 97}}\hphantom{\ci{92, 100}} & \hphantom{92}\llap{91}\,\rlap{\ci{87, 94}}\hphantom{\ci{$-$176, 623}} \\
    \addlinespace[2pt]
    \multicolumn{6}{@{}>{\columncolor{headtint}[0pt][0pt]}l@{}}{\bandstrut\hspace{3pt}\hd{Zoom lens, SR-RAW (18 pairs indoors, 64 outdoors)}} \\
    \pix{} & \hphantom{29}\llap{13} & \hphantom{11}\llap{23} & \hphantom{$-$26}\llap{$-$17} & \hphantom{97}\llap{96}\,\rlap{\ci{92, 100}}\hphantom{\ci{92, 100}} & \hphantom{92}\llap{72}\,\rlap{\ci{60, 83}}\hphantom{\ci{$-$176, 623}} \\
    VGGT & \hphantom{29}\llap{8} & \hphantom{11}\llap{1} & \hphantom{$-$26}\llap{$-$3} & \hphantom{97}\llap{95}\,\rlap{\ci{93, 97}}\hphantom{\ci{92, 100}} & \hphantom{92}\llap{36}\,\rlap{\ci{$-$176, 623}}\hphantom{\ci{$-$176, 623}} \\
    DA3 & \hphantom{29}\llap{37} & \hphantom{11}\llap{48} & \hphantom{$-$26}\llap{$-$20} & \hphantom{97}\llap{83}\,\rlap{\ci{66, 102}}\hphantom{\ci{92, 100}} & \hphantom{92}\llap{57}\,\rlap{\ci{51, 63}}\hphantom{\ci{$-$176, 623}} \\
    \rowbot MapAnything & \hphantom{29}\llap{38} & \hphantom{11}\llap{32} & \hphantom{$-$26}\llap{$-$34} & \hphantom{97}\llap{88}\,\rlap{\ci{70, 102}}\hphantom{\ci{92, 100}} & \hphantom{92}\llap{47}\,\rlap{\ci{37, 56}}\hphantom{\ci{$-$176, 623}} \\
    \botlinex
  \end{tabular*}}

\newcommand{\STZoomFactor}{%
  \footnotesize\setlength{\tabcolsep}{1.5pt}\tabstyle\renewcommand{\arraystretch}{1}\renewcommand{\ci}[1]{{\fontsize{6}{7}\selectfont\color{black!60}[##1]}}%
  \begin{tabular*}{\columnwidth}{@{\hspace{3pt}\extracolsep{\fill}}lcccccccc@{\hspace{3pt}}}
    \toplinex
    \rowtop  & \multicolumn{5}{c}{\hd{Digital, RMS translation}} & \multicolumn{3}{c}{\hd{Zoom lens, forward}} \\
    \cmidrule[0.35pt](lr){2-6}\cmidrule[0.35pt](lr){7-9}
    \rowbot \hd{Model} & \hd{1$\times$} & \hd{1.25$\times$} & \hd{1.5$\times$} & \hd{2$\times$} & \hd{3$\times$} & \hd{24--50} & \hd{35--70} & \hd{50--100} \\
    \midlinex
    \rowtop \pix{} & \hphantom{0.0}\llap{0.0} & \hphantom{12.4}\llap{1.6} & \hphantom{18.6}\llap{5.9} & \hphantom{25.8}\llap{25.8} & \hphantom{62.8}\llap{62.8} & \hphantom{23}\llap{23} & \hphantom{17}\llap{17} & \hphantom{12}\llap{12} \\
    VGGT & \hphantom{0.0}\llap{0.0} & \hphantom{12.4}\llap{0.6} & \hphantom{18.6}\llap{3.7} & \hphantom{25.8}\llap{10.3} & \hphantom{62.8}\llap{32.6} & \hphantom{23}\llap{3} & \hphantom{17}\llap{2} & \hphantom{12}\llap{1} \\
    DA3 & \hphantom{0.0}\llap{0.2} & \hphantom{12.4}\llap{8.8} & \hphantom{18.6}\llap{18.6} & \hphantom{25.8}\llap{38.0} & \hphantom{62.8}\llap{63.0} & \hphantom{23}\llap{56} & \hphantom{17}\llap{36} & \hphantom{12}\llap{23} \\
    \rowbot MapAnything & \hphantom{0.0}\llap{0.2} & \hphantom{12.4}\llap{12.4} & \hphantom{18.6}\llap{24.1} & \hphantom{25.8}\llap{40.8} & \hphantom{62.8}\llap{63.1} & \hphantom{23}\llap{36} & \hphantom{17}\llap{30} & \hphantom{12}\llap{31} \\
    \botlinex
  \end{tabular*}}

\newcommand{\STMagnification}{%
  \footnotesize\setlength{\tabcolsep}{1.5pt}\tabstyle\renewcommand{\arraystretch}{1}\renewcommand{\ci}[1]{{\fontsize{6}{7}\selectfont\color{black!60}[##1]}}%
  \begin{tabular*}{\columnwidth}{@{\hspace{3pt}\extracolsep{\fill}}lcccc@{\hspace{3pt}}}
    \toplinex
    \rowtop  & \multicolumn{2}{c}{\hd{Magnification explained by}} & \multicolumn{2}{c}{\hd{Median error}} \\
    \cmidrule[0.35pt](lr){2-3}\cmidrule[0.35pt](lr){4-5}
    \rowbot \hd{Model} & \hd{Est. zoom} & \hd{+ translation} & \hd{Own} & \hd{Other pair} \\
    \midlinex
    \multicolumn{5}{@{}>{\columncolor{headtint}[0pt][0pt]}l@{}}{\bandstrut\hspace{3pt}\hd{Digital zoom, rooms}} \\
    \pix{} & \hphantom{100}\llap{34}\,\rlap{\ci{18, 57}}\hphantom{\ci{88, 100}} & \hphantom{100}\llap{99}\,\rlap{\ci{98, 100}}\hphantom{\ci{100, 102}} & \hphantom{13}\llap{5}\,\rlap{\ci{3, 7}}\hphantom{\ci{27, 53}} & \hphantom{39}\llap{39}\,\rlap{\ci{34, 43}}\hphantom{\ci{34, 43}} \\
    VGGT & \hphantom{100}\llap{98}\,\rlap{\ci{88, 100}}\hphantom{\ci{88, 100}} & \hphantom{100}\llap{100}\,\rlap{\ci{99, 101}}\hphantom{\ci{100, 102}} & \hphantom{13}\llap{2}\,\rlap{\ci{1, 3}}\hphantom{\ci{27, 53}} & \hphantom{39}\llap{8}\,\rlap{\ci{6, 12}}\hphantom{\ci{34, 43}} \\
    DA3 & \hphantom{100}\llap{2}\,\rlap{\ci{$-$3, 15}}\hphantom{\ci{88, 100}} & \hphantom{100}\llap{89}\,\rlap{\ci{85, 93}}\hphantom{\ci{100, 102}} & \hphantom{13}\llap{13}\,\rlap{\ci{9, 17}}\hphantom{\ci{27, 53}} & \hphantom{39}\llap{42}\,\rlap{\ci{38, 44}}\hphantom{\ci{34, 43}} \\
    MapAnything & \hphantom{100}\llap{15}\,\rlap{\ci{7, 34}}\hphantom{\ci{88, 100}} & \hphantom{100}\llap{101}\,\rlap{\ci{100, 102}}\hphantom{\ci{100, 102}} & \hphantom{13}\llap{5}\,\rlap{\ci{4, 6}}\hphantom{\ci{27, 53}} & \hphantom{39}\llap{41}\,\rlap{\ci{37, 43}}\hphantom{\ci{34, 43}} \\
    \addlinespace[2pt]
    \multicolumn{5}{@{}>{\columncolor{headtint}[0pt][0pt]}l@{}}{\bandstrut\hspace{3pt}\hd{Digital zoom, outdoors}} \\
    \pix{} & \hphantom{100}\llap{100}\,\rlap{\ci{97, 100}}\hphantom{\ci{88, 100}} & \hphantom{100}\llap{101}\,\rlap{\ci{100, 102}}\hphantom{\ci{100, 102}} & \hphantom{13}\llap{2}\,\rlap{\ci{2, 3}}\hphantom{\ci{27, 53}} & \hphantom{39}\llap{6}\,\rlap{\ci{5, 10}}\hphantom{\ci{34, 43}} \\
    VGGT & \hphantom{100}\llap{99}\,\rlap{\ci{98, 99}}\hphantom{\ci{88, 100}} & \hphantom{100}\llap{99}\,\rlap{\ci{99, 99}}\hphantom{\ci{100, 102}} & \hphantom{13}\llap{1}\,\rlap{\ci{1, 1}}\hphantom{\ci{27, 53}} & \hphantom{39}\llap{1}\,\rlap{\ci{1, 2}}\hphantom{\ci{34, 43}} \\
    DA3 & \hphantom{100}\llap{61}\,\rlap{\ci{39, 96}}\hphantom{\ci{88, 100}} & \hphantom{100}\llap{86}\,\rlap{\ci{72, 99}}\hphantom{\ci{100, 102}} & \hphantom{13}\llap{14}\,\rlap{\ci{4, 28}}\hphantom{\ci{27, 53}} & \hphantom{39}\llap{34}\,\rlap{\ci{16, 54}}\hphantom{\ci{34, 43}} \\
    MapAnything & \hphantom{100}\llap{87}\,\rlap{\ci{72, 98}}\hphantom{\ci{88, 100}} & \hphantom{100}\llap{101}\,\rlap{\ci{100, 101}}\hphantom{\ci{100, 102}} & \hphantom{13}\llap{3}\,\rlap{\ci{2, 4}}\hphantom{\ci{27, 53}} & \hphantom{39}\llap{25}\,\rlap{\ci{19, 30}}\hphantom{\ci{34, 43}} \\
    \addlinespace[2pt]
    \multicolumn{5}{@{}>{\columncolor{headtint}[0pt][0pt]}l@{}}{\bandstrut\hspace{3pt}\hd{Zoom lens}} \\
    \pix{} & \hphantom{100}\llap{74}\,\rlap{\ci{65, 88}}\hphantom{\ci{88, 100}} & \hphantom{100}\llap{100}\,\rlap{\ci{98, 101}}\hphantom{\ci{100, 102}} & \hphantom{13}\llap{5}\,\rlap{\ci{4, 8}}\hphantom{\ci{27, 53}} & \hphantom{39}\llap{27}\,\rlap{\ci{25, 32}}\hphantom{\ci{34, 43}} \\
    VGGT & \hphantom{100}\llap{99}\,\rlap{\ci{97, 99}}\hphantom{\ci{88, 100}} & \hphantom{100}\llap{99}\,\rlap{\ci{98, 99}}\hphantom{\ci{100, 102}} & \hphantom{13}\llap{1}\,\rlap{\ci{1, 3}}\hphantom{\ci{27, 53}} & \hphantom{39}\llap{2}\,\rlap{\ci{1, 3}}\hphantom{\ci{34, 43}} \\
    DA3 & \hphantom{100}\llap{33}\,\rlap{\ci{27, 37}}\hphantom{\ci{88, 100}} & \hphantom{100}\llap{97}\,\rlap{\ci{86, 143}}\hphantom{\ci{100, 102}} & \hphantom{13}\llap{41}\,\rlap{\ci{27, 53}}\hphantom{\ci{27, 53}} & \hphantom{39}\llap{45}\,\rlap{\ci{42, 50}}\hphantom{\ci{34, 43}} \\
    \rowbot MapAnything & \hphantom{100}\llap{72}\,\rlap{\ci{63, 76}}\hphantom{\ci{88, 100}} & \hphantom{100}\llap{103}\,\rlap{\ci{101, 107}}\hphantom{\ci{100, 102}} & \hphantom{13}\llap{8}\,\rlap{\ci{5, 13}}\hphantom{\ci{27, 53}} & \hphantom{39}\llap{29}\,\rlap{\ci{24, 33}}\hphantom{\ci{34, 43}} \\
    \botlinex
  \end{tabular*}}

\newcommand{\STRotation}{%
  \small\setlength{\tabcolsep}{2.4pt}\tabstyle\renewcommand{\arraystretch}{1}
  \begin{tabular*}{\textwidth}{@{\hspace{3pt}\extracolsep{\fill}}lc>{\columncolor{oursblue}}ccccccc@{\hspace{3pt}}}
    \toplinex
    \rowtop  &  & \multicolumn{3}{c}{\hd{$R^2$ of the translation}} &  & \multicolumn{2}{c}{\hd{Rotation error}} & \hd{Error with} \\
    \cmidrule[0.35pt](lr){3-5}\cmidrule[0.35pt](lr){7-8}
    \rowbot \hd{Model} & \hd{RMS} & \hd{Own depth} & \hd{Other depth} & \hd{GT depth} & \hd{Slope} & \hd{RMS ($^\circ$)} & \hd{$R^2$} & \hd{true $f$} \\
    \midlinex
    \multicolumn{9}{@{}>{\columncolor{headtint}[0pt][0pt]}l@{}}{\bandstrut\hspace{3pt}\hd{Views of one image, different $f$ (ETH3D, FoV 49.6$^\circ$, 660 sets)}} \\
    \pix{} & \hphantom{15.1}\llap{1.1} & \hphantom{77}\llap{77}\,\rlap{\ci{48, 121}}\hphantom{\ci{48, 121}} & \hphantom{$-$11}\llap{38}\,\rlap{\ci{24, 52}}\hphantom{\ci{$-$13, 43}} & \nodata & \hphantom{1.02}\llap{1.02}\,\rlap{\ci{0.90, 1.21}}\hphantom{\ci{0.90, 1.21}} & \nodata & \nodata & \nodata \\
    VGGT & \hphantom{15.1}\llap{1.4} & \hphantom{77}\llap{89}\,\rlap{\ci{75, 111}}\hphantom{\ci{48, 121}} & \hphantom{$-$11}\llap{79}\,\rlap{\ci{60, 109}}\hphantom{\ci{$-$13, 43}} & \nodata & \hphantom{1.02}\llap{0.92}\,\rlap{\ci{0.78, 1.11}}\hphantom{\ci{0.90, 1.21}} & \nodata & \nodata & \nodata \\
    DA3 & \hphantom{15.1}\llap{1.5} & \hphantom{77}\llap{57}\,\rlap{\ci{30, 94}}\hphantom{\ci{48, 121}} & \hphantom{$-$11}\llap{16}\,\rlap{\ci{4, 30}}\hphantom{\ci{$-$13, 43}} & \nodata & \hphantom{1.02}\llap{0.97}\,\rlap{\ci{0.62, 1.40}}\hphantom{\ci{0.90, 1.21}} & \nodata & \nodata & \nodata \\
    MapAnything & \hphantom{15.1}\llap{3.8} & \hphantom{77}\llap{85}\,\rlap{\ci{59, 130}}\hphantom{\ci{48, 121}} & \hphantom{$-$11}\llap{69}\,\rlap{\ci{10, 174}}\hphantom{\ci{$-$13, 43}} & \nodata & \hphantom{1.02}\llap{0.90}\,\rlap{\ci{0.61, 1.32}}\hphantom{\ci{0.90, 1.21}} & \nodata & \nodata & \nodata \\
    \addlinespace[2pt]
    \multicolumn{9}{@{}>{\columncolor{headtint}[0pt][0pt]}l@{}}{\bandstrut\hspace{3pt}\hd{Tripod (DIODE, FoV 42$^\circ$, 480 sets)}} \\
    \pix{} & \hphantom{15.1}\llap{1.1} & \hphantom{77}\llap{39}\,\rlap{\ci{31, 47}}\hphantom{\ci{48, 121}} & \hphantom{$-$11}\llap{34}\,\rlap{\ci{26, 42}}\hphantom{\ci{$-$13, 43}} & \hphantom{38}\llap{38}\,\rlap{\ci{31, 45}}\hphantom{\ci{$-$13, 35}} & \hphantom{1.02}\llap{0.82}\,\rlap{\ci{0.74, 0.90}}\hphantom{\ci{0.90, 1.21}} & \hphantom{0.46}\llap{0.46} & \nodata & \hphantom{46}\llap{46}\,\rlap{\ci{39, 53}}\hphantom{\ci{39, 53}} \\
    VGGT & \hphantom{15.1}\llap{1.0} & \hphantom{77}\llap{35}\,\rlap{\ci{2, 78}}\hphantom{\ci{48, 121}} & \hphantom{$-$11}\llap{31}\,\rlap{\ci{$-$1, 70}}\hphantom{\ci{$-$13, 43}} & \hphantom{38}\llap{36}\,\rlap{\ci{4, 77}}\hphantom{\ci{$-$13, 35}} & \hphantom{1.02}\llap{0.61}\,\rlap{\ci{0.48, 0.75}}\hphantom{\ci{0.90, 1.21}} & \hphantom{0.46}\llap{0.47} & \nodata & \nodata \\
    DA3 & \hphantom{15.1}\llap{1.5} & \hphantom{77}\llap{22}\,\rlap{\ci{$-$2, 47}}\hphantom{\ci{48, 121}} & \hphantom{$-$11}\llap{17}\,\rlap{\ci{$-$3, 38}}\hphantom{\ci{$-$13, 43}} & \hphantom{38}\llap{21}\,\rlap{\ci{$-$5, 47}}\hphantom{\ci{$-$13, 35}} & \hphantom{1.02}\llap{0.60}\,\rlap{\ci{0.44, 0.75}}\hphantom{\ci{0.90, 1.21}} & \hphantom{0.46}\llap{0.86} & \nodata & \nodata \\
    MapAnything & \hphantom{15.1}\llap{5.1} & \hphantom{77}\llap{68}\,\rlap{\ci{60, 78}}\hphantom{\ci{48, 121}} & \hphantom{$-$11}\llap{56}\,\rlap{\ci{46, 68}}\hphantom{\ci{$-$13, 43}} & \hphantom{38}\llap{66}\,\rlap{\ci{56, 77}}\hphantom{\ci{$-$13, 35}} & \hphantom{1.02}\llap{0.83}\,\rlap{\ci{0.76, 0.89}}\hphantom{\ci{0.90, 1.21}} & \hphantom{0.46}\llap{2.27} & \nodata & \hphantom{46}\llap{31}\,\rlap{\ci{27, 34}}\hphantom{\ci{39, 53}} \\
    \addlinespace[2pt]
    \multicolumn{9}{@{}>{\columncolor{headtint}[0pt][0pt]}l@{}}{\bandstrut\hspace{3pt}\hd{Tripod (DIODE, FoV 22$^\circ$, 822 sets)}} \\
    \pix{} & \hphantom{15.1}\llap{1.7} & \hphantom{77}\llap{64}\,\rlap{\ci{38, 99}}\hphantom{\ci{48, 121}} & \hphantom{$-$11}\llap{23}\,\rlap{\ci{17, 31}}\hphantom{\ci{$-$13, 43}} & \hphantom{38}\llap{54}\,\rlap{\ci{31, 84}}\hphantom{\ci{$-$13, 35}} & \hphantom{1.02}\llap{0.90}\,\rlap{\ci{0.71, 1.13}}\hphantom{\ci{0.90, 1.21}} & \hphantom{0.46}\llap{1.09} & \hphantom{$-$37}\llap{84}\,\rlap{\ci{78, 89}}\hphantom{\ci{$-$93, $-$14}} & \hphantom{46}\llap{23}\,\rlap{\ci{13, 31}}\hphantom{\ci{39, 53}} \\
    VGGT & \hphantom{15.1}\llap{1.3} & \hphantom{77}\llap{41}\,\rlap{\ci{14, 79}}\hphantom{\ci{48, 121}} & \hphantom{$-$11}\llap{10}\,\rlap{\ci{$-$13, 43}}\hphantom{\ci{$-$13, 43}} & \hphantom{38}\llap{33}\,\rlap{\ci{$-$2, 81}}\hphantom{\ci{$-$13, 35}} & \hphantom{1.02}\llap{0.65}\,\rlap{\ci{0.50, 0.84}}\hphantom{\ci{0.90, 1.21}} & \hphantom{0.46}\llap{0.91} & \hphantom{$-$37}\llap{77}\,\rlap{\ci{68, 87}}\hphantom{\ci{$-$93, $-$14}} & \nodata \\
    DA3 & \hphantom{15.1}\llap{4.2} & \hphantom{77}\llap{14}\,\rlap{\ci{$-$9, 40}}\hphantom{\ci{48, 121}} & \hphantom{$-$11}\llap{$-$11}\,\rlap{\ci{$-$40, 23}}\hphantom{\ci{$-$13, 43}} & \hphantom{38}\llap{10}\,\rlap{\ci{$-$13, 35}}\hphantom{\ci{$-$13, 35}} & \hphantom{1.02}\llap{0.58}\,\rlap{\ci{0.43, 0.74}}\hphantom{\ci{0.90, 1.21}} & \hphantom{0.46}\llap{1.49} & \hphantom{$-$37}\llap{$-$37}\,\rlap{\ci{$-$86, 15}}\hphantom{\ci{$-$93, $-$14}} & \nodata \\
    MapAnything & \hphantom{15.1}\llap{8.2} & \hphantom{77}\llap{69}\,\rlap{\ci{61, 77}}\hphantom{\ci{48, 121}} & \hphantom{$-$11}\llap{50}\,\rlap{\ci{45, 56}}\hphantom{\ci{$-$13, 43}} & \hphantom{38}\llap{59}\,\rlap{\ci{51, 66}}\hphantom{\ci{$-$13, 35}} & \hphantom{1.02}\llap{0.82}\,\rlap{\ci{0.75, 0.88}}\hphantom{\ci{0.90, 1.21}} & \hphantom{0.46}\llap{3.06} & \hphantom{$-$37}\llap{66}\,\rlap{\ci{51, 81}}\hphantom{\ci{$-$93, $-$14}} & \hphantom{46}\llap{32}\,\rlap{\ci{24, 39}}\hphantom{\ci{39, 53}} \\
    \addlinespace[2pt]
    \multicolumn{9}{@{}>{\columncolor{headtint}[0pt][0pt]}l@{}}{\bandstrut\hspace{3pt}\hd{Views of one image, one $f$ (ETH3D, FoV 49.6$^\circ$, 198 sets)}} \\
    \pix{} & \hphantom{15.1}\llap{1.3} & \hphantom{77}\llap{83}\,\rlap{\ci{41, 162}}\hphantom{\ci{48, 121}} & \hphantom{$-$11}\llap{37}\,\rlap{\ci{31, 43}}\hphantom{\ci{$-$13, 43}} & \nodata & \hphantom{1.02}\llap{1.11}\,\rlap{\ci{0.92, 1.49}}\hphantom{\ci{0.90, 1.21}} & \hphantom{0.46}\llap{0.38} & \hphantom{$-$37}\llap{48}\,\rlap{\ci{$-$27, 165}}\hphantom{\ci{$-$93, $-$14}} & \nodata \\
    VGGT & \hphantom{15.1}\llap{0.8} & \hphantom{77}\llap{71}\,\rlap{\ci{11, 175}}\hphantom{\ci{48, 121}} & \hphantom{$-$11}\llap{66}\,\rlap{\ci{3, 174}}\hphantom{\ci{$-$13, 43}} & \nodata & \hphantom{1.02}\llap{0.84}\,\rlap{\ci{0.48, 1.39}}\hphantom{\ci{0.90, 1.21}} & \hphantom{0.46}\llap{0.18} & \hphantom{$-$37}\llap{20}\,\rlap{\ci{11, 29}}\hphantom{\ci{$-$93, $-$14}} & \nodata \\
    DA3 & \hphantom{15.1}\llap{1.4} & \hphantom{77}\llap{57}\,\rlap{\ci{26, 100}}\hphantom{\ci{48, 121}} & \hphantom{$-$11}\llap{8}\,\rlap{\ci{$-$13, 30}}\hphantom{\ci{$-$13, 43}} & \nodata & \hphantom{1.02}\llap{1.03}\,\rlap{\ci{0.61, 1.55}}\hphantom{\ci{0.90, 1.21}} & \hphantom{0.46}\llap{0.62} & \hphantom{$-$37}\llap{39}\,\rlap{\ci{13, 71}}\hphantom{\ci{$-$93, $-$14}} & \nodata \\
    MapAnything & \hphantom{15.1}\llap{4.9} & \hphantom{77}\llap{90}\,\rlap{\ci{76, 114}}\hphantom{\ci{48, 121}} & \hphantom{$-$11}\llap{72}\,\rlap{\ci{27, 145}}\hphantom{\ci{$-$13, 43}} & \nodata & \hphantom{1.02}\llap{0.95}\,\rlap{\ci{0.79, 1.17}}\hphantom{\ci{0.90, 1.21}} & \hphantom{0.46}\llap{1.14} & \hphantom{$-$37}\llap{68}\,\rlap{\ci{64, 74}}\hphantom{\ci{$-$93, $-$14}} & \nodata \\
    \addlinespace[2pt]
    \multicolumn{9}{@{}>{\columncolor{headtint}[0pt][0pt]}l@{}}{\bandstrut\hspace{3pt}\hd{Views of one image, one $f$ (ETH3D, FoV 26$^\circ$, 792 sets)}} \\
    \pix{} & \hphantom{15.1}\llap{4.8} & \hphantom{77}\llap{74}\,\rlap{\ci{51, 107}}\hphantom{\ci{48, 121}} & \hphantom{$-$11}\llap{58}\,\rlap{\ci{32, 97}}\hphantom{\ci{$-$13, 43}} & \nodata & \hphantom{1.02}\llap{1.13}\,\rlap{\ci{0.97, 1.28}}\hphantom{\ci{0.90, 1.21}} & \hphantom{0.46}\llap{1.45} & \hphantom{$-$37}\llap{20}\,\rlap{\ci{$-$32, 71}}\hphantom{\ci{$-$93, $-$14}} & \hphantom{46}\llap{14}\,\hphantom{\ci{39, 53}} \\
    VGGT & \hphantom{15.1}\llap{3.1} & \hphantom{77}\llap{75}\,\rlap{\ci{64, 89}}\hphantom{\ci{48, 121}} & \hphantom{$-$11}\llap{53}\,\rlap{\ci{30, 75}}\hphantom{\ci{$-$13, 43}} & \nodata & \hphantom{1.02}\llap{0.93}\,\rlap{\ci{0.84, 1.07}}\hphantom{\ci{0.90, 1.21}} & \hphantom{0.46}\llap{1.18} & \hphantom{$-$37}\llap{48}\,\rlap{\ci{30, 64}}\hphantom{\ci{$-$93, $-$14}} & \nodata \\
    DA3 & \hphantom{15.1}\llap{7.4} & \hphantom{77}\llap{47}\,\rlap{\ci{29, 68}}\hphantom{\ci{48, 121}} & \hphantom{$-$11}\llap{35}\,\rlap{\ci{20, 53}}\hphantom{\ci{$-$13, 43}} & \nodata & \hphantom{1.02}\llap{1.13}\,\rlap{\ci{0.91, 1.39}}\hphantom{\ci{0.90, 1.21}} & \hphantom{0.46}\llap{2.44} & \hphantom{$-$37}\llap{$-$35}\,\rlap{\ci{$-$63, $-$7}}\hphantom{\ci{$-$93, $-$14}} & \nodata \\
    MapAnything & \hphantom{15.1}\llap{15.1} & \hphantom{77}\llap{80}\,\rlap{\ci{67, 95}}\hphantom{\ci{48, 121}} & \hphantom{$-$11}\llap{68}\,\rlap{\ci{53, 88}}\hphantom{\ci{$-$13, 43}} & \nodata & \hphantom{1.02}\llap{0.92}\,\rlap{\ci{0.85, 1.00}}\hphantom{\ci{0.90, 1.21}} & \hphantom{0.46}\llap{4.05} & \hphantom{$-$37}\llap{43}\,\rlap{\ci{16, 68}}\hphantom{\ci{$-$93, $-$14}} & \hphantom{46}\llap{35}\,\hphantom{\ci{39, 53}} \\
    \addlinespace[2pt]
    \multicolumn{9}{@{}>{\columncolor{headtint}[0pt][0pt]}l@{}}{\bandstrut\hspace{3pt}\hd{Views of one image, one $f$ (ETH3D, FoV 17.5$^\circ$, 990 sets)}} \\
    \pix{} & \hphantom{15.1}\llap{4.7} & \hphantom{77}\llap{52}\,\rlap{\ci{36, 71}}\hphantom{\ci{48, 121}} & \hphantom{$-$11}\llap{40}\,\rlap{\ci{24, 59}}\hphantom{\ci{$-$13, 43}} & \nodata & \hphantom{1.02}\llap{1.03}\,\rlap{\ci{0.57, 1.45}}\hphantom{\ci{0.90, 1.21}} & \hphantom{0.46}\llap{2.11} & \hphantom{$-$37}\llap{35}\,\rlap{\ci{$-$5, 77}}\hphantom{\ci{$-$93, $-$14}} & \hphantom{46}\llap{18}\,\hphantom{\ci{39, 53}} \\
    VGGT & \hphantom{15.1}\llap{4.0} & \hphantom{77}\llap{69}\,\rlap{\ci{57, 85}}\hphantom{\ci{48, 121}} & \hphantom{$-$11}\llap{50}\,\rlap{\ci{20, 85}}\hphantom{\ci{$-$13, 43}} & \nodata & \hphantom{1.02}\llap{0.91}\,\rlap{\ci{0.79, 1.06}}\hphantom{\ci{0.90, 1.21}} & \hphantom{0.46}\llap{1.59} & \hphantom{$-$37}\llap{37}\,\rlap{\ci{10, 65}}\hphantom{\ci{$-$93, $-$14}} & \nodata \\
    DA3 & \hphantom{15.1}\llap{8.8} & \hphantom{77}\llap{47}\,\rlap{\ci{28, 71}}\hphantom{\ci{48, 121}} & \hphantom{$-$11}\llap{27}\,\rlap{\ci{10, 47}}\hphantom{\ci{$-$13, 43}} & \nodata & \hphantom{1.02}\llap{1.05}\,\rlap{\ci{0.86, 1.29}}\hphantom{\ci{0.90, 1.21}} & \hphantom{0.46}\llap{2.71} & \hphantom{$-$37}\llap{$-$53}\,\rlap{\ci{$-$93, $-$14}}\hphantom{\ci{$-$93, $-$14}} & \nodata \\
    \rowbot MapAnything & \hphantom{15.1}\llap{16.7} & \hphantom{77}\llap{75}\,\rlap{\ci{67, 85}}\hphantom{\ci{48, 121}} & \hphantom{$-$11}\llap{65}\,\rlap{\ci{52, 78}}\hphantom{\ci{$-$13, 43}} & \nodata & \hphantom{1.02}\llap{0.91}\,\rlap{\ci{0.86, 0.97}}\hphantom{\ci{0.90, 1.21}} & \hphantom{0.46}\llap{5.04} & \hphantom{$-$37}\llap{41}\,\rlap{\ci{19, 63}}\hphantom{\ci{$-$93, $-$14}} & \hphantom{46}\llap{38}\,\hphantom{\ci{39, 53}} \\
    \botlinex
  \end{tabular*}}

\newcommand{\STCloser}{%
  \footnotesize\setlength{\tabcolsep}{1.5pt}\tabstyle\renewcommand{\arraystretch}{1}\renewcommand{\ci}[1]{{\fontsize{6}{7}\selectfont\color{black!60}[##1]}}%
  \begin{tabular*}{\columnwidth}{@{\hspace{3pt}\extracolsep{\fill}}lcccc@{\hspace{3pt}}}
    \toplinex
    \rowtop  & \multicolumn{4}{c}{\hd{Closer to own depth (\%)}} \\
    \cmidrule[0.35pt](lr){2-5}
    \rowbot \hd{Data} & \hd{\pix{}} & \hd{VGGT} & \hd{DA3} & \hd{MapAnything} \\
    \midlinex
    \rowtop Digital zoom & \hphantom{68}\llap{68}\,\rlap{\ci{62, 74}}\hphantom{\ci{62, 74}} & \hphantom{72}\llap{72}\,\rlap{\ci{66, 78}}\hphantom{\ci{66, 78}} & \hphantom{64}\llap{64}\,\rlap{\ci{60, 68}}\hphantom{\ci{60, 68}} & \hphantom{76}\llap{76}\,\rlap{\ci{72, 79}}\hphantom{\ci{72, 79}} \\
    Zoom lens & \hphantom{68}\llap{57}\,\rlap{\ci{48, 67}}\hphantom{\ci{62, 74}} & \hphantom{72}\llap{56}\,\rlap{\ci{37, 74}}\hphantom{\ci{66, 78}} & \hphantom{64}\llap{47}\,\rlap{\ci{38, 55}}\hphantom{\ci{60, 68}} & \hphantom{76}\llap{69}\,\rlap{\ci{60, 78}}\hphantom{\ci{72, 79}} \\
    Tripod, 42$^\circ$ & \hphantom{68}\llap{57}\,\rlap{\ci{47, 67}}\hphantom{\ci{62, 74}} & \hphantom{72}\llap{57}\,\rlap{\ci{47, 67}}\hphantom{\ci{66, 78}} & \hphantom{64}\llap{56}\,\rlap{\ci{37, 72}}\hphantom{\ci{60, 68}} & \hphantom{76}\llap{70}\,\rlap{\ci{67, 74}}\hphantom{\ci{72, 79}} \\
    Tripod, 22$^\circ$ & \hphantom{68}\llap{81}\,\rlap{\ci{73, 89}}\hphantom{\ci{62, 74}} & \hphantom{72}\llap{66}\,\rlap{\ci{59, 73}}\hphantom{\ci{66, 78}} & \hphantom{64}\llap{66}\,\rlap{\ci{60, 72}}\hphantom{\ci{60, 68}} & \hphantom{76}\llap{72}\,\rlap{\ci{69, 74}}\hphantom{\ci{72, 79}} \\
    \rowbot Views, 26$^\circ$, 17.5$^\circ$ & \hphantom{68}\llap{69}\,\rlap{\ci{61, 76}}\hphantom{\ci{62, 74}} & \hphantom{72}\llap{72}\,\rlap{\ci{69, 76}}\hphantom{\ci{66, 78}} & \hphantom{64}\llap{65}\,\rlap{\ci{60, 69}}\hphantom{\ci{60, 68}} & \hphantom{76}\llap{67}\,\rlap{\ci{63, 71}}\hphantom{\ci{72, 79}} \\
    \botlinex
  \end{tabular*}}

\newcommand{\STFocalShare}{%
  \footnotesize\setlength{\tabcolsep}{1.5pt}\tabstyle\renewcommand{\arraystretch}{1}\renewcommand{\ci}[1]{{\fontsize{6}{7}\selectfont\color{black!60}[##1]}}%
  \begin{tabular*}{\columnwidth}{@{\hspace{3pt}\extracolsep{\fill}}lcccc@{\hspace{3pt}}}
    \toplinex
    \rowtop  & \multicolumn{4}{c}{\hd{$\hat f_1/f_1$ (\%)}} \\
    \cmidrule[0.35pt](lr){2-5}
    \rowbot \hd{Data} & \hd{\pix{}} & \hd{VGGT} & \hd{DA3} & \hd{MapAnything} \\
    \midlinex
    \multicolumn{5}{@{}>{\columncolor{headtint}[0pt][0pt]}l@{}}{\bandstrut\hspace{3pt}\hd{Image 1 alone}} \\
    Tripod, 42$^\circ$ & \hphantom{101}\llap{95} & \hphantom{96}\llap{96} & \hphantom{89}\llap{89} & \hphantom{87}\llap{87} \\
    Tripod, 22$^\circ$ & \hphantom{101}\llap{68} & \hphantom{96}\llap{81} & \hphantom{89}\llap{50} & \hphantom{87}\llap{49} \\
    Views, 26$^\circ$ & \hphantom{101}\llap{78} & \hphantom{96}\llap{89} & \hphantom{89}\llap{59} & \hphantom{87}\llap{59} \\
    Views, 17.5$^\circ$ & \hphantom{101}\llap{63} & \hphantom{96}\llap{85} & \hphantom{89}\llap{46} & \hphantom{87}\llap{43} \\
    \addlinespace[2pt]
    \multicolumn{5}{@{}>{\columncolor{headtint}[0pt][0pt]}l@{}}{\bandstrut\hspace{3pt}\hd{Image 1 in the set}} \\
    Tripod, 42$^\circ$ & \hphantom{101}\llap{101} & \hphantom{96}\llap{99} & \hphantom{89}\llap{99} & \hphantom{87}\llap{93} \\
    Tripod, 22$^\circ$ & \hphantom{101}\llap{85} & \hphantom{96}\llap{93} & \hphantom{89}\llap{71} & \hphantom{87}\llap{57} \\
    Views, 26$^\circ$ & \hphantom{101}\llap{93} & \hphantom{96}\llap{98} & \hphantom{89}\llap{83} & \hphantom{87}\llap{66} \\
    \rowbot Views, 17.5$^\circ$ & \hphantom{101}\llap{81} & \hphantom{96}\llap{94} & \hphantom{89}\llap{66} & \hphantom{87}\llap{49} \\
    \botlinex
  \end{tabular*}}

\newcommand{\STConsistent}{%
  \footnotesize\setlength{\tabcolsep}{1.5pt}\tabstyle\renewcommand{\arraystretch}{1}\renewcommand{\ci}[1]{{\fontsize{6}{7}\selectfont\color{black!60}[##1]}}%
  \begin{tabular*}{\columnwidth}{@{\hspace{3pt}\extracolsep{\fill}}lccccc@{\hspace{3pt}}}
    \toplinex
    \rowtop  & \multicolumn{3}{c}{\hd{Error (px)}} &  &  \\
    \cmidrule[0.35pt](lr){2-4}
    \rowbot \hd{Model} & \hd{Est.} & \hd{GT} & \hd{Opt.} & \hd{Est./GT (\%)} & \hd{Slope} \\
    \midlinex
    \multicolumn{6}{@{}>{\columncolor{headtint}[0pt][0pt]}l@{}}{\bandstrut\hspace{3pt}\hd{Tripod, FoV 42$^\circ$ (480 sets)}} \\
    \pix{} & \hphantom{10.1}\llap{2.6} & \hphantom{12.4}\llap{3.5} & \hphantom{0.6}\llap{0.6} & \hphantom{67}\llap{67}\,\rlap{\ci{60, 73}}\hphantom{\ci{$-$9, 137}} & \hphantom{0.94}\llap{0.94}\,\rlap{\ci{0.84, 1.04}}\hphantom{\ci{0.84, 1.04}} \\
    VGGT & \hphantom{10.1}\llap{2.1} & \hphantom{12.4}\llap{2.8} & \hphantom{0.6}\llap{0.6} & \hphantom{67}\llap{43}\,\rlap{\ci{32, 52}}\hphantom{\ci{$-$9, 137}} & \hphantom{0.94}\llap{0.89}\,\rlap{\ci{0.86, 0.91}}\hphantom{\ci{0.84, 1.04}} \\
    DA3 & \hphantom{10.1}\llap{3.7} & \hphantom{12.4}\llap{3.9} & \hphantom{0.6}\llap{0.6} & \hphantom{67}\llap{96}\,\rlap{\ci{73, 119}}\hphantom{\ci{$-$9, 137}} & \hphantom{0.94}\llap{1.21}\,\rlap{\ci{1.12, 1.30}}\hphantom{\ci{0.84, 1.04}} \\
    MapAnything & \hphantom{10.1}\llap{6.2} & \hphantom{12.4}\llap{12.4} & \hphantom{0.6}\llap{0.8} & \hphantom{67}\llap{42}\,\rlap{\ci{30, 54}}\hphantom{\ci{$-$9, 137}} & \hphantom{0.94}\llap{1.03}\,\rlap{\ci{1.00, 1.06}}\hphantom{\ci{0.84, 1.04}} \\
    \addlinespace[2pt]
    \multicolumn{6}{@{}>{\columncolor{headtint}[0pt][0pt]}l@{}}{\bandstrut\hspace{3pt}\hd{Tripod, FoV 22$^\circ$ (822 sets)}} \\
    \pix{} & \hphantom{10.1}\llap{2.8} & \hphantom{12.4}\llap{10.7} & \hphantom{0.6}\llap{0.3} & \hphantom{67}\llap{19}\,\rlap{\ci{16, 22}}\hphantom{\ci{$-$9, 137}} & \hphantom{0.94}\llap{0.96}\,\rlap{\ci{0.95, 0.97}}\hphantom{\ci{0.84, 1.04}} \\
    VGGT & \hphantom{10.1}\llap{2.0} & \hphantom{12.4}\llap{7.4} & \hphantom{0.6}\llap{0.2} & \hphantom{67}\llap{21}\,\rlap{\ci{18, 25}}\hphantom{\ci{$-$9, 137}} & \hphantom{0.94}\llap{0.92}\,\rlap{\ci{0.89, 0.95}}\hphantom{\ci{0.84, 1.04}} \\
    DA3 & \hphantom{10.1}\llap{6.6} & \hphantom{12.4}\llap{19.8} & \hphantom{0.6}\llap{0.6} & \hphantom{67}\llap{37}\,\rlap{\ci{33, 41}}\hphantom{\ci{$-$9, 137}} & \hphantom{0.94}\llap{0.97}\,\rlap{\ci{0.94, 1.00}}\hphantom{\ci{0.84, 1.04}} \\
    MapAnything & \hphantom{10.1}\llap{7.0} & \hphantom{12.4}\llap{27.5} & \hphantom{0.6}\llap{1.3} & \hphantom{67}\llap{34}\,\rlap{\ci{29, 40}}\hphantom{\ci{$-$9, 137}} & \hphantom{0.94}\llap{1.00}\,\rlap{\ci{0.98, 1.01}}\hphantom{\ci{0.84, 1.04}} \\
    \addlinespace[2pt]
    \multicolumn{6}{@{}>{\columncolor{headtint}[0pt][0pt]}l@{}}{\bandstrut\hspace{3pt}\hd{Views of one image, FoV 26$^\circ$ (792 sets)}} \\
    \pix{} & \hphantom{10.1}\llap{4.4} & \hphantom{12.4}\llap{10.0} & \hphantom{0.6}\llap{0.2} & \hphantom{67}\llap{22}\,\rlap{\ci{14, 28}}\hphantom{\ci{$-$9, 137}} & \hphantom{0.94}\llap{0.97}\,\rlap{\ci{0.94, 1.00}}\hphantom{\ci{0.84, 1.04}} \\
    VGGT & \hphantom{10.1}\llap{2.6} & \hphantom{12.4}\llap{9.3} & \hphantom{0.6}\llap{0.2} & \hphantom{67}\llap{25}\,\rlap{\ci{18, 31}}\hphantom{\ci{$-$9, 137}} & \hphantom{0.94}\llap{0.94}\,\rlap{\ci{0.92, 0.97}}\hphantom{\ci{0.84, 1.04}} \\
    DA3 & \hphantom{10.1}\llap{7.3} & \hphantom{12.4}\llap{24.6} & \hphantom{0.6}\llap{0.6} & \hphantom{67}\llap{26}\,\rlap{\ci{21, 32}}\hphantom{\ci{$-$9, 137}} & \hphantom{0.94}\llap{1.03}\,\rlap{\ci{1.01, 1.06}}\hphantom{\ci{0.84, 1.04}} \\
    MapAnything & \hphantom{10.1}\llap{9.5} & \hphantom{12.4}\llap{41.4} & \hphantom{0.6}\llap{1.6} & \hphantom{67}\llap{43}\,\rlap{\ci{26, 60}}\hphantom{\ci{$-$9, 137}} & \hphantom{0.94}\llap{1.00}\,\rlap{\ci{0.99, 1.02}}\hphantom{\ci{0.84, 1.04}} \\
    \addlinespace[2pt]
    \multicolumn{6}{@{}>{\columncolor{headtint}[0pt][0pt]}l@{}}{\bandstrut\hspace{3pt}\hd{Views of one image, FoV 17.5$^\circ$ (990 sets)}} \\
    \pix{} & \hphantom{10.1}\llap{5.8} & \hphantom{12.4}\llap{27.2} & \hphantom{0.6}\llap{0.3} & \hphantom{67}\llap{26}\,\rlap{\ci{19, 35}}\hphantom{\ci{$-$9, 137}} & \hphantom{0.94}\llap{0.98}\,\rlap{\ci{0.92, 1.02}}\hphantom{\ci{0.84, 1.04}} \\
    VGGT & \hphantom{10.1}\llap{3.9} & \hphantom{12.4}\llap{13.9} & \hphantom{0.6}\llap{0.1} & \hphantom{67}\llap{57}\,\rlap{\ci{$-$9, 137}}\hphantom{\ci{$-$9, 137}} & \hphantom{0.94}\llap{0.96}\,\rlap{\ci{0.94, 0.98}}\hphantom{\ci{0.84, 1.04}} \\
    DA3 & \hphantom{10.1}\llap{10.1} & \hphantom{12.4}\llap{43.3} & \hphantom{0.6}\llap{0.6} & \hphantom{67}\llap{27}\,\rlap{\ci{20, 33}}\hphantom{\ci{$-$9, 137}} & \hphantom{0.94}\llap{1.01}\,\rlap{\ci{1.00, 1.03}}\hphantom{\ci{0.84, 1.04}} \\
    \rowbot MapAnything & \hphantom{10.1}\llap{12.8} & \hphantom{12.4}\llap{59.3} & \hphantom{0.6}\llap{1.6} & \hphantom{67}\llap{37}\,\rlap{\ci{26, 49}}\hphantom{\ci{$-$9, 137}} & \hphantom{0.94}\llap{0.98}\,\rlap{\ci{0.95, 1.00}}\hphantom{\ci{0.84, 1.04}} \\
    \botlinex
  \end{tabular*}}

\newcommand{\STTwoErrors}{%
  \footnotesize\setlength{\tabcolsep}{1.5pt}\tabstyle\renewcommand{\arraystretch}{1}\renewcommand{\ci}[1]{{\fontsize{6}{7}\selectfont\color{black!60}[##1]}}%
  \begin{tabular*}{\columnwidth}{@{\hspace{3pt}\extracolsep{\fill}}lcccc@{\hspace{3pt}}}
    \toplinex
    \rowtop  &  & \multicolumn{3}{c}{\hd{Remaining error (\%)}} \\
    \cmidrule[0.35pt](lr){3-5}
    \rowbot \hd{Model} & \hd{Size (\%)} & \hd{Forward} & \hd{Lateral} & \hd{Rotation} \\
    \midlinex
    \multicolumn{5}{@{}>{\columncolor{headtint}[0pt][0pt]}l@{}}{\bandstrut\hspace{3pt}\hd{Individual part removed, tripod, 22$^\circ$}} \\
    \pix{} & \hphantom{31.3}\llap{1.0} & \hphantom{282}\llap{78}\,\rlap{\ci{61, 93}}\hphantom{\ci{204, 352}} & \hphantom{102}\llap{102}\,\rlap{\ci{98, 105}}\hphantom{\ci{100, 107}} & \hphantom{100}\llap{99}\,\rlap{\ci{98, 100}}\hphantom{\ci{98, 100}} \\
    VGGT & \hphantom{31.3}\llap{1.2} & \hphantom{282}\llap{83}\,\rlap{\ci{43, 115}}\hphantom{\ci{204, 352}} & \hphantom{102}\llap{104}\,\rlap{\ci{100, 107}}\hphantom{\ci{100, 107}} & \hphantom{100}\llap{100}\,\rlap{\ci{98, 101}}\hphantom{\ci{98, 100}} \\
    DA3 & \hphantom{31.3}\llap{3.9} & \hphantom{282}\llap{282}\,\rlap{\ci{204, 352}}\hphantom{\ci{204, 352}} & \hphantom{102}\llap{101}\,\rlap{\ci{100, 102}}\hphantom{\ci{100, 107}} & \hphantom{100}\llap{100}\,\rlap{\ci{97, 103}}\hphantom{\ci{98, 100}} \\
    MapAnything & \hphantom{31.3}\llap{6.9} & \hphantom{282}\llap{51}\,\rlap{\ci{43, 58}}\hphantom{\ci{204, 352}} & \hphantom{102}\llap{100}\,\rlap{\ci{96, 103}}\hphantom{\ci{100, 107}} & \hphantom{100}\llap{97}\,\rlap{\ci{95, 99}}\hphantom{\ci{98, 100}} \\
    \addlinespace[2pt]
    \multicolumn{5}{@{}>{\columncolor{headtint}[0pt][0pt]}l@{}}{\bandstrut\hspace{3pt}\hd{Shared part removed, tripod, 22$^\circ$}} \\
    \pix{} & \hphantom{31.3}\llap{31.3} & \hphantom{282}\llap{95}\,\rlap{\ci{94, 96}}\hphantom{\ci{204, 352}} & \hphantom{102}\llap{40}\,\rlap{\ci{21, 52}}\hphantom{\ci{100, 107}} & \hphantom{100}\llap{33}\,\rlap{\ci{27, 38}}\hphantom{\ci{98, 100}} \\
    VGGT & \hphantom{31.3}\llap{27.5} & \hphantom{282}\llap{98}\,\rlap{\ci{96, 100}}\hphantom{\ci{204, 352}} & \hphantom{102}\llap{46}\,\rlap{\ci{23, 63}}\hphantom{\ci{100, 107}} & \hphantom{100}\llap{36}\,\rlap{\ci{29, 43}}\hphantom{\ci{98, 100}} \\
    DA3 & \hphantom{31.3}\llap{45.4} & \hphantom{282}\llap{102}\,\rlap{\ci{101, 104}}\hphantom{\ci{204, 352}} & \hphantom{102}\llap{38}\,\rlap{\ci{34, 42}}\hphantom{\ci{100, 107}} & \hphantom{100}\llap{67}\,\rlap{\ci{57, 76}}\hphantom{\ci{98, 100}} \\
    MapAnything & \hphantom{31.3}\llap{75.9} & \hphantom{282}\llap{101}\,\rlap{\ci{99, 103}}\hphantom{\ci{204, 352}} & \hphantom{102}\llap{30}\,\rlap{\ci{25, 33}}\hphantom{\ci{100, 107}} & \hphantom{100}\llap{37}\,\rlap{\ci{32, 43}}\hphantom{\ci{98, 100}} \\
    \addlinespace[2pt]
    \multicolumn{5}{@{}>{\columncolor{headtint}[0pt][0pt]}l@{}}{\bandstrut\hspace{3pt}\hd{Individual part removed, views, 26$^\circ$ and 17.5$^\circ$}} \\
    \pix{} & \hphantom{31.3}\llap{1.8} & \hphantom{282}\llap{69}\,\rlap{\ci{52, 84}}\hphantom{\ci{204, 352}} & \hphantom{102}\llap{102}\,\rlap{\ci{101, 103}}\hphantom{\ci{100, 107}} & \hphantom{100}\llap{101}\,\rlap{\ci{99, 102}}\hphantom{\ci{98, 100}} \\
    VGGT & \hphantom{31.3}\llap{2.6} & \hphantom{282}\llap{49}\,\rlap{\ci{19, 73}}\hphantom{\ci{204, 352}} & \hphantom{102}\llap{100}\,\rlap{\ci{97, 102}}\hphantom{\ci{100, 107}} & \hphantom{100}\llap{101}\,\rlap{\ci{99, 102}}\hphantom{\ci{98, 100}} \\
    DA3 & \hphantom{31.3}\llap{3.5} & \hphantom{282}\llap{176}\,\rlap{\ci{136, 213}}\hphantom{\ci{204, 352}} & \hphantom{102}\llap{99}\,\rlap{\ci{99, 100}}\hphantom{\ci{100, 107}} & \hphantom{100}\llap{99}\,\rlap{\ci{98, 101}}\hphantom{\ci{98, 100}} \\
    MapAnything & \hphantom{31.3}\llap{12.6} & \hphantom{282}\llap{39}\,\rlap{\ci{30, 47}}\hphantom{\ci{204, 352}} & \hphantom{102}\llap{100}\,\rlap{\ci{98, 102}}\hphantom{\ci{100, 107}} & \hphantom{100}\llap{98}\,\rlap{\ci{97, 99}}\hphantom{\ci{98, 100}} \\
    \addlinespace[2pt]
    \multicolumn{5}{@{}>{\columncolor{headtint}[0pt][0pt]}l@{}}{\bandstrut\hspace{3pt}\hd{Shared part removed, views, 26$^\circ$ and 17.5$^\circ$}} \\
    \pix{} & \hphantom{31.3}\llap{31.3} & \hphantom{282}\llap{96}\,\rlap{\ci{94, 98}}\hphantom{\ci{204, 352}} & \hphantom{102}\llap{39}\,\rlap{\ci{27, 48}}\hphantom{\ci{100, 107}} & \hphantom{100}\llap{58}\,\rlap{\ci{44, 72}}\hphantom{\ci{98, 100}} \\
    VGGT & \hphantom{31.3}\llap{22.9} & \hphantom{282}\llap{100}\,\rlap{\ci{99, 101}}\hphantom{\ci{204, 352}} & \hphantom{102}\llap{46}\,\rlap{\ci{31, 56}}\hphantom{\ci{100, 107}} & \hphantom{100}\llap{61}\,\rlap{\ci{51, 71}}\hphantom{\ci{98, 100}} \\
    DA3 & \hphantom{31.3}\llap{44.1} & \hphantom{282}\llap{105}\,\rlap{\ci{102, 108}}\hphantom{\ci{204, 352}} & \hphantom{102}\llap{37}\,\rlap{\ci{30, 43}}\hphantom{\ci{100, 107}} & \hphantom{100}\llap{68}\,\rlap{\ci{61, 75}}\hphantom{\ci{98, 100}} \\
    \rowbot MapAnything & \hphantom{31.3}\llap{69.5} & \hphantom{282}\llap{100}\,\rlap{\ci{100, 101}}\hphantom{\ci{204, 352}} & \hphantom{102}\llap{34}\,\rlap{\ci{23, 42}}\hphantom{\ci{100, 107}} & \hphantom{100}\llap{54}\,\rlap{\ci{44, 65}}\hphantom{\ci{98, 100}} \\
    \botlinex
  \end{tabular*}}

\newcommand{\STAimed}{%
  \footnotesize\setlength{\tabcolsep}{1.2pt}\tabstyle\renewcommand{\arraystretch}{1}\renewcommand{\ci}[1]{{\fontsize{6}{7}\selectfont\color{black!60}[##1]}}%
  \begin{tabular*}{\columnwidth}{@{\hspace{3pt}\extracolsep{\fill}}lccccc@{\hspace{3pt}}}
    \toplinex
    \rowtop  & \multicolumn{3}{c}{\hd{Position}} & \multicolumn{2}{c}{\hd{Rotation}} \\
    \cmidrule[0.35pt](lr){2-4}\cmidrule[0.35pt](lr){5-6}
    \rowbot \hd{Model} & \hd{Error (\%)} & \hd{$R^2$} & \hd{Shuffled} & \hd{Error ($^\circ$)} & \hd{$R^2$} \\
    \midlinex
    \multicolumn{6}{@{}>{\columncolor{headtint}[0pt][0pt]}l@{}}{\bandstrut\hspace{3pt}\hd{FoV 42$^\circ$}} \\
    \pix{} & \hphantom{13.6}\llap{3.3} & \hphantom{90}\llap{90}\,\rlap{\ci{79, 101}}\hphantom{\ci{79, 101}} & \hphantom{$-$135}\llap{$-$78} & \hphantom{1.4}\llap{1.4} & \hphantom{91}\llap{91}\,\rlap{\ci{78, 105}}\hphantom{\ci{78, 105}} \\
    VGGT & \hphantom{13.6}\llap{2.8} & \hphantom{90}\llap{85}\,\rlap{\ci{64, 106}}\hphantom{\ci{79, 101}} & \hphantom{$-$135}\llap{$-$96} & \hphantom{1.4}\llap{0.8} & \hphantom{91}\llap{65}\,\rlap{\ci{54, 75}}\hphantom{\ci{78, 105}} \\
    DA3 & \hphantom{13.6}\llap{4.8} & \hphantom{90}\llap{73}\,\rlap{\ci{50, 95}}\hphantom{\ci{79, 101}} & \hphantom{$-$135}\llap{23} & \hphantom{1.4}\llap{2.3} & \hphantom{91}\llap{76}\,\rlap{\ci{44, 108}}\hphantom{\ci{78, 105}} \\
    MapAnything & \hphantom{13.6}\llap{7.1} & \hphantom{90}\llap{74}\,\rlap{\ci{64, 85}}\hphantom{\ci{79, 101}} & \hphantom{$-$135}\llap{$-$99} & \hphantom{1.4}\llap{2.7} & \hphantom{91}\llap{49}\,\rlap{\ci{13, 85}}\hphantom{\ci{78, 105}} \\
    \addlinespace[2pt]
    \multicolumn{6}{@{}>{\columncolor{headtint}[0pt][0pt]}l@{}}{\bandstrut\hspace{3pt}\hd{FoV 22$^\circ$}} \\
    \pix{} & \hphantom{13.6}\llap{7.0} & \hphantom{90}\llap{87}\,\rlap{\ci{77, 97}}\hphantom{\ci{79, 101}} & \hphantom{$-$135}\llap{$-$45} & \hphantom{1.4}\llap{3.1} & \hphantom{91}\llap{86}\,\rlap{\ci{71, 100}}\hphantom{\ci{78, 105}} \\
    VGGT & \hphantom{13.6}\llap{5.1} & \hphantom{90}\llap{79}\,\rlap{\ci{63, 95}}\hphantom{\ci{79, 101}} & \hphantom{$-$135}\llap{$-$135} & \hphantom{1.4}\llap{1.9} & \hphantom{91}\llap{64}\,\rlap{\ci{28, 99}}\hphantom{\ci{78, 105}} \\
    DA3 & \hphantom{13.6}\llap{9.1} & \hphantom{90}\llap{73}\,\rlap{\ci{54, 93}}\hphantom{\ci{79, 101}} & \hphantom{$-$135}\llap{39} & \hphantom{1.4}\llap{4.6} & \hphantom{91}\llap{77}\,\rlap{\ci{61, 92}}\hphantom{\ci{78, 105}} \\
    \rowbot MapAnything & \hphantom{13.6}\llap{13.6} & \hphantom{90}\llap{80}\,\rlap{\ci{72, 88}}\hphantom{\ci{79, 101}} & \hphantom{$-$135}\llap{$-$71} & \hphantom{1.4}\llap{4.7} & \hphantom{91}\llap{57}\,\rlap{\ci{19, 95}}\hphantom{\ci{78, 105}} \\
    \botlinex
  \end{tabular*}}

\newcommand{\STAimedInput}{%
  \footnotesize\setlength{\tabcolsep}{1.2pt}\tabstyle\renewcommand{\arraystretch}{1}\renewcommand{\ci}[1]{{\fontsize{6}{7}\selectfont\color{black!60}[##1]}}%
  \begin{tabular*}{\columnwidth}{@{\hspace{3pt}\extracolsep{\fill}}lcccc@{\hspace{3pt}}}
    \toplinex
    \rowtop  & \multicolumn{4}{c}{\hd{AUC@5$^\circ$ with input focal lengths}} \\
    \cmidrule[0.35pt](lr){2-5}
    \rowbot \hd{Model} & \hd{none} & \hd{own} & \hd{mean} & \hd{true} \\
    \midlinex
    \multicolumn{5}{@{}>{\columncolor{headtint}[0pt][0pt]}l@{}}{\bandstrut\hspace{3pt}\hd{FoV 42$^\circ$}} \\
    \pix{} & \hphantom{64.0}\llap{64.0} & \hphantom{62.2}\llap{62.2} & \hphantom{80.6}\llap{80.6} & \hphantom{91.8}\llap{91.8} \\
    MapAnything & \hphantom{64.0}\llap{26.6} & \hphantom{62.2}\llap{27.2} & \hphantom{80.6}\llap{45.0} & \hphantom{91.8}\llap{57.1} \\
    \addlinespace[2pt]
    \multicolumn{5}{@{}>{\columncolor{headtint}[0pt][0pt]}l@{}}{\bandstrut\hspace{3pt}\hd{FoV 22$^\circ$}} \\
    \pix{} & \hphantom{64.0}\llap{30.3} & \hphantom{62.2}\llap{31.7} & \hphantom{80.6}\llap{51.0} & \hphantom{91.8}\llap{70.9} \\
    \rowbot MapAnything & \hphantom{64.0}\llap{7.7} & \hphantom{62.2}\llap{7.9} & \hphantom{80.6}\llap{20.1} & \hphantom{91.8}\llap{23.3} \\
    \botlinex
  \end{tabular*}}

\newcommand{\STAimedShape}{%
  \footnotesize\setlength{\tabcolsep}{1.2pt}\tabstyle\renewcommand{\arraystretch}{1}\renewcommand{\ci}[1]{{\fontsize{6}{7}\selectfont\color{black!60}[##1]}}%
  \begin{tabular*}{\columnwidth}{@{\hspace{3pt}\extracolsep{\fill}}lcccc@{\hspace{3pt}}}
    \toplinex
    \rowtop  & \multicolumn{2}{c}{\hd{$R^2$ of the position, 42$^\circ$}} & \multicolumn{2}{c}{\hd{$R^2$ of the position, 22$^\circ$}} \\
    \cmidrule[0.35pt](lr){2-3}\cmidrule[0.35pt](lr){4-5}
    \rowbot \hd{Model} & \hd{Length} & \hd{Shape} & \hd{Length} & \hd{Shape} \\
    \midlinex
    \rowtop \pix{} & \hphantom{92}\llap{92}\,\rlap{\ci{82, 102}}\hphantom{\ci{82, 102}} & \hphantom{84}\llap{84}\,\rlap{\ci{64, 105}}\hphantom{\ci{$-$30, 83}} & \hphantom{88}\llap{88}\,\rlap{\ci{76, 100}}\hphantom{\ci{76, 100}} & \hphantom{85}\llap{85}\,\rlap{\ci{77, 92}}\hphantom{\ci{77, 92}} \\
    VGGT & \hphantom{92}\llap{73}\,\rlap{\ci{60, 87}}\hphantom{\ci{82, 102}} & \hphantom{84}\llap{94}\,\rlap{\ci{69, 119}}\hphantom{\ci{$-$30, 83}} & \hphantom{88}\llap{74}\,\rlap{\ci{53, 96}}\hphantom{\ci{76, 100}} & \hphantom{85}\llap{87}\,\rlap{\ci{79, 96}}\hphantom{\ci{77, 92}} \\
    DA3 & \hphantom{92}\llap{82}\,\rlap{\ci{60, 103}}\hphantom{\ci{82, 102}} & \hphantom{84}\llap{27}\,\rlap{\ci{$-$30, 83}}\hphantom{\ci{$-$30, 83}} & \hphantom{88}\llap{78}\,\rlap{\ci{58, 99}}\hphantom{\ci{76, 100}} & \hphantom{85}\llap{39}\,\rlap{\ci{6, 72}}\hphantom{\ci{77, 92}} \\
    \rowbot MapAnything & \hphantom{92}\llap{63}\,\rlap{\ci{31, 94}}\hphantom{\ci{82, 102}} & \hphantom{84}\llap{82}\,\rlap{\ci{77, 88}}\hphantom{\ci{$-$30, 83}} & \hphantom{88}\llap{73}\,\rlap{\ci{47, 98}}\hphantom{\ci{76, 100}} & \hphantom{85}\llap{85}\,\rlap{\ci{77, 92}}\hphantom{\ci{77, 92}} \\
    \botlinex
  \end{tabular*}}

\newcommand{\STBound}{%
  \footnotesize\setlength{\tabcolsep}{0.8pt}\tabstyle\renewcommand{\arraystretch}{1}\renewcommand{\ci}[1]{{\fontsize{6}{7}\selectfont\color{black!60}[##1]}}%
  \begin{tabular*}{\columnwidth}{@{\hspace{3pt}\extracolsep{\fill}}lcccccc@{\hspace{3pt}}}
    \toplinex
    \rowtop  & \multicolumn{3}{c}{\hd{\pix{}}} & \multicolumn{3}{c}{\hd{MapAnything}} \\
    \cmidrule[0.35pt](lr){2-4}\cmidrule[0.35pt](lr){5-7}
    \rowbot \hd{Image sets} & \hd{none} & \hd{true $f$} & \hd{Reduction} & \hd{none} & \hd{true $f$} & \hd{Reduction} \\
    \midlinex
    \rowtop One point, 42$^\circ$ & \hphantom{14.7}\llap{6.4} & \hphantom{29.8}\llap{2.0} & \hphantom{$-$16}\llap{91}\,\rlap{\ci{86, 96}}\hphantom{\ci{$-$27, $-$4}} & \hphantom{19.2}\llap{19.2} & \hphantom{14.4}\llap{6.9} & \hphantom{87}\llap{87}\,\rlap{\ci{78, 96}}\hphantom{\ci{$-$6, 84}} \\
    One point, 22$^\circ$ & \hphantom{14.7}\llap{14.7} & \hphantom{29.8}\llap{4.3} & \hphantom{$-$16}\llap{91}\,\rlap{\ci{86, 96}}\hphantom{\ci{$-$27, $-$4}} & \hphantom{19.2}\llap{36.4} & \hphantom{14.4}\llap{14.4} & \hphantom{87}\llap{84}\,\rlap{\ci{79, 89}}\hphantom{\ci{$-$6, 84}} \\
    \thinlinex
    ETH3D rig & \hphantom{14.7}\llap{7.0} & \hphantom{29.8}\llap{4.2} & \hphantom{$-$16}\llap{64}\,\rlap{\ci{40, 88}}\hphantom{\ci{$-$27, $-$4}} & \hphantom{19.2}\llap{16.4} & \hphantom{14.4}\llap{12.8} & \hphantom{87}\llap{39}\,\rlap{\ci{$-$6, 84}}\hphantom{\ci{$-$6, 84}} \\
    DTU & \hphantom{14.7}\llap{3.4} & \hphantom{29.8}\llap{1.8} & \hphantom{$-$16}\llap{73}\,\rlap{\ci{65, 80}}\hphantom{\ci{$-$27, $-$4}} & \hphantom{19.2}\llap{17.5} & \hphantom{14.4}\llap{10.6} & \hphantom{87}\llap{64}\,\rlap{\ci{43, 84}}\hphantom{\ci{$-$6, 84}} \\
    ETH3D & \hphantom{14.7}\llap{29.5} & \hphantom{29.8}\llap{29.8} & \hphantom{$-$16}\llap{$-$2}\,\rlap{\ci{$-$88, 84}}\hphantom{\ci{$-$27, $-$4}} & \hphantom{19.2}\llap{33.5} & \hphantom{14.4}\llap{32.9} & \hphantom{87}\llap{3}\,\rlap{\ci{$-$8, 14}}\hphantom{\ci{$-$6, 84}} \\
    TUM RGB-D & \hphantom{14.7}\llap{3.7} & \hphantom{29.8}\llap{3.7} & \hphantom{$-$16}\llap{3}\,\rlap{\ci{$-$31, 38}}\hphantom{\ci{$-$27, $-$4}} & \hphantom{19.2}\llap{10.0} & \hphantom{14.4}\llap{7.7} & \hphantom{87}\llap{40}\,\rlap{\ci{16, 64}}\hphantom{\ci{$-$6, 84}} \\
    \rowbot 7-Scenes & \hphantom{14.7}\llap{17.4} & \hphantom{29.8}\llap{18.7} & \hphantom{$-$16}\llap{$-$16}\,\rlap{\ci{$-$27, $-$4}}\hphantom{\ci{$-$27, $-$4}} & \hphantom{19.2}\llap{23.5} & \hphantom{14.4}\llap{19.2} & \hphantom{87}\llap{33}\,\rlap{\ci{8, 58}}\hphantom{\ci{$-$6, 84}} \\
    \botlinex
  \end{tabular*}}

\newcommand{\STCues}{%
  \footnotesize\setlength{\tabcolsep}{1.5pt}\tabstyle\renewcommand{\arraystretch}{1}\renewcommand{\ci}[1]{{\fontsize{6}{7}\selectfont\color{black!60}[##1]}}%
  \begin{tabular*}{\columnwidth}{@{\hspace{3pt}\extracolsep{\fill}}lcccc@{\hspace{3pt}}}
    \toplinex
    \rowtop  & \multicolumn{4}{c}{\hd{Weight (\%)}} \\
    \cmidrule[0.35pt](lr){2-5}
    \rowbot \hd{Model} & \hd{Multi-view} & \hd{Single-view} & \hd{Neither} & \hd{Lower bound} \\
    \midlinex
    \rowtop \pix{} & \hphantom{78}\llap{78}\,\rlap{\ci{70, 85}}\hphantom{\ci{70, 85}} & \hphantom{101}\llap{18}\,\rlap{\ci{11, 25}}\hphantom{\ci{85, 117}} & \hphantom{$-$6}\llap{5}\,\rlap{\ci{3, 6}}\hphantom{\ci{$-$22, 10}} & \hphantom{$-$1}\llap{66}\,\rlap{\ci{57, 74}}\hphantom{\ci{57, 74}} \\
    VGGT & \hphantom{78}\llap{65}\,\rlap{\ci{59, 71}}\hphantom{\ci{70, 85}} & \hphantom{101}\llap{32}\,\rlap{\ci{23, 42}}\hphantom{\ci{85, 117}} & \hphantom{$-$6}\llap{3}\,\rlap{\ci{$-$3, 8}}\hphantom{\ci{$-$22, 10}} & \hphantom{$-$1}\llap{57}\,\rlap{\ci{53, 62}}\hphantom{\ci{57, 74}} \\
    DA3 & \hphantom{78}\llap{55}\,\rlap{\ci{46, 65}}\hphantom{\ci{70, 85}} & \hphantom{101}\llap{33}\,\rlap{\ci{23, 42}}\hphantom{\ci{85, 117}} & \hphantom{$-$6}\llap{12}\,\rlap{\ci{$-$5, 29}}\hphantom{\ci{$-$22, 10}} & \hphantom{$-$1}\llap{52}\,\rlap{\ci{42, 61}}\hphantom{\ci{57, 74}} \\
    \rowbot MapAnything & \hphantom{78}\llap{5}\,\rlap{\ci{3, 7}}\hphantom{\ci{70, 85}} & \hphantom{101}\llap{101}\,\rlap{\ci{85, 117}}\hphantom{\ci{85, 117}} & \hphantom{$-$6}\llap{$-$6}\,\rlap{\ci{$-$22, 10}}\hphantom{\ci{$-$22, 10}} & \hphantom{$-$1}\llap{$-$1}\,\rlap{\ci{$-$3, 1}}\hphantom{\ci{57, 74}} \\
    \botlinex
  \end{tabular*}}

\newcommand{\STFocalViews}{%
  \footnotesize\setlength{\tabcolsep}{1.5pt}\tabstyle\renewcommand{\arraystretch}{1}\renewcommand{\ci}[1]{{\fontsize{6}{7}\selectfont\color{black!60}[##1]}}%
  \begin{tabular*}{\columnwidth}{@{\hspace{3pt}\extracolsep{\fill}}lccc@{\hspace{3pt}}}
    \toplinex
    \rowtop  & \multicolumn{3}{c}{\hd{Focal length error (\%)}} \\
    \cmidrule[0.35pt](lr){2-4}
    \rowbot \hd{Model} & \hd{1 image} & \hd{+3 uninformative} & \hd{+3 rotated} \\
    \midlinex
    \rowtop \pix{} & \hphantom{12.2}\llap{12.2} & \hphantom{12.1}\llap{12.1} & \hphantom{13.0}\llap{2.8} \\
    VGGT & \hphantom{12.2}\llap{9.3} & \hphantom{12.1}\llap{8.8} & \hphantom{13.0}\llap{2.5} \\
    DA3 & \hphantom{12.2}\llap{16.4} & \hphantom{12.1}\llap{16.0} & \hphantom{13.0}\llap{6.3} \\
    \rowbot MapAnything & \hphantom{12.2}\llap{18.7} & \hphantom{12.1}\llap{16.0} & \hphantom{13.0}\llap{13.0} \\
    \botlinex
  \end{tabular*}}

\newcommand{\STViews}{%
  \footnotesize\setlength{\tabcolsep}{1.5pt}\tabstyle\renewcommand{\arraystretch}{1}\renewcommand{\ci}[1]{{\fontsize{6}{7}\selectfont\color{black!60}[##1]}}%
  \begin{tabular*}{\columnwidth}{@{\hspace{3pt}\extracolsep{\fill}}lccccc@{\hspace{3pt}}}
    \toplinex
    \rowbot \rowtop \hd{Added views} & \hd{9.9$^\circ$} & \hd{5.0$^\circ$} & \hd{2.5$^\circ$} & \hd{1.3$^\circ$} & \hd{0.6$^\circ$} \\
    \midlinex
    \rowtop $\sigma$ (\%) & 0.36 & 0.52 & 0.90 & 1.66 & 3.21 \\
    \addlinespace[2pt]
    \multicolumn{6}{@{}>{\columncolor{headtint}[0pt][0pt]}l@{}}{\bandstrut\hspace{3pt}\hd{\pix{}}} \\
    1 view & \hphantom{75}\llap{75}\,\rlap{\ci{69, 82}}\hphantom{\ci{69, 82}} & \hphantom{59}\llap{59}\,\rlap{\ci{54, 65}}\hphantom{\ci{54, 65}} & \hphantom{34}\llap{34}\,\rlap{\ci{29, 39}}\hphantom{\ci{29, 39}} & \hphantom{13}\llap{13}\,\rlap{\ci{10, 16}}\hphantom{\ci{10, 16}} & \hphantom{13}\llap{3}\,\rlap{\ci{2, 5}}\hphantom{\ci{11, 18}} \\
    3 views & \hphantom{75}\llap{90}\,\rlap{\ci{85, 96}}\hphantom{\ci{69, 82}} & \hphantom{59}\llap{80}\,\rlap{\ci{75, 85}}\hphantom{\ci{54, 65}} & \hphantom{34}\llap{60}\,\rlap{\ci{55, 65}}\hphantom{\ci{29, 39}} & \hphantom{13}\llap{34}\,\rlap{\ci{29, 38}}\hphantom{\ci{10, 16}} & \hphantom{13}\llap{13}\,\rlap{\ci{9, 16}}\hphantom{\ci{11, 18}} \\
    6 views & \hphantom{75}\llap{93}\,\rlap{\ci{89, 98}}\hphantom{\ci{69, 82}} & \hphantom{59}\llap{81}\,\rlap{\ci{77, 86}}\hphantom{\ci{54, 65}} & \hphantom{34}\llap{61}\,\rlap{\ci{57, 66}}\hphantom{\ci{29, 39}} & \hphantom{13}\llap{37}\,\rlap{\ci{32, 41}}\hphantom{\ci{10, 16}} & \hphantom{13}\llap{14}\,\rlap{\ci{11, 18}}\hphantom{\ci{11, 18}} \\
    3$^\ast$ views & \hphantom{75}\llap{89}\,\rlap{\ci{83, 95}}\hphantom{\ci{69, 82}} & \hphantom{59}\llap{77}\,\rlap{\ci{71, 83}}\hphantom{\ci{54, 65}} & \hphantom{34}\llap{58}\,\rlap{\ci{52, 63}}\hphantom{\ci{29, 39}} & \hphantom{13}\llap{33}\,\rlap{\ci{28, 38}}\hphantom{\ci{10, 16}} & \hphantom{13}\llap{12}\,\rlap{\ci{9, 15}}\hphantom{\ci{11, 18}} \\
    \addlinespace[2pt]
    \multicolumn{6}{@{}>{\columncolor{headtint}[0pt][0pt]}l@{}}{\bandstrut\hspace{3pt}\hd{VGGT}} \\
    1 view & \hphantom{75}\llap{62}\,\rlap{\ci{54, 69}}\hphantom{\ci{69, 82}} & \hphantom{59}\llap{50}\,\rlap{\ci{42, 57}}\hphantom{\ci{54, 65}} & \hphantom{34}\llap{29}\,\rlap{\ci{23, 34}}\hphantom{\ci{29, 39}} & \hphantom{13}\llap{11}\,\rlap{\ci{8, 13}}\hphantom{\ci{10, 16}} & \hphantom{13}\llap{3}\,\rlap{\ci{2, 4}}\hphantom{\ci{11, 18}} \\
    3 views & \hphantom{75}\llap{73}\,\rlap{\ci{65, 80}}\hphantom{\ci{69, 82}} & \hphantom{59}\llap{65}\,\rlap{\ci{58, 72}}\hphantom{\ci{54, 65}} & \hphantom{34}\llap{53}\,\rlap{\ci{44, 61}}\hphantom{\ci{29, 39}} & \hphantom{13}\llap{29}\,\rlap{\ci{24, 34}}\hphantom{\ci{10, 16}} & \hphantom{13}\llap{11}\,\rlap{\ci{8, 14}}\hphantom{\ci{11, 18}} \\
    6 views & \hphantom{75}\llap{76}\,\rlap{\ci{69, 82}}\hphantom{\ci{69, 82}} & \hphantom{59}\llap{68}\,\rlap{\ci{61, 75}}\hphantom{\ci{54, 65}} & \hphantom{34}\llap{55}\,\rlap{\ci{47, 63}}\hphantom{\ci{29, 39}} & \hphantom{13}\llap{33}\,\rlap{\ci{27, 39}}\hphantom{\ci{10, 16}} & \hphantom{13}\llap{14}\,\rlap{\ci{10, 17}}\hphantom{\ci{11, 18}} \\
    3$^\ast$ views & \hphantom{75}\llap{72}\,\rlap{\ci{66, 78}}\hphantom{\ci{69, 82}} & \hphantom{59}\llap{64}\,\rlap{\ci{58, 70}}\hphantom{\ci{54, 65}} & \hphantom{34}\llap{51}\,\rlap{\ci{44, 58}}\hphantom{\ci{29, 39}} & \hphantom{13}\llap{28}\,\rlap{\ci{23, 33}}\hphantom{\ci{10, 16}} & \hphantom{13}\llap{10}\,\rlap{\ci{7, 12}}\hphantom{\ci{11, 18}} \\
    \addlinespace[2pt]
    \multicolumn{6}{@{}>{\columncolor{headtint}[0pt][0pt]}l@{}}{\bandstrut\hspace{3pt}\hd{DA3}} \\
    1 view & \hphantom{75}\llap{53}\,\rlap{\ci{42, 64}}\hphantom{\ci{69, 82}} & \hphantom{59}\llap{34}\,\rlap{\ci{26, 43}}\hphantom{\ci{54, 65}} & \hphantom{34}\llap{18}\,\rlap{\ci{12, 23}}\hphantom{\ci{29, 39}} & \hphantom{13}\llap{6}\,\rlap{\ci{3, 9}}\hphantom{\ci{10, 16}} & \hphantom{13}\llap{2}\,\rlap{\ci{0, 3}}\hphantom{\ci{11, 18}} \\
    3 views & \hphantom{75}\llap{72}\,\rlap{\ci{64, 81}}\hphantom{\ci{69, 82}} & \hphantom{59}\llap{58}\,\rlap{\ci{48, 67}}\hphantom{\ci{54, 65}} & \hphantom{34}\llap{38}\,\rlap{\ci{29, 47}}\hphantom{\ci{29, 39}} & \hphantom{13}\llap{17}\,\rlap{\ci{11, 23}}\hphantom{\ci{10, 16}} & \hphantom{13}\llap{6}\,\rlap{\ci{3, 9}}\hphantom{\ci{11, 18}} \\
    6 views & \hphantom{75}\llap{77}\,\rlap{\ci{67, 86}}\hphantom{\ci{69, 82}} & \hphantom{59}\llap{64}\,\rlap{\ci{53, 74}}\hphantom{\ci{54, 65}} & \hphantom{34}\llap{42}\,\rlap{\ci{32, 51}}\hphantom{\ci{29, 39}} & \hphantom{13}\llap{20}\,\rlap{\ci{13, 26}}\hphantom{\ci{10, 16}} & \hphantom{13}\llap{7}\,\rlap{\ci{4, 10}}\hphantom{\ci{11, 18}} \\
    3$^\ast$ views & \hphantom{75}\llap{70}\,\rlap{\ci{61, 78}}\hphantom{\ci{69, 82}} & \hphantom{59}\llap{53}\,\rlap{\ci{43, 62}}\hphantom{\ci{54, 65}} & \hphantom{34}\llap{33}\,\rlap{\ci{27, 40}}\hphantom{\ci{29, 39}} & \hphantom{13}\llap{15}\,\rlap{\ci{12, 19}}\hphantom{\ci{10, 16}} & \hphantom{13}\llap{4}\,\rlap{\ci{2, 7}}\hphantom{\ci{11, 18}} \\
    \addlinespace[2pt]
    \multicolumn{6}{@{}>{\columncolor{headtint}[0pt][0pt]}l@{}}{\bandstrut\hspace{3pt}\hd{MapAnything}} \\
    1 view & \hphantom{75}\llap{9}\,\rlap{\ci{6, 12}}\hphantom{\ci{69, 82}} & \hphantom{59}\llap{3}\,\rlap{\ci{2, 5}}\hphantom{\ci{54, 65}} & \hphantom{34}\llap{1}\,\rlap{\ci{0, 1}}\hphantom{\ci{29, 39}} & \hphantom{13}\llap{0}\,\rlap{\ci{0, 1}}\hphantom{\ci{10, 16}} & \hphantom{13}\llap{0}\,\rlap{\ci{0, 0}}\hphantom{\ci{11, 18}} \\
    3 views & \hphantom{75}\llap{13}\,\rlap{\ci{8, 19}}\hphantom{\ci{69, 82}} & \hphantom{59}\llap{4}\,\rlap{\ci{3, 6}}\hphantom{\ci{54, 65}} & \hphantom{34}\llap{1}\,\rlap{\ci{0, 2}}\hphantom{\ci{29, 39}} & \hphantom{13}\llap{1}\,\rlap{\ci{0, 1}}\hphantom{\ci{10, 16}} & \hphantom{13}\llap{0}\,\rlap{\ci{0, 0}}\hphantom{\ci{11, 18}} \\
    6 views & \hphantom{75}\llap{15}\,\rlap{\ci{9, 21}}\hphantom{\ci{69, 82}} & \hphantom{59}\llap{5}\,\rlap{\ci{3, 7}}\hphantom{\ci{54, 65}} & \hphantom{34}\llap{1}\,\rlap{\ci{0, 2}}\hphantom{\ci{29, 39}} & \hphantom{13}\llap{1}\,\rlap{\ci{0, 1}}\hphantom{\ci{10, 16}} & \hphantom{13}\llap{0}\,\rlap{\ci{0, 1}}\hphantom{\ci{11, 18}} \\
    \rowbot 3$^\ast$ views & \hphantom{75}\llap{13}\,\rlap{\ci{9, 16}}\hphantom{\ci{69, 82}} & \hphantom{59}\llap{5}\,\rlap{\ci{3, 7}}\hphantom{\ci{54, 65}} & \hphantom{34}\llap{1}\,\rlap{\ci{0, 2}}\hphantom{\ci{29, 39}} & \hphantom{13}\llap{0}\,\rlap{\ci{0, 0}}\hphantom{\ci{10, 16}} & \hphantom{13}\llap{0}\,\rlap{\ci{0, 0}}\hphantom{\ci{11, 18}} \\
    \botlinex
  \end{tabular*}}

\newcommand{\STBestPair}{%
  \footnotesize\setlength{\tabcolsep}{1.5pt}\tabstyle\renewcommand{\arraystretch}{1}\renewcommand{\ci}[1]{{\fontsize{6}{7}\selectfont\color{black!60}[##1]}}%
  \begin{tabular*}{\columnwidth}{@{\hspace{3pt}\extracolsep{\fill}}lccccc@{\hspace{3pt}}}
    \toplinex
    \rowtop  &  &  & \multicolumn{3}{c}{\hd{$w$ (\%)}} \\
    \cmidrule[0.35pt](lr){4-6}
    \rowbot \hd{Added views} & \hd{Images} & \hd{Max.\ ($^\circ$)} & \hd{\pix{}} & \hd{VGGT} & \hd{DA3} \\
    \midlinex
    \rowtop 1 view & \hphantom{13}\llap{2} & \hphantom{2.5}\llap{2.5} & \hphantom{35}\llap{35} & \hphantom{30}\llap{30} & \hphantom{17}\llap{17} \\
    6 views, same direction & \hphantom{13}\llap{7} & \hphantom{2.5}\llap{2.5} & \hphantom{35}\llap{40} & \hphantom{30}\llap{35} & \hphantom{17}\llap{23} \\
    1 view, twice the angle & \hphantom{13}\llap{2} & \hphantom{2.5}\llap{5.0} & \hphantom{35}\llap{59} & \hphantom{30}\llap{50} & \hphantom{17}\llap{36} \\
    2 views, opposite directions & \hphantom{13}\llap{3} & \hphantom{2.5}\llap{5.0} & \hphantom{35}\llap{56} & \hphantom{30}\llap{47} & \hphantom{17}\llap{33} \\
    2 opposite, 4 near image 1 & \hphantom{13}\llap{7} & \hphantom{2.5}\llap{5.0} & \hphantom{35}\llap{51} & \hphantom{30}\llap{42} & \hphantom{17}\llap{28} \\
    6 views, all directions & \hphantom{13}\llap{7} & \hphantom{2.5}\llap{5.0} & \hphantom{35}\llap{64} & \hphantom{30}\llap{54} & \hphantom{17}\llap{45} \\
    \rowbot 12 views, all directions & \hphantom{13}\llap{13} & \hphantom{2.5}\llap{5.0} & \hphantom{35}\llap{65} & \hphantom{30}\llap{54} & \hphantom{17}\llap{48} \\
    \botlinex
  \end{tabular*}}

\newcommand{\STBestPairFit}{%
  \footnotesize\setlength{\tabcolsep}{1.5pt}\tabstyle\renewcommand{\arraystretch}{1}\renewcommand{\ci}[1]{{\fontsize{6}{7}\selectfont\color{black!60}[##1]}}%
  \begin{tabular*}{\columnwidth}{@{\hspace{3pt}\extracolsep{\fill}}lccc@{\hspace{3pt}}}
    \toplinex
    \rowtop  & \multicolumn{3}{c}{\hd{RMS error (points)}} \\
    \cmidrule[0.35pt](lr){2-4}
    \rowbot \hd{Weight predicted from} & \hd{\pix{}} & \hd{VGGT} & \hd{DA3} \\
    \midlinex
    \rowtop the widest pair & \hphantom{10.3}\llap{2.9} & \hphantom{16.2}\llap{2.9} & \hphantom{16.1}\llap{3.7} \\
    the widest pair with image 1 & \hphantom{10.3}\llap{10.3} & \hphantom{16.2}\llap{8.0} & \hphantom{16.1}\llap{8.8} \\
    all images & \hphantom{10.3}\llap{10.5} & \hphantom{16.2}\llap{8.0} & \hphantom{16.1}\llap{7.1} \\
    all images, all single-view cues & \hphantom{10.3}\llap{3.8} & \hphantom{16.2}\llap{3.1} & \hphantom{16.1}\llap{3.8} \\
    \rowbot the sum over all pairs & \hphantom{10.3}\llap{20.2} & \hphantom{16.2}\llap{16.2} & \hphantom{16.1}\llap{16.1} \\
    \botlinex
  \end{tabular*}}

\newcommand{\STRealSets}{%
  \footnotesize\renewcommand{\ci}[1]{{\fontsize{6}{7}\selectfont\color{black!60}[##1]}}\setlength{\tabcolsep}{1.2pt}\tabstyle\renewcommand{\arraystretch}{1}
  \begin{tabular*}{\textwidth}{@{\hspace{3pt}\extracolsep{\fill}}lcccccccc@{\hspace{3pt}}}
    \toplinex
    \rowtop  & \multicolumn{3}{c}{\hd{Single-view weight, $n$ images}} &  &  & \multicolumn{3}{c}{\hd{Pose errors}} \\
    \cmidrule[0.35pt](lr){2-4}\cmidrule[0.35pt](lr){7-9}
    \rowbot \hd{Model} & \hd{$n=2$} & \hd{$n=4$} & \hd{$n=8$} & \hd{vs.\ $\sigma$} & \hd{Slope} & \hd{Position} & \hd{$-$ shuffled} & \hd{Rotation} \\
    \midlinex
    \rowtop \pix{} & \hphantom{0.74}\llap{0.74}\,\rlap{\ci{0.65, 0.84}}\hphantom{\ci{0.65, 0.84}} & \hphantom{0.59}\llap{0.59}\,\rlap{\ci{0.47, 0.72}}\hphantom{\ci{0.47, 0.72}} & \hphantom{0.58}\llap{0.58}\,\rlap{\ci{0.42, 0.74}}\hphantom{\ci{0.42, 0.74}} & \hphantom{0.14}\llap{0.14}\,\rlap{\ci{0.09, 0.20}}\hphantom{\ci{$-$0.13, 0.39}} & \hphantom{0.96}\llap{0.96}\,\rlap{\ci{0.74, 1.17}}\hphantom{\ci{0.74, 1.17}} & \hphantom{0.71}\llap{0.71}\,\rlap{\ci{0.63, 0.80}}\hphantom{\ci{0.63, 0.80}} & \hphantom{0.35}\llap{0.35}\,\rlap{\ci{0.25, 0.44}}\hphantom{\ci{0.25, 0.44}} & \hphantom{0.59}\llap{0.59}\,\rlap{\ci{0.50, 0.72}}\hphantom{\ci{0.50, 0.72}} \\
    VGGT & \hphantom{0.74}\llap{0.62}\,\rlap{\ci{0.38, 0.86}}\hphantom{\ci{0.65, 0.84}} & \hphantom{0.59}\llap{0.55}\,\rlap{\ci{0.35, 0.76}}\hphantom{\ci{0.47, 0.72}} & \hphantom{0.58}\llap{0.52}\,\rlap{\ci{0.28, 0.76}}\hphantom{\ci{0.42, 0.74}} & \hphantom{0.14}\llap{0.21}\,\rlap{\ci{0.10, 0.31}}\hphantom{\ci{$-$0.13, 0.39}} & \hphantom{0.96}\llap{1.10}\,\rlap{\ci{0.86, 1.33}}\hphantom{\ci{0.74, 1.17}} & \hphantom{0.71}\llap{0.41}\,\rlap{\ci{0.17, 0.66}}\hphantom{\ci{0.63, 0.80}} & \hphantom{0.35}\llap{0.44}\,\rlap{\ci{0.20, 0.73}}\hphantom{\ci{0.25, 0.44}} & \hphantom{0.59}\llap{0.84}\,\rlap{\ci{0.32, 1.54}}\hphantom{\ci{0.50, 0.72}} \\
    DA3 & \hphantom{0.74}\llap{0.68}\,\rlap{\ci{0.55, 0.81}}\hphantom{\ci{0.65, 0.84}} & \hphantom{0.59}\llap{0.52}\,\rlap{\ci{0.36, 0.69}}\hphantom{\ci{0.47, 0.72}} & \hphantom{0.58}\llap{0.43}\,\rlap{\ci{0.28, 0.59}}\hphantom{\ci{0.42, 0.74}} & \hphantom{0.14}\llap{0.18}\,\rlap{\ci{0.06, 0.30}}\hphantom{\ci{$-$0.13, 0.39}} & \hphantom{0.96}\llap{0.71}\,\rlap{\ci{0.28, 1.14}}\hphantom{\ci{0.74, 1.17}} & \hphantom{0.71}\llap{0.43}\,\rlap{\ci{0.33, 0.53}}\hphantom{\ci{0.63, 0.80}} & \hphantom{0.35}\llap{0.19}\,\rlap{\ci{0.11, 0.29}}\hphantom{\ci{0.25, 0.44}} & \hphantom{0.59}\llap{0.24}\,\rlap{\ci{0.04, 0.48}}\hphantom{\ci{0.50, 0.72}} \\
    \rowbot MapAnything & \hphantom{0.74}\llap{0.71}\,\rlap{\ci{0.37, 1.05}}\hphantom{\ci{0.65, 0.84}} & \hphantom{0.59}\llap{0.70}\,\rlap{\ci{0.33, 1.06}}\hphantom{\ci{0.47, 0.72}} & \hphantom{0.58}\llap{0.64}\,\rlap{\ci{0.21, 1.07}}\hphantom{\ci{0.42, 0.74}} & \hphantom{0.14}\llap{0.13}\,\rlap{\ci{$-$0.13, 0.39}}\hphantom{\ci{$-$0.13, 0.39}} & \hphantom{0.96}\llap{0.66}\,\rlap{\ci{0.49, 0.84}}\hphantom{\ci{0.74, 1.17}} & \hphantom{0.71}\llap{0.49}\,\rlap{\ci{0.42, 0.56}}\hphantom{\ci{0.63, 0.80}} & \hphantom{0.35}\llap{0.28}\,\rlap{\ci{0.17, 0.38}}\hphantom{\ci{0.25, 0.44}} & \hphantom{0.59}\llap{0.13}\,\rlap{\ci{0.02, 0.23}}\hphantom{\ci{0.50, 0.72}} \\
    \botlinex
  \end{tabular*}}

\newcommand{\STFeatures}{%
  \footnotesize\setlength{\tabcolsep}{1.0pt}\tabstyle\renewcommand{\arraystretch}{1}\renewcommand{\ci}[1]{{\fontsize{6}{7}\selectfont\color{black!60}[##1]}}%
  \begin{tabular*}{\columnwidth}{@{\hspace{3pt}\extracolsep{\fill}}lcccccccc@{\hspace{3pt}}}
    \toplinex
    \rowtop  & \multicolumn{4}{c}{\hd{Error in \%, FoV 42$^\circ$}} & \multicolumn{4}{c}{\hd{Error in \%, FoV 22$^\circ$}} \\
    \cmidrule[0.35pt](lr){2-5}\cmidrule[0.35pt](lr){6-9}
    \rowbot \hd{Model} & \hd{Est.} & \hd{Out.} & \hd{Block} & \hd{Alone} & \hd{Est.} & \hd{Out.} & \hd{Block} & \hd{Alone} \\
    \midlinex
    \rowtop \pix{} & \hphantom{2.1}\llap{2.1} & \hphantom{2.1}\llap{2.1} & \hphantom{10.5}\llap{6.2} & \hphantom{12.1}\llap{12.1} & \hphantom{23.5}\llap{23.5} & \hphantom{16.3}\llap{16.3} & \hphantom{11.2}\llap{8.7} & \hphantom{15.0}\llap{15.0} \\
    VGGT & \hphantom{2.1}\llap{2.5} & \hphantom{2.1}\llap{2.2} & \hphantom{10.5}\llap{6.8} & \hphantom{12.1}\llap{12.4} & \hphantom{23.5}\llap{18.9} & \hphantom{16.3}\llap{10.1} & \hphantom{11.2}\llap{7.4} & \hphantom{15.0}\llap{12.0} \\
    DA3 & \hphantom{2.1}\llap{2.7} & \hphantom{2.1}\llap{2.7} & \hphantom{10.5}\llap{9.9} & \hphantom{12.1}\llap{20.9} & \hphantom{23.5}\llap{37.2} & \hphantom{16.3}\llap{15.1} & \hphantom{11.2}\llap{11.2} & \hphantom{15.0}\llap{18.1} \\
    \rowbot MapAnything & \hphantom{2.1}\llap{9.9} & \hphantom{2.1}\llap{9.9} & \hphantom{10.5}\llap{10.5} & \hphantom{12.1}\llap{12.4} & \hphantom{23.5}\llap{61.8} & \hphantom{16.3}\llap{30.7} & \hphantom{11.2}\llap{15.4} & \hphantom{15.0}\llap{19.8} \\
    \botlinex
  \end{tabular*}}

\newcommand{\STFeaturesGain}{%
  \footnotesize\setlength{\tabcolsep}{1.0pt}\tabstyle\renewcommand{\arraystretch}{1}\renewcommand{\ci}[1]{{\fontsize{6}{7}\selectfont\color{black!60}[##1]}}%
  \begin{tabular*}{\columnwidth}{@{\hspace{3pt}\extracolsep{\fill}}lccc@{\hspace{3pt}}}
    \toplinex
    \rowtop  & \multicolumn{3}{c}{\hd{Error relative to the best readout of the outputs (\%)}} \\
    \cmidrule[0.35pt](lr){2-4}
    \rowbot \hd{Model} & \hd{Both, 42$^\circ$ + 22$^\circ$} & \hd{Block, 22$^\circ$} & \hd{Block, 22$^\circ$, wide only} \\
    \midlinex
    \rowtop \pix{} & \hphantom{68}\llap{68}\,\rlap{\ci{61, 76}}\hphantom{\ci{75, 101}} & \hphantom{54}\llap{54}\,\rlap{\ci{48, 60}}\hphantom{\ci{48, 60}} & \hphantom{102}\llap{92}\,\rlap{\ci{74, 113}}\hphantom{\ci{74, 113}} \\
    VGGT & \hphantom{68}\llap{87}\,\rlap{\ci{75, 101}}\hphantom{\ci{75, 101}} & \hphantom{54}\llap{73}\,\rlap{\ci{61, 88}}\hphantom{\ci{48, 60}} & \hphantom{102}\llap{102}\,\rlap{\ci{85, 123}}\hphantom{\ci{74, 113}} \\
    DA3 & \hphantom{68}\llap{77}\,\rlap{\ci{71, 84}}\hphantom{\ci{75, 101}} & \hphantom{54}\llap{74}\,\rlap{\ci{63, 87}}\hphantom{\ci{48, 60}} & \hphantom{102}\llap{86}\,\rlap{\ci{77, 96}}\hphantom{\ci{74, 113}} \\
    \rowbot MapAnything & \hphantom{68}\llap{58}\,\rlap{\ci{51, 65}}\hphantom{\ci{75, 101}} & \hphantom{54}\llap{50}\,\rlap{\ci{42, 59}}\hphantom{\ci{48, 60}} & \hphantom{102}\llap{65}\,\rlap{\ci{61, 70}}\hphantom{\ci{74, 113}} \\
    \botlinex
  \end{tabular*}}

\newcommand{\STResponse}{%
  \footnotesize\setlength{\tabcolsep}{1.5pt}\tabstyle\renewcommand{\arraystretch}{1}\renewcommand{\ci}[1]{{\fontsize{6}{7}\selectfont\color{black!60}[##1]}}%
  \begin{tabular*}{\columnwidth}{@{\hspace{3pt}\extracolsep{\fill}}lccccc@{\hspace{3pt}}}
    \toplinex
    \rowtop  & \multicolumn{2}{c}{\hd{$R^2$, depth map}} &  & \hd{Other} & \hd{$R^2$,} \\
    \cmidrule[0.35pt](lr){2-3}
    \rowbot \hd{Model} & \hd{own} & \hd{other} & \hd{Slope} & \hd{cameras} & \hd{rotation} \\
    \midlinex
    \multicolumn{6}{@{}>{\columncolor{headtint}[0pt][0pt]}l@{}}{\bandstrut\hspace{3pt}\hd{Input focal length $\pm$3\%}} \\
    \pix{} & \hphantom{89}\llap{89}\,\rlap{\ci{87, 91}}\hphantom{\ci{87, 91}} & \hphantom{83}\llap{83} & \hphantom{0.79}\llap{0.79}\,\rlap{\ci{0.77, 0.81}}\hphantom{\ci{0.77, 0.81}} & \hphantom{10}\llap{10} & \hphantom{91}\llap{91}\,\rlap{\ci{89, 94}}\hphantom{\ci{89, 94}} \\
    MapAnything & \hphantom{89}\llap{81}\,\rlap{\ci{75, 87}}\hphantom{\ci{87, 91}} & \hphantom{83}\llap{70} & \hphantom{0.79}\llap{0.73}\,\rlap{\ci{0.70, 0.76}}\hphantom{\ci{0.77, 0.81}} & \hphantom{10}\llap{6} & \hphantom{91}\llap{84}\,\rlap{\ci{79, 89}}\hphantom{\ci{89, 94}} \\
    \addlinespace[2pt]
    \multicolumn{6}{@{}>{\columncolor{headtint}[0pt][0pt]}l@{}}{\bandstrut\hspace{3pt}\hd{Image size $\pm$4\%}} \\
    \pix{} & \hphantom{89}\llap{67}\,\rlap{\ci{59, 75}}\hphantom{\ci{87, 91}} & \hphantom{83}\llap{65} & \hphantom{0.79}\llap{0.82}\,\rlap{\ci{0.76, 0.87}}\hphantom{\ci{0.77, 0.81}} & \hphantom{10}\llap{40} & \hphantom{91}\llap{52}\,\rlap{\ci{42, 61}}\hphantom{\ci{89, 94}} \\
    VGGT & \hphantom{89}\llap{64}\,\rlap{\ci{56, 74}}\hphantom{\ci{87, 91}} & \hphantom{83}\llap{54} & \hphantom{0.79}\llap{0.80}\,\rlap{\ci{0.74, 0.86}}\hphantom{\ci{0.77, 0.81}} & \hphantom{10}\llap{40} & \hphantom{91}\llap{73}\,\rlap{\ci{66, 81}}\hphantom{\ci{89, 94}} \\
    DA3 & \hphantom{89}\llap{83}\,\rlap{\ci{77, 89}}\hphantom{\ci{87, 91}} & \hphantom{83}\llap{75} & \hphantom{0.79}\llap{0.78}\,\rlap{\ci{0.73, 0.83}}\hphantom{\ci{0.77, 0.81}} & \hphantom{10}\llap{11} & \hphantom{91}\llap{37}\,\rlap{\ci{11, 62}}\hphantom{\ci{89, 94}} \\
    \rowbot MapAnything & \hphantom{89}\llap{82}\,\rlap{\ci{77, 86}}\hphantom{\ci{87, 91}} & \hphantom{83}\llap{72} & \hphantom{0.79}\llap{0.94}\,\rlap{\ci{0.91, 0.97}}\hphantom{\ci{0.77, 0.81}} & \hphantom{10}\llap{20} & \hphantom{91}\llap{47}\,\rlap{\ci{29, 64}}\hphantom{\ci{89, 94}} \\
    \botlinex
  \end{tabular*}}

\newcommand{\STResponseMoving}{%
  \footnotesize\setlength{\tabcolsep}{1.5pt}\tabstyle\renewcommand{\arraystretch}{1}\renewcommand{\ci}[1]{{\fontsize{6}{7}\selectfont\color{black!60}[##1]}}%
  \begin{tabular*}{\columnwidth}{@{\hspace{3pt}\extracolsep{\fill}}lccc@{\hspace{3pt}}}
    \toplinex
    \rowtop  & \multicolumn{3}{c}{\hd{$R^2$ of the change in position}} \\
    \cmidrule[0.35pt](lr){2-4}
    \rowbot \hd{Model} & \hd{fixed depth} & \hd{3\% prior} & \hd{free depth} \\
    \midlinex
    \multicolumn{4}{@{}>{\columncolor{headtint}[0pt][0pt]}l@{}}{\bandstrut\hspace{3pt}\hd{Input focal length $\pm$3\%}} \\
    \pix{} & \hphantom{80}\llap{80}\,\rlap{\ci{75, 85}}\hphantom{\ci{$-$24, 107}} & \hphantom{92}\llap{92}\,\rlap{\ci{90, 94}}\hphantom{\ci{$-$25, 108}} & \hphantom{76}\llap{76}\,\rlap{\ci{66, 86}}\hphantom{\ci{$-$36, 105}} \\
    MapAnything & \hphantom{80}\llap{77}\,\rlap{\ci{73, 82}}\hphantom{\ci{$-$24, 107}} & \hphantom{92}\llap{86}\,\rlap{\ci{82, 89}}\hphantom{\ci{$-$25, 108}} & \hphantom{76}\llap{52}\,\rlap{\ci{35, 70}}\hphantom{\ci{$-$36, 105}} \\
    \addlinespace[2pt]
    \multicolumn{4}{@{}>{\columncolor{headtint}[0pt][0pt]}l@{}}{\bandstrut\hspace{3pt}\hd{Image size $\pm$4\%}} \\
    \pix{} & \hphantom{80}\llap{54}\,\rlap{\ci{22, 97}}\hphantom{\ci{$-$24, 107}} & \hphantom{92}\llap{76}\,\rlap{\ci{60, 97}}\hphantom{\ci{$-$25, 108}} & \hphantom{76}\llap{71}\,\rlap{\ci{52, 96}}\hphantom{\ci{$-$36, 105}} \\
    VGGT & \hphantom{80}\llap{37}\,\rlap{\ci{$-$24, 107}}\hphantom{\ci{$-$24, 107}} & \hphantom{92}\llap{38}\,\rlap{\ci{$-$25, 108}}\hphantom{\ci{$-$25, 108}} & \hphantom{76}\llap{30}\,\rlap{\ci{$-$36, 105}}\hphantom{\ci{$-$36, 105}} \\
    DA3 & \hphantom{80}\llap{11}\,\rlap{\ci{$-$71, 97}}\hphantom{\ci{$-$24, 107}} & \hphantom{92}\llap{28}\,\rlap{\ci{$-$45, 104}}\hphantom{\ci{$-$25, 108}} & \hphantom{76}\llap{25}\,\rlap{\ci{$-$46, 100}}\hphantom{\ci{$-$36, 105}} \\
    \rowbot MapAnything & \hphantom{80}\llap{77}\,\rlap{\ci{60, 105}}\hphantom{\ci{$-$24, 107}} & \hphantom{92}\llap{82}\,\rlap{\ci{70, 102}}\hphantom{\ci{$-$25, 108}} & \hphantom{76}\llap{68}\,\rlap{\ci{36, 118}}\hphantom{\ci{$-$36, 105}} \\
    \botlinex
  \end{tabular*}}

\newcommand{\STCrops}{%
  \footnotesize\setlength{\tabcolsep}{1.0pt}\tabstyle\renewcommand{\arraystretch}{1}\renewcommand{\ci}[1]{{\fontsize{6}{7}\selectfont\color{black!60}[##1]}}%
  \begin{tabular*}{\columnwidth}{@{\hspace{3pt}\extracolsep{\fill}}lccc@{\hspace{3pt}}}
    \toplinex
    \rowtop  & \multicolumn{2}{c}{\hd{$R^2$ of the prediction (\%)}} &  \\
    \cmidrule[0.35pt](lr){2-3}
    \rowbot \hd{Model} & \hd{Own depth} & \hd{Other crops} & \hd{Slope} \\
    \midlinex
    \rowtop \pix{} & \hphantom{40}\llap{40}\,\rlap{\ci{9, 71}}\hphantom{\ci{43, 80}} & \hphantom{$-$3}\llap{$-$3}\,\rlap{\ci{$-$59, 68}}\hphantom{\ci{$-$59, 68}} & \hphantom{0.79}\llap{0.79}\,\rlap{\ci{0.50, 1.08}}\hphantom{\ci{0.50, 1.08}} \\
    VGGT & \hphantom{40}\llap{59}\,\rlap{\ci{43, 80}}\hphantom{\ci{43, 80}} & \hphantom{$-$3}\llap{$-$1}\,\rlap{\ci{$-$37, 46}}\hphantom{\ci{$-$59, 68}} & \hphantom{0.79}\llap{1.14}\,\rlap{\ci{0.84, 1.51}}\hphantom{\ci{0.50, 1.08}} \\
    DA3 & \hphantom{40}\llap{52}\,\rlap{\ci{32, 74}}\hphantom{\ci{43, 80}} & \hphantom{$-$3}\llap{26}\,\rlap{\ci{$-$14, 70}}\hphantom{\ci{$-$59, 68}} & \hphantom{0.79}\llap{0.92}\,\rlap{\ci{0.69, 1.17}}\hphantom{\ci{0.50, 1.08}} \\
    \rowbot MapAnything & \hphantom{40}\llap{68}\,\rlap{\ci{43, 94}}\hphantom{\ci{43, 80}} & \hphantom{$-$3}\llap{54}\,\rlap{\ci{30, 79}}\hphantom{\ci{$-$59, 68}} & \hphantom{0.79}\llap{1.00}\,\rlap{\ci{0.92, 1.08}}\hphantom{\ci{0.50, 1.08}} \\
    \botlinex
  \end{tabular*}}

\newcommand{\STCropsError}{%
  \footnotesize\setlength{\tabcolsep}{1.0pt}\tabstyle\renewcommand{\arraystretch}{1}\renewcommand{\ci}[1]{{\fontsize{6}{7}\selectfont\color{black!60}[##1]}}%
  \begin{tabular*}{\columnwidth}{@{\hspace{3pt}\extracolsep{\fill}}lccc@{\hspace{3pt}}}
    \toplinex
    \rowtop  & \multicolumn{2}{c}{\hd{Error reduction (\%)}} &  \\
    \cmidrule[0.35pt](lr){2-3}
    \rowbot \hd{Model} & \hd{vs. other crops} & \hd{vs. flat scene} & \hd{Rank correlation} \\
    \midlinex
    \rowtop \pix{} & \hphantom{42}\llap{42}\,\rlap{\ci{2, 79}}\hphantom{\ci{$-$13, 91}} & \hphantom{21}\llap{21}\,\rlap{\ci{$-$31, 73}}\hphantom{\ci{$-$31, 73}} & \hphantom{$-$0.56}\llap{$-$0.56}\,\rlap{\ci{$-$0.74, $-$0.40}}\hphantom{\ci{$-$0.74, $-$0.40}} \\
    VGGT & \hphantom{42}\llap{59}\,\rlap{\ci{52, 68}}\hphantom{\ci{$-$13, 91}} & \hphantom{21}\llap{49}\,\rlap{\ci{27, 78}}\hphantom{\ci{$-$31, 73}} & \hphantom{$-$0.56}\llap{$-$0.55}\,\rlap{\ci{$-$0.69, $-$0.43}}\hphantom{\ci{$-$0.74, $-$0.40}} \\
    DA3 & \hphantom{42}\llap{35}\,\rlap{\ci{$-$13, 91}}\hphantom{\ci{$-$13, 91}} & \hphantom{21}\llap{34}\,\rlap{\ci{6, 63}}\hphantom{\ci{$-$31, 73}} & \hphantom{$-$0.56}\llap{$-$0.53}\,\rlap{\ci{$-$0.69, $-$0.40}}\hphantom{\ci{$-$0.74, $-$0.40}} \\
    \rowbot MapAnything & \hphantom{42}\llap{31}\,\rlap{\ci{$-$2, 59}}\hphantom{\ci{$-$13, 91}} & \hphantom{21}\llap{47}\,\rlap{\ci{8, 89}}\hphantom{\ci{$-$31, 73}} & \hphantom{$-$0.56}\llap{$-$0.45}\,\rlap{\ci{$-$0.61, $-$0.30}}\hphantom{\ci{$-$0.74, $-$0.40}} \\
    \botlinex
  \end{tabular*}}

\newcommand{\STTold}{%
  \footnotesize\setlength{\tabcolsep}{1.5pt}\tabstyle\renewcommand{\arraystretch}{1}\renewcommand{\ci}[1]{{\fontsize{6}{7}\selectfont\color{black!60}[##1]}}%
  \begin{tabular*}{\columnwidth}{@{\hspace{3pt}\extracolsep{\fill}}lcc@{\hspace{3pt}}}
    \toplinex
    \rowbot \rowtop \hd{Quantity} & \hd{\pix{}} & \hd{MapAnything} \\
    \midlinex
    \multicolumn{3}{@{}>{\columncolor{headtint}[0pt][0pt]}l@{}}{\bandstrut\hspace{3pt}\hd{Moving cameras, bent scene}} \\
    $R^2$ of the change in position (\%) & \hphantom{0.35}\llap{61}\,\rlap{\ci{53, 68}}\hphantom{\ci{0.31, 0.39}} & \hphantom{0.34}\llap{66}\,\rlap{\ci{53, 74}}\hphantom{\ci{0.26, 0.41}} \\
    $R^2$ of the change in rotation (\%) & \hphantom{0.35}\llap{$-$1}\,\rlap{\ci{$-$17, 12}}\hphantom{\ci{0.31, 0.39}} & \hphantom{0.34}\llap{24}\,\rlap{\ci{$-$0, 41}}\hphantom{\ci{0.26, 0.41}} \\
    Slope, scene minus image 1 bent & \hphantom{0.35}\llap{0.35}\,\rlap{\ci{0.31, 0.39}}\hphantom{\ci{0.31, 0.39}} & \hphantom{0.34}\llap{0.34}\,\rlap{\ci{0.26, 0.41}}\hphantom{\ci{0.26, 0.41}} \\
    \addlinespace[2pt]
    \multicolumn{3}{@{}>{\columncolor{headtint}[0pt][0pt]}l@{}}{\bandstrut\hspace{3pt}\hd{Static cameras}} \\
    Motion, scene vs.\ image 1 bent (\%) & \hphantom{0.35}\llap{23}\,\rlap{\ci{17, 32}}\hphantom{\ci{0.31, 0.39}} & \hphantom{0.34}\llap{27}\,\rlap{\ci{22, 35}}\hphantom{\ci{0.26, 0.41}} \\
    Effect of depth variation (slope) & \hphantom{0.35}\llap{0.40}\,\rlap{\ci{0.31, 0.49}}\hphantom{\ci{0.31, 0.39}} & \hphantom{0.34}\llap{0.81}\,\rlap{\ci{0.63, 0.97}}\hphantom{\ci{0.26, 0.41}} \\
    \addlinespace[2pt]
    \multicolumn{3}{@{}>{\columncolor{headtint}[0pt][0pt]}l@{}}{\bandstrut\hspace{3pt}\hd{Longer $f$ with matching image}} \\
    Motion, static cameras (\%) & \hphantom{0.35}\llap{6}\,\rlap{\ci{5, 8}}\hphantom{\ci{0.31, 0.39}} & \hphantom{0.34}\llap{37}\,\rlap{\ci{28, 50}}\hphantom{\ci{0.26, 0.41}} \\
    \rowbot Motion, moving cameras (\%) & \hphantom{0.35}\llap{12}\,\rlap{\ci{11, 15}}\hphantom{\ci{0.31, 0.39}} & \hphantom{0.34}\llap{42}\,\rlap{\ci{36, 50}}\hphantom{\ci{0.26, 0.41}} \\
    \botlinex
  \end{tabular*}}

\newcommand{\STHead}{%
  \footnotesize\setlength{\tabcolsep}{1.5pt}\tabstyle\renewcommand{\arraystretch}{1}\renewcommand{\ci}[1]{{\fontsize{6}{7}\selectfont\color{black!60}[##1]}}%
  \begin{tabular*}{\columnwidth}{@{\hspace{3pt}\extracolsep{\fill}}lcc@{\hspace{3pt}}}
    \toplinex
    \rowbot \rowtop \hd{Quantity (\%)} & \hd{Static camera} & \hd{Moving cameras} \\
    \midlinex
    \rowtop Change of $f$ retained & \hphantom{102.3}\llap{64.6}\,\rlap{\ci{64.2, 65.0}}\hphantom{\ci{100.3, 104.3}} & \hphantom{100.0}\llap{65.0}\,\rlap{\ci{63.4, 66.7}}\hphantom{\ci{100.6, 103.1}} \\
    Predicted translation made & \hphantom{102.3}\llap{$-$2.3}\,\rlap{\ci{$-$2.5, $-$2.1}}\hphantom{\ci{100.3, 104.3}} & \hphantom{100.0}\llap{$-$2.8}\,\rlap{\ci{$-$3.2, $-$2.3}}\hphantom{\ci{100.6, 103.1}} \\
    Rotation error, mean $f$ & \hphantom{102.3}\llap{99.7}\,\rlap{\ci{99.3, 100.1}}\hphantom{\ci{100.3, 104.3}} & \hphantom{100.0}\llap{100.0}\,\rlap{\ci{99.7, 100.3}}\hphantom{\ci{100.6, 103.1}} \\
    \rowbot Rotation error, true $f$ & \hphantom{102.3}\llap{102.3}\,\rlap{\ci{100.3, 104.3}}\hphantom{\ci{100.3, 104.3}} & \hphantom{100.0}\llap{101.8}\,\rlap{\ci{100.6, 103.1}}\hphantom{\ci{100.6, 103.1}} \\
    \botlinex
  \end{tabular*}}

\newcommand{\STHeld}{%
  \footnotesize\setlength{\tabcolsep}{1.0pt}\tabstyle\renewcommand{\arraystretch}{1}\renewcommand{\ci}[1]{{\fontsize{6}{7}\selectfont\color{black!60}[##1]}}%
  \begin{tabular*}{\columnwidth}{@{\hspace{3pt}\extracolsep{\fill}}lcccc@{\hspace{3pt}}}
    \toplinex
    \rowtop  & \multicolumn{2}{c}{\hd{\pix{}}} & \multicolumn{2}{c}{\hd{MapAnything}} \\
    \cmidrule[0.35pt](lr){2-3}\cmidrule[0.35pt](lr){4-5}
    \rowbot \hd{Kept fixed} & \hd{Static} & \hd{Moving} & \hd{Static} & \hd{Moving} \\
    \midlinex
    \multicolumn{5}{@{}>{\columncolor{headtint}[0pt][0pt]}l@{}}{\bandstrut\hspace{3pt}\hd{Longer focal length: change in position (\%)}} \\
    Other images & \hphantom{100}\llap{88}\,\rlap{\ci{85, 90}}\hphantom{\ci{99, 100}} & \hphantom{100}\llap{83}\,\rlap{\ci{81, 84}}\hphantom{\ci{99, 101}} & \hphantom{105}\llap{94}\,\rlap{\ci{93, 95}}\hphantom{\ci{103, 107}} & \hphantom{101}\llap{94}\,\rlap{\ci{93, 94}}\hphantom{\ci{103, 108}} \\
    + their part & \hphantom{100}\llap{88}\,\rlap{\ci{85, 90}}\hphantom{\ci{99, 100}} & \hphantom{100}\llap{82}\,\rlap{\ci{80, 85}}\hphantom{\ci{99, 101}} & \hphantom{105}\llap{88}\,\rlap{\ci{87, 90}}\hphantom{\ci{103, 107}} & \hphantom{101}\llap{85}\,\rlap{\ci{84, 87}}\hphantom{\ci{103, 108}} \\
    + own part & \hphantom{100}\llap{65}\,\rlap{\ci{62, 69}}\hphantom{\ci{99, 100}} & \hphantom{100}\llap{65}\,\rlap{\ci{62, 68}}\hphantom{\ci{99, 101}} & \hphantom{105}\llap{105}\,\rlap{\ci{103, 107}}\hphantom{\ci{103, 107}} & \hphantom{101}\llap{101}\,\rlap{\ci{99, 103}}\hphantom{\ci{103, 108}} \\
    + both parts & \hphantom{100}\llap{63}\,\rlap{\ci{60, 66}}\hphantom{\ci{99, 100}} & \hphantom{100}\llap{70}\,\rlap{\ci{68, 72}}\hphantom{\ci{99, 101}} & \hphantom{105}\llap{95}\,\rlap{\ci{93, 97}}\hphantom{\ci{103, 107}} & \hphantom{101}\llap{92}\,\rlap{\ci{91, 94}}\hphantom{\ci{103, 108}} \\
    \addlinespace[2pt]
    \multicolumn{5}{@{}>{\columncolor{headtint}[0pt][0pt]}l@{}}{\bandstrut\hspace{3pt}\hd{Rotated image: share of its motion followed (\%)}} \\
    Nothing & \hphantom{100}\llap{100}\,\rlap{\ci{99, 100}}\hphantom{\ci{99, 100}} & \hphantom{100}\llap{100}\,\rlap{\ci{99, 101}}\hphantom{\ci{99, 101}} & \hphantom{105}\llap{102}\,\rlap{\ci{101, 104}}\hphantom{\ci{103, 107}} & \hphantom{101}\llap{105}\,\rlap{\ci{103, 108}}\hphantom{\ci{103, 108}} \\
    Other images & \hphantom{100}\llap{96}\,\rlap{\ci{95, 96}}\hphantom{\ci{99, 100}} & \hphantom{100}\llap{94}\,\rlap{\ci{93, 95}}\hphantom{\ci{99, 101}} & \hphantom{105}\llap{103}\,\rlap{\ci{100, 106}}\hphantom{\ci{103, 107}} & \hphantom{101}\llap{106}\,\rlap{\ci{103, 109}}\hphantom{\ci{103, 108}} \\
    \rowbot + their part & \hphantom{100}\llap{61}\,\rlap{\ci{47, 74}}\hphantom{\ci{99, 100}} & \hphantom{100}\llap{54}\,\rlap{\ci{39, 69}}\hphantom{\ci{99, 101}} & \hphantom{105}\llap{46}\,\rlap{\ci{35, 58}}\hphantom{\ci{103, 107}} & \hphantom{101}\llap{58}\,\rlap{\ci{53, 64}}\hphantom{\ci{103, 108}} \\
    \botlinex
  \end{tabular*}}

\newcommand{\STScrambled}{%
  \footnotesize\setlength{\tabcolsep}{1.0pt}\tabstyle\renewcommand{\arraystretch}{1}\renewcommand{\ci}[1]{{\fontsize{5.5}{6.5}\selectfont\color{black!60}[##1]}}%
  \begin{tabular*}{\columnwidth}{@{\hspace{3pt}\extracolsep{\fill}}lcccc@{\hspace{3pt}}}
    \toplinex
    \rowbot \rowtop \hd{Quantity} & \hd{\pix{}} & \hd{VGGT} & \hd{DA3} & \hd{MapAnything} \\
    \midlinex
    \rowtop Depth & \hphantom{$-$15}\llap{3}\,\rlap{\ci{2, 4}}\hphantom{\ci{$-$29, $-$2}} & \hphantom{318}\llap{7}\,\rlap{\ci{4, 12}}\hphantom{\ci{183, 552}} & \hphantom{$-$14}\llap{26}\,\rlap{\ci{17, 40}}\hphantom{\ci{$-$23, $-$4}} & \hphantom{$-$14}\llap{18}\,\rlap{\ci{13, 25}}\hphantom{\ci{$-$75, $-$1}} \\
    Share, control & \hphantom{$-$15}\llap{67}\,\rlap{\ci{$-$8, 142}}\hphantom{\ci{$-$29, $-$2}} & \hphantom{318}\llap{54}\,\rlap{\ci{24, 84}}\hphantom{\ci{183, 552}} & \hphantom{$-$14}\llap{43}\,\rlap{\ci{22, 65}}\hphantom{\ci{$-$23, $-$4}} & \hphantom{$-$14}\llap{43}\,\rlap{\ci{16, 70}}\hphantom{\ci{$-$75, $-$1}} \\
    Share, shuffled & \hphantom{$-$15}\llap{81}\,\rlap{\ci{77, 86}}\hphantom{\ci{$-$29, $-$2}} & \hphantom{318}\llap{69}\,\rlap{\ci{62, 75}}\hphantom{\ci{183, 552}} & \hphantom{$-$14}\llap{86}\,\rlap{\ci{81, 92}}\hphantom{\ci{$-$23, $-$4}} & \hphantom{$-$14}\llap{29}\,\rlap{\ci{16, 41}}\hphantom{\ci{$-$75, $-$1}} \\
    Share, change & \hphantom{$-$15}\llap{14}\,\rlap{\ci{$-$62, 90}}\hphantom{\ci{$-$29, $-$2}} & \hphantom{318}\llap{14}\,\rlap{\ci{$-$19, 47}}\hphantom{\ci{183, 552}} & \hphantom{$-$14}\llap{43}\,\rlap{\ci{20, 66}}\hphantom{\ci{$-$23, $-$4}} & \hphantom{$-$14}\llap{$-$14}\,\rlap{\ci{$-$44, 15}}\hphantom{\ci{$-$75, $-$1}} \\
    $R^2$, position & \hphantom{$-$15}\llap{85}\,\rlap{\ci{80, 89}}\hphantom{\ci{$-$29, $-$2}} & \hphantom{318}\llap{75}\,\rlap{\ci{68, 83}}\hphantom{\ci{183, 552}} & \hphantom{$-$14}\llap{62}\,\rlap{\ci{55, 70}}\hphantom{\ci{$-$23, $-$4}} & \hphantom{$-$14}\llap{23}\,\rlap{\ci{$-$25, 72}}\hphantom{\ci{$-$75, $-$1}} \\
    Control's depth & \hphantom{$-$15}\llap{58}\,\rlap{\ci{33, 83}}\hphantom{\ci{$-$29, $-$2}} & \hphantom{318}\llap{36}\,\rlap{\ci{19, 52}}\hphantom{\ci{183, 552}} & \hphantom{$-$14}\llap{45}\,\rlap{\ci{31, 59}}\hphantom{\ci{$-$23, $-$4}} & \hphantom{$-$14}\llap{$-$38}\,\rlap{\ci{$-$75, $-$1}}\hphantom{\ci{$-$75, $-$1}} \\
    Change of $w$ & \hphantom{$-$15}\llap{$-$15}\,\rlap{\ci{$-$29, $-$2}}\hphantom{\ci{$-$29, $-$2}} & \hphantom{318}\llap{$-$5}\,\rlap{\ci{$-$12, 3}}\hphantom{\ci{183, 552}} & \hphantom{$-$14}\llap{$-$14}\,\rlap{\ci{$-$23, $-$4}}\hphantom{\ci{$-$23, $-$4}} & \hphantom{$-$14}\llap{3}\,\rlap{\ci{0, 6}}\hphantom{\ci{$-$75, $-$1}} \\
    \rowbot Corr.\ error & \hphantom{$-$15}\llap{102}\,\rlap{\ci{78, 134}}\hphantom{\ci{$-$29, $-$2}} & \hphantom{318}\llap{318}\,\rlap{\ci{183, 552}}\hphantom{\ci{183, 552}} & \hphantom{$-$14}\llap{77}\,\rlap{\ci{57, 103}}\hphantom{\ci{$-$23, $-$4}} & \hphantom{$-$14}\llap{238}\,\rlap{\ci{170, 333}}\hphantom{\ci{$-$75, $-$1}} \\
    \botlinex
  \end{tabular*}}

\newcommand{\STPerDataset}{%
  \small\setlength{\tabcolsep}{3.2pt}\tabstyle\renewcommand{\arraystretch}{1}
  \begin{tabular*}{\textwidth}{@{\hspace{3pt}\extracolsep{\fill}}lccccc>{\columncolor{oursblue}}ccccc@{\hspace{3pt}}}
    \toplinex
    \rowtop  & \multicolumn{7}{c}{\hd{AUC@5$^\circ$}} & \multicolumn{3}{c}{\hd{Mean AUC}} \\
    \cmidrule[0.35pt](lr){2-8}\cmidrule[0.35pt](lr){9-11}
    \rowbot \hd{Method} & \hd{ETH3D} & \hd{ETH3D rig} & \hd{DTU} & \hd{TUM RGB-D} & \hd{7-Scenes} & \hd{Mean} & \hd{Gain} & \hd{@1$^\circ$} & \hd{@3$^\circ$} & \hd{@30$^\circ$} \\
    \midlinex
    \multicolumn{11}{@{}>{\columncolor{headtint}[0pt][0pt]}l@{}}{\bandstrut\hspace{3pt}\hd{\pix{}}} \\
    As estimated & \hphantom{67.2}\llap{67.2} & \hphantom{54.5}\llap{54.5} & \hphantom{66.9}\llap{66.9} & \hphantom{67.0}\llap{67.0} & \hphantom{32.0}\llap{32.0} & \hphantom{57.5}\llap{57.5} & \nodata & \hphantom{19.7}\llap{19.7} & \hphantom{43.7}\llap{43.7} & \hphantom{88.4}\llap{88.4} \\
    Closed form & \hphantom{67.2}\llap{69.4} & \hphantom{54.5}\llap{61.6} & \hphantom{66.9}\llap{70.0} & \hphantom{67.0}\llap{68.6} & \hphantom{32.0}\llap{33.9} & \hphantom{57.5}\llap{60.7} & \hphantom{$+$11.4}\llap{\up{$+$3.2}}\,\rlap{\ci{1.7, 4.7}}\hphantom{\ci{$-$1.9, $-$0.8}} & \hphantom{19.7}\llap{\up{22.0}} & \hphantom{43.7}\llap{\up{47.2}} & \hphantom{88.4}\llap{\up{89.3}} \\
    Second pass & \hphantom{67.2}\llap{71.9} & \hphantom{54.5}\llap{66.8} & \hphantom{66.9}\llap{83.0} & \hphantom{67.0}\llap{\best{73.6}} & \hphantom{32.0}\llap{\best{36.0}} & \hphantom{57.5}\llap{66.2} & \hphantom{$+$11.4}\llap{\up{$+$8.7}}\,\rlap{\ci{7.2, 10.2}}\hphantom{\ci{$-$1.9, $-$0.8}} & \hphantom{19.7}\llap{\up{29.7}} & \hphantom{43.7}\llap{\up{54.6}} & \hphantom{88.4}\llap{\up{\best{90.5}}} \\
    BA, individual $f$ & \hphantom{67.2}\llap{68.2} & \hphantom{54.5}\llap{65.1} & \hphantom{66.9}\llap{79.6} & \hphantom{67.0}\llap{56.6} & \hphantom{32.0}\llap{27.3} & \hphantom{57.5}\llap{59.4} & \hphantom{$+$11.4}\llap{$+$1.8}\,\rlap{\ci{$-$0.4, 4.1}}\hphantom{\ci{$-$1.9, $-$0.8}} & \hphantom{19.7}\llap{\up{31.2}} & \hphantom{43.7}\llap{\up{48.9}} & \hphantom{88.4}\llap{\down{87.0}} \\
    BA, shared $f$ & \hphantom{67.2}\llap{73.5} & \hphantom{54.5}\llap{76.7} & \hphantom{66.9}\llap{89.8} & \hphantom{67.0}\llap{61.7} & \hphantom{32.0}\llap{32.3} & \hphantom{57.5}\llap{66.8} & \hphantom{$+$11.4}\llap{\up{$+$9.3}}\,\rlap{\ci{7.3, 11.2}}\hphantom{\ci{$-$1.9, $-$0.8}} & \hphantom{19.7}\llap{\up{41.6}} & \hphantom{43.7}\llap{\up{57.8}} & \hphantom{88.4}\llap{\up{89.6}} \\
    Second pass + BA & \hphantom{67.2}\llap{\best{75.6}} & \hphantom{54.5}\llap{\best{80.0}} & \hphantom{66.9}\llap{\best{92.8}} & \hphantom{67.0}\llap{63.3} & \hphantom{32.0}\llap{32.8} & \hphantom{57.5}\llap{\best{68.9}} & \hphantom{$+$11.4}\llap{\up{$+$11.4}}\,\rlap{\ci{9.6, 13.1}}\hphantom{\ci{$-$1.9, $-$0.8}} & \hphantom{19.7}\llap{\up{\best{43.3}}} & \hphantom{43.7}\llap{\up{\best{60.2}}} & \hphantom{88.4}\llap{\up{90.3}} \\
    \addlinespace[2pt]
    \multicolumn{11}{@{}>{\columncolor{headtint}[0pt][0pt]}l@{}}{\bandstrut\hspace{3pt}\hd{VGGT}} \\
    As estimated & \hphantom{67.2}\llap{54.0} & \hphantom{54.5}\llap{42.1} & \hphantom{66.9}\llap{\best{98.6}} & \hphantom{67.0}\llap{64.9} & \hphantom{32.0}\llap{29.2} & \hphantom{57.5}\llap{57.8} & \nodata & \hphantom{19.7}\llap{32.2} & \hphantom{43.7}\llap{47.8} & \hphantom{88.4}\llap{86.3} \\
    Closed form & \hphantom{67.2}\llap{56.3} & \hphantom{54.5}\llap{50.6} & \hphantom{66.9}\llap{96.3} & \hphantom{67.0}\llap{\best{68.8}} & \hphantom{32.0}\llap{31.5} & \hphantom{57.5}\llap{60.7} & \hphantom{$+$11.4}\llap{\up{$+$2.9}}\,\rlap{\ci{1.4, 4.5}}\hphantom{\ci{$-$1.9, $-$0.8}} & \hphantom{19.7}\llap{32.5} & \hphantom{43.7}\llap{\up{50.7}} & \hphantom{88.4}\llap{\up{87.3}} \\
    BA, individual $f$ & \hphantom{67.2}\llap{61.7} & \hphantom{54.5}\llap{59.2} & \hphantom{66.9}\llap{86.6} & \hphantom{67.0}\llap{55.5} & \hphantom{32.0}\llap{27.1} & \hphantom{57.5}\llap{58.0} & \hphantom{$+$11.4}\llap{$+$0.2}\,\rlap{\ci{$-$2.7, 3.1}}\hphantom{\ci{$-$1.9, $-$0.8}} & \hphantom{19.7}\llap{32.7} & \hphantom{43.7}\llap{48.5} & \hphantom{88.4}\llap{85.1} \\
    BA, shared $f$ & \hphantom{67.2}\llap{\best{66.7}} & \hphantom{54.5}\llap{\best{70.7}} & \hphantom{66.9}\llap{97.7} & \hphantom{67.0}\llap{60.8} & \hphantom{32.0}\llap{\best{31.9}} & \hphantom{57.5}\llap{\best{65.6}} & \hphantom{$+$11.4}\llap{\up{$+$7.8}}\,\rlap{\ci{5.2, 10.4}}\hphantom{\ci{$-$1.9, $-$0.8}} & \hphantom{19.7}\llap{\up{\best{43.1}}} & \hphantom{43.7}\llap{\up{\best{57.5}}} & \hphantom{88.4}\llap{\up{\best{87.9}}} \\
    \addlinespace[2pt]
    \multicolumn{11}{@{}>{\columncolor{headtint}[0pt][0pt]}l@{}}{\bandstrut\hspace{3pt}\hd{DA3}} \\
    As estimated & \hphantom{67.2}\llap{63.9} & \hphantom{54.5}\llap{51.2} & \hphantom{66.9}\llap{77.5} & \hphantom{67.0}\llap{\best{66.2}} & \hphantom{32.0}\llap{31.6} & \hphantom{57.5}\llap{58.1} & \nodata & \hphantom{19.7}\llap{20.8} & \hphantom{43.7}\llap{45.4} & \hphantom{88.4}\llap{87.8} \\
    Closed form & \hphantom{67.2}\llap{64.0} & \hphantom{54.5}\llap{50.3} & \hphantom{66.9}\llap{71.3} & \hphantom{67.0}\llap{\best{66.2}} & \hphantom{32.0}\llap{\best{31.9}} & \hphantom{57.5}\llap{56.7} & \hphantom{$+$11.4}\llap{\down{$-$1.3}}\,\rlap{\ci{$-$1.9, $-$0.8}}\hphantom{\ci{$-$1.9, $-$0.8}} & \hphantom{19.7}\llap{\down{19.4}} & \hphantom{43.7}\llap{\down{43.7}} & \hphantom{88.4}\llap{\down{87.5}} \\
    BA, individual $f$ & \hphantom{67.2}\llap{65.2} & \hphantom{54.5}\llap{64.5} & \hphantom{66.9}\llap{81.0} & \hphantom{67.0}\llap{55.0} & \hphantom{32.0}\llap{26.5} & \hphantom{57.5}\llap{58.4} & \hphantom{$+$11.4}\llap{$+$0.3}\,\rlap{\ci{$-$2.8, 3.5}}\hphantom{\ci{$-$1.9, $-$0.8}} & \hphantom{19.7}\llap{\up{29.9}} & \hphantom{43.7}\llap{48.2} & \hphantom{88.4}\llap{\down{86.2}} \\
    BA, shared $f$ & \hphantom{67.2}\llap{\best{69.5}} & \hphantom{54.5}\llap{\best{75.6}} & \hphantom{66.9}\llap{\best{91.3}} & \hphantom{67.0}\llap{60.0} & \hphantom{32.0}\llap{31.3} & \hphantom{57.5}\llap{\best{65.6}} & \hphantom{$+$11.4}\llap{\up{$+$7.5}}\,\rlap{\ci{5.3, 9.6}}\hphantom{\ci{$-$1.9, $-$0.8}} & \hphantom{19.7}\llap{\up{\best{40.1}}} & \hphantom{43.7}\llap{\up{\best{56.8}}} & \hphantom{88.4}\llap{\up{\best{88.7}}} \\
    \addlinespace[2pt]
    \multicolumn{11}{@{}>{\columncolor{headtint}[0pt][0pt]}l@{}}{\bandstrut\hspace{3pt}\hd{MapAnything}} \\
    As estimated & \hphantom{67.2}\llap{36.6} & \hphantom{54.5}\llap{24.0} & \hphantom{66.9}\llap{14.7} & \hphantom{67.0}\llap{30.2} & \hphantom{32.0}\llap{19.7} & \hphantom{57.5}\llap{25.0} & \nodata & \hphantom{19.7}\llap{2.9} & \hphantom{43.7}\llap{13.9} & \hphantom{88.4}\llap{74.5} \\
    Closed form & \hphantom{67.2}\llap{39.9} & \hphantom{54.5}\llap{25.8} & \hphantom{66.9}\llap{17.8} & \hphantom{67.0}\llap{34.2} & \hphantom{32.0}\llap{21.2} & \hphantom{57.5}\llap{27.8} & \hphantom{$+$11.4}\llap{\up{$+$2.8}}\,\rlap{\ci{1.7, 3.9}}\hphantom{\ci{$-$1.9, $-$0.8}} & \hphantom{19.7}\llap{\up{4.0}} & \hphantom{43.7}\llap{\up{16.0}} & \hphantom{88.4}\llap{\up{77.2}} \\
    Second pass & \hphantom{67.2}\llap{43.5} & \hphantom{54.5}\llap{31.0} & \hphantom{66.9}\llap{21.8} & \hphantom{67.0}\llap{42.2} & \hphantom{32.0}\llap{22.4} & \hphantom{57.5}\llap{32.2} & \hphantom{$+$11.4}\llap{\up{$+$7.2}}\,\rlap{\ci{5.5, 8.9}}\hphantom{\ci{$-$1.9, $-$0.8}} & \hphantom{19.7}\llap{\up{5.4}} & \hphantom{43.7}\llap{\up{19.6}} & \hphantom{88.4}\llap{\up{79.4}} \\
    BA, individual $f$ & \hphantom{67.2}\llap{57.8} & \hphantom{54.5}\llap{55.7} & \hphantom{66.9}\llap{65.7} & \hphantom{67.0}\llap{44.1} & \hphantom{32.0}\llap{24.8} & \hphantom{57.5}\llap{49.6} & \hphantom{$+$11.4}\llap{\up{$+$24.6}}\,\rlap{\ci{20.0, 29.2}}\hphantom{\ci{$-$1.9, $-$0.8}} & \hphantom{19.7}\llap{\up{26.4}} & \hphantom{43.7}\llap{\up{40.1}} & \hphantom{88.4}\llap{\up{82.0}} \\
    BA, shared $f$ & \hphantom{67.2}\llap{62.3} & \hphantom{54.5}\llap{67.6} & \hphantom{66.9}\llap{74.6} & \hphantom{67.0}\llap{49.7} & \hphantom{32.0}\llap{\best{29.3}} & \hphantom{57.5}\llap{56.7} & \hphantom{$+$11.4}\llap{\up{$+$31.7}}\,\rlap{\ci{26.4, 36.9}}\hphantom{\ci{$-$1.9, $-$0.8}} & \hphantom{19.7}\llap{\up{36.5}} & \hphantom{43.7}\llap{\up{48.6}} & \hphantom{88.4}\llap{\up{84.5}} \\
    \rowbot Second pass + BA & \hphantom{67.2}\llap{\best{64.0}} & \hphantom{54.5}\llap{\best{68.1}} & \hphantom{66.9}\llap{\best{77.0}} & \hphantom{67.0}\llap{\best{51.9}} & \hphantom{32.0}\llap{\best{29.3}} & \hphantom{57.5}\llap{\best{58.1}} & \hphantom{$+$11.4}\llap{\up{$+$33.0}}\,\rlap{\ci{28.1, 38.0}}\hphantom{\ci{$-$1.9, $-$0.8}} & \hphantom{19.7}\llap{\up{\best{37.1}}} & \hphantom{43.7}\llap{\up{\best{49.7}}} & \hphantom{88.4}\llap{\up{\best{85.6}}} \\
    \botlinex
  \end{tabular*}}

\newcommand{\STHeldOut}{%
  \small\setlength{\tabcolsep}{3.2pt}\tabstyle\renewcommand{\arraystretch}{1}
  \begin{tabular*}{\textwidth}{@{\hspace{3pt}\extracolsep{\fill}}lcccc>{\columncolor{oursblue}}ccccc@{\hspace{3pt}}}
    \toplinex
    \rowtop  & \multicolumn{6}{c}{\hd{AUC@5$^\circ$, 742 sets}} & \multicolumn{1}{c}{\hd{378 sets}} & \multicolumn{2}{c}{\hd{Mean AUC, 742}} \\
    \cmidrule[0.35pt](lr){2-7}\cmidrule[0.35pt](lr){8-8}\cmidrule[0.35pt](lr){9-10}
    \rowbot \hd{Method} & \hd{ETH3D} & \hd{ETH3D rig} & \hd{DTU} & \hd{7-Scenes} & \hd{Mean} & \hd{Gain} & \hd{Gain} & \hd{@1$^\circ$} & \hd{@3$^\circ$} \\
    \midlinex
    \multicolumn{10}{@{}>{\columncolor{headtint}[0pt][0pt]}l@{}}{\bandstrut\hspace{3pt}\hd{\pix{}}} \\
    As estimated & \hphantom{64.8}\llap{64.8} & \hphantom{41.4}\llap{41.4} & \hphantom{71.1}\llap{71.1} & \hphantom{25.1}\llap{25.1} & \hphantom{50.6}\llap{50.6} & \nodata & \nodata & \hphantom{21.3}\llap{21.3} & \hphantom{39.7}\llap{39.7} \\
    Closed form & \hphantom{64.8}\llap{66.4} & \hphantom{41.4}\llap{45.8} & \hphantom{71.1}\llap{75.6} & \hphantom{25.1}\llap{25.6} & \hphantom{50.6}\llap{53.3} & \hphantom{$+$14.4}\llap{\up{$+$2.8}}\,\rlap{\ci{1.6, 3.9}}\hphantom{\ci{$-$1.3, $-$0.4}} & \hphantom{$+$34.7}\llap{\up{$+$2.5}}\,\rlap{\ci{1.0, 4.0}}\hphantom{\ci{$-$2.7, $-$0.6}} & \hphantom{21.3}\llap{\up{24.4}} & \hphantom{39.7}\llap{\up{42.9}} \\
    Second pass & \hphantom{64.8}\llap{67.8} & \hphantom{41.4}\llap{53.6} & \hphantom{71.1}\llap{84.1} & \hphantom{25.1}\llap{\best{25.7}} & \hphantom{50.6}\llap{57.8} & \hphantom{$+$14.4}\llap{\up{$+$7.2}}\,\rlap{\ci{5.7, 8.7}}\hphantom{\ci{$-$1.3, $-$0.4}} & \hphantom{$+$34.7}\llap{\up{$+$6.8}}\,\rlap{\ci{5.4, 8.2}}\hphantom{\ci{$-$2.7, $-$0.6}} & \hphantom{21.3}\llap{\up{30.0}} & \hphantom{39.7}\llap{\up{48.3}} \\
    BA, shared $f$ & \hphantom{64.8}\llap{70.2} & \hphantom{41.4}\llap{78.9} & \hphantom{71.1}\llap{88.5} & \hphantom{25.1}\llap{22.3} & \hphantom{50.6}\llap{65.0} & \hphantom{$+$14.4}\llap{\up{$+$14.4}}\,\rlap{\ci{8.8, 20.0}}\hphantom{\ci{$-$1.3, $-$0.4}} & \hphantom{$+$34.7}\llap{\up{$+$7.3}}\,\rlap{\ci{4.5, 10.1}}\hphantom{\ci{$-$2.7, $-$0.6}} & \hphantom{21.3}\llap{\up{48.0}} & \hphantom{39.7}\llap{\up{58.6}} \\
    Second pass + BA & \hphantom{64.8}\llap{\best{71.8}} & \hphantom{41.4}\llap{\best{80.9}} & \hphantom{71.1}\llap{\best{91.5}} & \hphantom{25.1}\llap{22.4} & \hphantom{50.6}\llap{\best{66.7}} & \hphantom{$+$14.4}\llap{\up{$+$16.1}}\,\rlap{\ci{10.4, 21.7}}\hphantom{\ci{$-$1.3, $-$0.4}} & \hphantom{$+$34.7}\llap{\up{$+$8.9}}\,\rlap{\ci{6.4, 11.4}}\hphantom{\ci{$-$2.7, $-$0.6}} & \hphantom{21.3}\llap{\up{\best{50.0}}} & \hphantom{39.7}\llap{\up{\best{60.6}}} \\
    \addlinespace[2pt]
    \multicolumn{10}{@{}>{\columncolor{headtint}[0pt][0pt]}l@{}}{\bandstrut\hspace{3pt}\hd{VGGT}} \\
    As estimated & \hphantom{64.8}\llap{46.0} & \hphantom{41.4}\llap{40.0} & \hphantom{71.1}\llap{\best{98.4}} & \hphantom{25.1}\llap{22.8} & \hphantom{50.6}\llap{51.8} & \nodata & \nodata & \hphantom{21.3}\llap{33.8} & \hphantom{39.7}\llap{44.6} \\
    Closed form & \hphantom{64.8}\llap{47.6} & \hphantom{41.4}\llap{45.2} & \hphantom{71.1}\llap{95.8} & \hphantom{25.1}\llap{\best{24.2}} & \hphantom{50.6}\llap{53.2} & \hphantom{$+$14.4}\llap{$+$1.4}\,\rlap{\ci{$-$0.2, 3.0}}\hphantom{\ci{$-$1.3, $-$0.4}} & \hphantom{$+$34.7}\llap{$-$0.6}\,\rlap{\ci{$-$1.6, 0.4}}\hphantom{\ci{$-$2.7, $-$0.6}} & \hphantom{21.3}\llap{\down{32.0}} & \hphantom{39.7}\llap{45.3} \\
    BA, shared $f$ & \hphantom{64.8}\llap{\best{56.5}} & \hphantom{41.4}\llap{\best{77.5}} & \hphantom{71.1}\llap{96.0} & \hphantom{25.1}\llap{21.9} & \hphantom{50.6}\llap{\best{63.0}} & \hphantom{$+$14.4}\llap{\up{$+$11.2}}\,\rlap{\ci{5.4, 17.0}}\hphantom{\ci{$-$1.3, $-$0.4}} & \hphantom{$+$34.7}\llap{\down{$-$1.6}}\,\rlap{\ci{$-$2.7, $-$0.6}}\hphantom{\ci{$-$2.7, $-$0.6}} & \hphantom{21.3}\llap{\up{\best{49.4}}} & \hphantom{39.7}\llap{\up{\best{57.7}}} \\
    \addlinespace[2pt]
    \multicolumn{10}{@{}>{\columncolor{headtint}[0pt][0pt]}l@{}}{\bandstrut\hspace{3pt}\hd{DA3}} \\
    As estimated & \hphantom{64.8}\llap{62.0} & \hphantom{41.4}\llap{40.1} & \hphantom{71.1}\llap{72.8} & \hphantom{25.1}\llap{\best{24.8}} & \hphantom{50.6}\llap{49.9} & \nodata & \nodata & \hphantom{21.3}\llap{18.3} & \hphantom{39.7}\llap{38.8} \\
    Closed form & \hphantom{64.8}\llap{61.9} & \hphantom{41.4}\llap{40.0} & \hphantom{71.1}\llap{69.8} & \hphantom{25.1}\llap{24.6} & \hphantom{50.6}\llap{49.1} & \hphantom{$+$14.4}\llap{\down{$-$0.9}}\,\rlap{\ci{$-$1.3, $-$0.4}}\hphantom{\ci{$-$1.3, $-$0.4}} & \hphantom{$+$34.7}\llap{\down{$-$1.6}}\,\rlap{\ci{$-$2.3, $-$1.0}}\hphantom{\ci{$-$2.7, $-$0.6}} & \hphantom{21.3}\llap{\down{17.2}} & \hphantom{39.7}\llap{\down{37.6}} \\
    BA, shared $f$ & \hphantom{64.8}\llap{\best{68.9}} & \hphantom{41.4}\llap{\best{78.4}} & \hphantom{71.1}\llap{\best{88.3}} & \hphantom{25.1}\llap{22.5} & \hphantom{50.6}\llap{\best{64.5}} & \hphantom{$+$14.4}\llap{\up{$+$14.6}}\,\rlap{\ci{7.1, 22.1}}\hphantom{\ci{$-$1.3, $-$0.4}} & \hphantom{$+$34.7}\llap{\up{$+$6.6}}\,\rlap{\ci{3.9, 9.2}}\hphantom{\ci{$-$2.7, $-$0.6}} & \hphantom{21.3}\llap{\up{\best{46.7}}} & \hphantom{39.7}\llap{\up{\best{57.9}}} \\
    \addlinespace[2pt]
    \multicolumn{10}{@{}>{\columncolor{headtint}[0pt][0pt]}l@{}}{\bandstrut\hspace{3pt}\hd{MapAnything}} \\
    As estimated & \hphantom{64.8}\llap{33.2} & \hphantom{41.4}\llap{22.2} & \hphantom{71.1}\llap{9.0} & \hphantom{25.1}\llap{16.1} & \hphantom{50.6}\llap{20.1} & \nodata & \nodata & \hphantom{21.3}\llap{4.9} & \hphantom{39.7}\llap{12.4} \\
    Closed form & \hphantom{64.8}\llap{36.6} & \hphantom{41.4}\llap{23.2} & \hphantom{71.1}\llap{14.5} & \hphantom{25.1}\llap{17.7} & \hphantom{50.6}\llap{23.0} & \hphantom{$+$14.4}\llap{\up{$+$2.9}}\,\rlap{\ci{1.9, 3.9}}\hphantom{\ci{$-$1.3, $-$0.4}} & \hphantom{$+$34.7}\llap{\up{$+$3.6}}\,\rlap{\ci{1.9, 5.3}}\hphantom{\ci{$-$2.7, $-$0.6}} & \hphantom{21.3}\llap{5.1} & \hphantom{39.7}\llap{\up{14.0}} \\
    Second pass & \hphantom{64.8}\llap{37.8} & \hphantom{41.4}\llap{24.9} & \hphantom{71.1}\llap{17.7} & \hphantom{25.1}\llap{18.7} & \hphantom{50.6}\llap{24.8} & \hphantom{$+$14.4}\llap{\up{$+$4.7}}\,\rlap{\ci{3.0, 6.3}}\hphantom{\ci{$-$1.3, $-$0.4}} & \hphantom{$+$34.7}\llap{\up{$+$5.7}}\,\rlap{\ci{3.6, 7.8}}\hphantom{\ci{$-$2.7, $-$0.6}} & \hphantom{21.3}\llap{\up{5.9}} & \hphantom{39.7}\llap{\up{15.3}} \\
    BA, shared $f$ & \hphantom{64.8}\llap{54.4} & \hphantom{41.4}\llap{\best{75.5}} & \hphantom{71.1}\llap{73.7} & \hphantom{25.1}\llap{20.8} & \hphantom{50.6}\llap{56.1} & \hphantom{$+$14.4}\llap{\up{$+$36.0}}\,\rlap{\ci{30.8, 41.2}}\hphantom{\ci{$-$1.3, $-$0.4}} & \hphantom{$+$34.7}\llap{\up{$+$34.7}}\,\rlap{\ci{29.3, 40.2}}\hphantom{\ci{$-$2.7, $-$0.6}} & \hphantom{21.3}\llap{\up{43.4}} & \hphantom{39.7}\llap{\up{50.7}} \\
    \rowbot Second pass + BA & \hphantom{64.8}\llap{\best{56.9}} & \hphantom{41.4}\llap{\best{75.5}} & \hphantom{71.1}\llap{\best{76.2}} & \hphantom{25.1}\llap{\best{21.3}} & \hphantom{50.6}\llap{\best{57.4}} & \hphantom{$+$14.4}\llap{\up{$+$37.3}}\,\rlap{\ci{31.9, 42.7}}\hphantom{\ci{$-$1.3, $-$0.4}} & \hphantom{$+$34.7}\llap{\up{$+$36.2}}\,\rlap{\ci{30.7, 41.7}}\hphantom{\ci{$-$2.7, $-$0.6}} & \hphantom{21.3}\llap{\up{\best{44.0}}} & \hphantom{39.7}\llap{\up{\best{51.8}}} \\
    \botlinex
  \end{tabular*}}

\newcommand{\STControls}{%
  \small\setlength{\tabcolsep}{2pt}\tabstyle\renewcommand{\arraystretch}{1}
  \begin{tabular*}{\textwidth}{@{\hspace{3pt}\extracolsep{\fill}}lccccccc@{\hspace{3pt}}}
    \toplinex
    \rowtop  & \multicolumn{4}{c}{\hd{Closed form}} & \multicolumn{3}{c}{\hd{Second pass}} \\
    \cmidrule[0.35pt](lr){2-5}\cmidrule[0.35pt](lr){6-8}
    \rowbot \hd{Model} & \hd{Mean $f$} & \hd{Calibrated $f$} & \hd{Other set's mean} & \hd{Reversed sign} & \hd{Mean $f$} & \hd{Calibrated $f$} & \hd{Individual $f$} \\
    \midlinex
    \rowtop \pix{} & \hphantom{$+$3.2}\llap{\up{$+$3.2}}\,\rlap{\ci{1.7, 4.7}}\hphantom{\ci{$-$1.9, $-$0.8}} & \hphantom{$-$1.3}\llap{$-$1.3}\,\rlap{\ci{$-$3.9, 1.4}}\hphantom{\ci{$-$5.7, $-$3.2}} & \hphantom{$-$9.9}\llap{\down{$-$9.9}}\,\rlap{\ci{$-$11.5, $-$8.3}}\hphantom{\ci{$-$11.5, $-$8.3}} & \hphantom{$-$10.7}\llap{\down{$-$10.7}}\,\rlap{\ci{$-$11.8, $-$9.5}}\hphantom{\ci{$-$11.8, $-$9.5}} & \hphantom{$+$8.7}\llap{\up{$+$8.7}}\,\rlap{\ci{7.2, 10.2}}\hphantom{\ci{7.2, 10.2}} & \hphantom{$+$10.8}\llap{\up{$+$10.8}}\,\rlap{\ci{8.9, 12.6}}\hphantom{\ci{8.9, 12.6}} & \hphantom{$+$3.0}\llap{\up{$+$3.0}}\,\rlap{\ci{2.1, 3.9}}\hphantom{\ci{2.1, 3.9}} \\
    VGGT & \hphantom{$+$3.2}\llap{\up{$+$2.9}}\,\rlap{\ci{1.4, 4.5}}\hphantom{\ci{$-$1.9, $-$0.8}} & \hphantom{$-$1.3}\llap{$+$0.5}\,\rlap{\ci{$-$1.1, 2.0}}\hphantom{\ci{$-$5.7, $-$3.2}} & \hphantom{$-$9.9}\llap{\down{$-$8.9}}\,\rlap{\ci{$-$10.8, $-$7.1}}\hphantom{\ci{$-$11.5, $-$8.3}} & \hphantom{$-$10.7}\llap{\down{$-$8.5}}\,\rlap{\ci{$-$9.9, $-$7.2}}\hphantom{\ci{$-$11.8, $-$9.5}} & \nodata & \nodata & \nodata \\
    DA3 & \hphantom{$+$3.2}\llap{\down{$-$1.3}}\,\rlap{\ci{$-$1.9, $-$0.8}}\hphantom{\ci{$-$1.9, $-$0.8}} & \hphantom{$-$1.3}\llap{\down{$-$4.5}}\,\rlap{\ci{$-$5.7, $-$3.2}}\hphantom{\ci{$-$5.7, $-$3.2}} & \hphantom{$-$9.9}\llap{\down{$-$3.8}}\,\rlap{\ci{$-$4.8, $-$2.8}}\hphantom{\ci{$-$11.5, $-$8.3}} & \hphantom{$-$10.7}\llap{\down{$-$2.8}}\,\rlap{\ci{$-$3.3, $-$2.3}}\hphantom{\ci{$-$11.8, $-$9.5}} & \nodata & \nodata & \nodata \\
    \rowbot MapAnything & \hphantom{$+$3.2}\llap{\up{$+$2.8}}\,\rlap{\ci{1.7, 3.9}}\hphantom{\ci{$-$1.9, $-$0.8}} & \hphantom{$-$1.3}\llap{$+$0.8}\,\rlap{\ci{$-$0.5, 2.1}}\hphantom{\ci{$-$5.7, $-$3.2}} & \hphantom{$-$9.9}\llap{\down{$-$5.9}}\,\rlap{\ci{$-$7.3, $-$4.5}}\hphantom{\ci{$-$11.5, $-$8.3}} & \hphantom{$-$10.7}\llap{\down{$-$6.6}}\,\rlap{\ci{$-$7.9, $-$5.3}}\hphantom{\ci{$-$11.8, $-$9.5}} & \hphantom{$+$8.7}\llap{\up{$+$7.2}}\,\rlap{\ci{5.5, 8.9}}\hphantom{\ci{7.2, 10.2}} & \hphantom{$+$10.8}\llap{\up{$+$11.6}}\,\rlap{\ci{9.5, 13.7}}\hphantom{\ci{8.9, 12.6}} & \hphantom{$+$3.0}\llap{\up{$+$1.3}}\,\rlap{\ci{0.3, 2.2}}\hphantom{\ci{2.1, 3.9}} \\
    \botlinex
  \end{tabular*}}

\newcommand{\STStaticPass}{%
  \footnotesize\setlength{\tabcolsep}{1.0pt}\tabstyle\renewcommand{\arraystretch}{1}\renewcommand{\ci}[1]{{\fontsize{6}{7}\selectfont\color{black!60}[##1]}}%
  \begin{tabular*}{\columnwidth}{@{\hspace{3pt}\extracolsep{\fill}}lcccc@{\hspace{3pt}}}
    \toplinex
    \rowtop  &  & \multicolumn{3}{c}{\hd{Second pass, \% of the first}} \\
    \cmidrule[0.35pt](lr){3-5}
    \rowbot \hd{Model} & \hd{First pass} & \hd{Individual $f$} & \hd{Mean $f$} & \hd{True $f$} \\
    \midlinex
    \multicolumn{5}{@{}>{\columncolor{headtint}[0pt][0pt]}l@{}}{\bandstrut\hspace{3pt}\hd{False translation in \% of the scene depth, FoV 42$^\circ$}} \\
    \pix{} & \hphantom{1.5}\llap{1.5} & \hphantom{100}\llap{76}\,\rlap{\ci{71, 80}}\hphantom{\ci{96, 104}} & \hphantom{51}\llap{51}\,\rlap{\ci{45, 58}}\hphantom{\ci{45, 58}} & \hphantom{49}\llap{49}\,\rlap{\ci{44, 55}}\hphantom{\ci{44, 55}} \\
    MapAnything & \hphantom{1.5}\llap{6.7} & \hphantom{100}\llap{92}\,\rlap{\ci{89, 96}}\hphantom{\ci{96, 104}} & \hphantom{51}\llap{43}\,\rlap{\ci{33, 56}}\hphantom{\ci{45, 58}} & \hphantom{49}\llap{33}\,\rlap{\ci{29, 38}}\hphantom{\ci{44, 55}} \\
    \addlinespace[2pt]
    \multicolumn{5}{@{}>{\columncolor{headtint}[0pt][0pt]}l@{}}{\bandstrut\hspace{3pt}\hd{False translation in \% of the scene depth, FoV 22$^\circ$}} \\
    \pix{} & \hphantom{1.5}\llap{1.7} & \hphantom{100}\llap{86}\,\rlap{\ci{82, 90}}\hphantom{\ci{96, 104}} & \hphantom{51}\llap{68}\,\rlap{\ci{62, 75}}\hphantom{\ci{45, 58}} & \hphantom{49}\llap{34}\,\rlap{\ci{28, 41}}\hphantom{\ci{44, 55}} \\
    MapAnything & \hphantom{1.5}\llap{8.9} & \hphantom{100}\llap{100}\,\rlap{\ci{96, 104}}\hphantom{\ci{96, 104}} & \hphantom{51}\llap{67}\,\rlap{\ci{58, 77}}\hphantom{\ci{45, 58}} & \hphantom{49}\llap{31}\,\rlap{\ci{26, 37}}\hphantom{\ci{44, 55}} \\
    \addlinespace[2pt]
    \multicolumn{5}{@{}>{\columncolor{headtint}[0pt][0pt]}l@{}}{\bandstrut\hspace{3pt}\hd{Rotation error in degrees, FoV 42$^\circ$}} \\
    \pix{} & \hphantom{1.5}\llap{0.6} & \hphantom{100}\llap{86}\,\rlap{\ci{78, 95}}\hphantom{\ci{96, 104}} & \hphantom{51}\llap{83}\,\rlap{\ci{74, 92}}\hphantom{\ci{45, 58}} & \hphantom{49}\llap{56}\,\rlap{\ci{49, 64}}\hphantom{\ci{44, 55}} \\
    MapAnything & \hphantom{1.5}\llap{3.1} & \hphantom{100}\llap{90}\,\rlap{\ci{87, 93}}\hphantom{\ci{96, 104}} & \hphantom{51}\llap{84}\,\rlap{\ci{78, 91}}\hphantom{\ci{45, 58}} & \hphantom{49}\llap{37}\,\rlap{\ci{31, 43}}\hphantom{\ci{44, 55}} \\
    \addlinespace[2pt]
    \multicolumn{5}{@{}>{\columncolor{headtint}[0pt][0pt]}l@{}}{\bandstrut\hspace{3pt}\hd{Rotation error in degrees, FoV 22$^\circ$}} \\
    \pix{} & \hphantom{1.5}\llap{1.5} & \hphantom{100}\llap{86}\,\rlap{\ci{83, 89}}\hphantom{\ci{96, 104}} & \hphantom{51}\llap{84}\,\rlap{\ci{81, 87}}\hphantom{\ci{45, 58}} & \hphantom{49}\llap{16}\,\rlap{\ci{14, 19}}\hphantom{\ci{44, 55}} \\
    \rowbot MapAnything & \hphantom{1.5}\llap{4.3} & \hphantom{100}\llap{94}\,\rlap{\ci{93, 96}}\hphantom{\ci{96, 104}} & \hphantom{51}\llap{90}\,\rlap{\ci{87, 93}}\hphantom{\ci{45, 58}} & \hphantom{49}\llap{36}\,\rlap{\ci{32, 40}}\hphantom{\ci{44, 55}} \\
    \botlinex
  \end{tabular*}}

\newcommand{\STKeystone}{%
  \small\setlength{\tabcolsep}{3pt}\tabstyle\renewcommand{\arraystretch}{1}
  \begin{tabular*}{\textwidth}{@{\hspace{3pt}\extracolsep{\fill}}lccccccccc@{\hspace{3pt}}}
    \toplinex
    \rowtop  & \multicolumn{4}{c}{\hd{Mean AUC}} & \multicolumn{5}{c}{\hd{AUC@5$^\circ$ per dataset}} \\
    \cmidrule[0.35pt](lr){2-5}\cmidrule[0.35pt](lr){6-10}
    \rowbot \hd{Method} & \hd{@3$^\circ$} & \hd{@5$^\circ$} & \hd{@30$^\circ$} & \hd{Diff.\ @5$^\circ$} & \hd{ETH3D} & \hd{ETH3D rig} & \hd{DTU} & \hd{TUM RGB-D} & \hd{7-Scenes} \\
    \midlinex
    \rowtop As estimated & \hphantom{44.8}\llap{44.8} & \hphantom{58.8}\llap{58.8} & \hphantom{89.1}\llap{89.1} & \hphantom{$-$9.2}\llap{\down{$-$9.2}}\,\rlap{\ci{$-$12.4, $-$6.0}}\hphantom{\ci{$-$12.4, $-$6.0}} & \hphantom{67.2}\llap{67.2} & \hphantom{54.0}\llap{54.0} & \hphantom{66.9}\llap{66.9} & \hphantom{69.9}\llap{69.9} & \hphantom{35.9}\llap{35.9} \\
    Closed form & \hphantom{44.8}\llap{48.8} & \hphantom{58.8}\llap{62.4} & \hphantom{89.1}\llap{90.1} & \hphantom{$-$9.2}\llap{\down{$-$5.5}}\,\rlap{\ci{$-$8.7, $-$2.4}}\hphantom{\ci{$-$12.4, $-$6.0}} & \hphantom{67.2}\llap{69.4} & \hphantom{54.0}\llap{61.7} & \hphantom{66.9}\llap{69.9} & \hphantom{69.9}\llap{71.6} & \hphantom{35.9}\llap{39.5} \\
    Second pass & \hphantom{44.8}\llap{56.3} & \hphantom{58.8}\llap{68.1} & \hphantom{89.1}\llap{\best{91.3}} & \hphantom{$-$9.2}\llap{$+$0.2}\,\rlap{\ci{$-$2.6, 2.9}}\hphantom{\ci{$-$12.4, $-$6.0}} & \hphantom{67.2}\llap{72.0} & \hphantom{54.0}\llap{68.6} & \hphantom{66.9}\llap{83.0} & \hphantom{69.9}\llap{\best{76.1}} & \hphantom{35.9}\llap{\best{41.1}} \\
    BA & \hphantom{44.8}\llap{58.6} & \hphantom{58.8}\llap{67.7} & \hphantom{89.1}\llap{90.1} & \hphantom{$-$9.2}\llap{$-$0.3}\,\rlap{\ci{$-$3.3, 2.7}}\hphantom{\ci{$-$12.4, $-$6.0}} & \hphantom{67.2}\llap{73.5} & \hphantom{54.0}\llap{78.4} & \hphantom{66.9}\llap{89.8} & \hphantom{69.9}\llap{62.4} & \hphantom{35.9}\llap{34.5} \\
    Second pass + BA & \hphantom{44.8}\llap{\best{60.9}} & \hphantom{58.8}\llap{\best{69.7}} & \hphantom{89.1}\llap{90.7} & \hphantom{$-$9.2}\llap{$+$1.7}\,\rlap{\ci{$-$1.2, 4.7}}\hphantom{\ci{$-$12.4, $-$6.0}} & \hphantom{67.2}\llap{75.6} & \hphantom{54.0}\llap{82.0} & \hphantom{66.9}\llap{\best{92.8}} & \hphantom{69.9}\llap{63.4} & \hphantom{35.9}\llap{34.7} \\
    \rowbot Keystone \citep{keystone} & \hphantom{44.8}\llap{59.3} & \hphantom{58.8}\llap{68.0} & \hphantom{89.1}\llap{90.0} & \nodata & \hphantom{67.2}\llap{\best{80.4}} & \hphantom{54.0}\llap{\best{83.1}} & \hphantom{66.9}\llap{81.4} & \hphantom{69.9}\llap{62.4} & \hphantom{35.9}\llap{32.6} \\
    \botlinex
  \end{tabular*}}

\newcommand{\STVersions}{%
  \footnotesize\setlength{\tabcolsep}{0.4pt}\tabstyle\renewcommand{\arraystretch}{1}\renewcommand{\ci}[1]{{\fontsize{5.5}{6.5}\selectfont\color{black!60}[##1]}}%
  \begin{tabular*}{\columnwidth}{@{\hspace{3pt}\extracolsep{\fill}}lcccc@{\hspace{3pt}}}
    \toplinex
    \rowbot \rowtop \hd{DA3} & \hd{Small} & \hd{Base} & \hd{Large} & \hd{Large 1.1} \\
    \midlinex
    \multicolumn{5}{@{}>{\columncolor{headtint}[0pt][0pt]}l@{}}{\bandstrut\hspace{3pt}\hd{Digital zoom, 414 image pairs}} \\
    Transl. & \hphantom{33}\llap{33}\,\rlap{\ci{24, 41}}\hphantom{\ci{24, 41}} & \hphantom{$-$80}\llap{25}\,\rlap{\ci{16, 35}}\hphantom{\ci{$-$118, $-$37}} & \hphantom{$-$34}\llap{22}\,\rlap{\ci{14, 29}}\hphantom{\ci{$-$83, 18}} & \hphantom{$-$44}\llap{21}\,\rlap{\ci{14, 27}}\hphantom{\ci{$-$93, 7}} \\
    $R^2$ & \hphantom{33}\llap{95}\,\rlap{\ci{94, 96}}\hphantom{\ci{24, 41}} & \hphantom{$-$80}\llap{92}\,\rlap{\ci{88, 96}}\hphantom{\ci{$-$118, $-$37}} & \hphantom{$-$34}\llap{80}\,\rlap{\ci{69, 92}}\hphantom{\ci{$-$83, 18}} & \hphantom{$-$44}\llap{88}\,\rlap{\ci{82, 95}}\hphantom{\ci{$-$93, 7}} \\
    \addlinespace[2pt]
    \multicolumn{5}{@{}>{\columncolor{headtint}[0pt][0pt]}l@{}}{\bandstrut\hspace{3pt}\hd{Rotation, tripod, FoV 42$^\circ$, 480 sets}} \\
    Transl. & 3.9 & \hphantom{$-$80}\llap{2.2}\,\hphantom{\ci{$-$118, $-$37}} & \hphantom{$-$34}\llap{1.5}\,\hphantom{\ci{$-$83, 18}} & \hphantom{$-$44}\llap{1.8}\,\hphantom{\ci{$-$93, 7}} \\
    $R^2$ tr. & \hphantom{33}\llap{37}\,\rlap{\ci{27, 48}}\hphantom{\ci{24, 41}} & \hphantom{$-$80}\llap{$-$80}\,\rlap{\ci{$-$118, $-$37}}\hphantom{\ci{$-$118, $-$37}} & \hphantom{$-$34}\llap{22}\,\rlap{\ci{$-$2, 47}}\hphantom{\ci{$-$83, 18}} & \hphantom{$-$44}\llap{29}\,\rlap{\ci{13, 46}}\hphantom{\ci{$-$93, 7}} \\
    $R^2$ rot. & \hphantom{33}\llap{71}\,\rlap{\ci{59, 83}}\hphantom{\ci{24, 41}} & \hphantom{$-$80}\llap{55}\,\rlap{\ci{42, 68}}\hphantom{\ci{$-$118, $-$37}} & \hphantom{$-$34}\llap{39}\,\rlap{\ci{24, 53}}\hphantom{\ci{$-$83, 18}} & \hphantom{$-$44}\llap{22}\,\rlap{\ci{5, 38}}\hphantom{\ci{$-$93, 7}} \\
    \addlinespace[2pt]
    \multicolumn{5}{@{}>{\columncolor{headtint}[0pt][0pt]}l@{}}{\bandstrut\hspace{3pt}\hd{Rotation, tripod, FoV 22$^\circ$, 822 sets}} \\
    Transl. & 3.8 & \hphantom{$-$80}\llap{5.2}\,\hphantom{\ci{$-$118, $-$37}} & \hphantom{$-$34}\llap{4.2}\,\hphantom{\ci{$-$83, 18}} & \hphantom{$-$44}\llap{5.5}\,\hphantom{\ci{$-$93, 7}} \\
    $R^2$ tr. & \hphantom{33}\llap{31}\,\rlap{\ci{12, 51}}\hphantom{\ci{24, 41}} & \hphantom{$-$80}\llap{27}\,\rlap{\ci{13, 42}}\hphantom{\ci{$-$118, $-$37}} & \hphantom{$-$34}\llap{14}\,\rlap{\ci{$-$9, 40}}\hphantom{\ci{$-$83, 18}} & \hphantom{$-$44}\llap{50}\,\rlap{\ci{40, 61}}\hphantom{\ci{$-$93, 7}} \\
    $R^2$ rot. & \hphantom{33}\llap{68}\,\rlap{\ci{60, 76}}\hphantom{\ci{24, 41}} & \hphantom{$-$80}\llap{37}\,\rlap{\ci{18, 58}}\hphantom{\ci{$-$118, $-$37}} & \hphantom{$-$34}\llap{$-$34}\,\rlap{\ci{$-$83, 18}}\hphantom{\ci{$-$83, 18}} & \hphantom{$-$44}\llap{$-$44}\,\rlap{\ci{$-$93, 7}}\hphantom{\ci{$-$93, 7}} \\
    \addlinespace[2pt]
    \multicolumn{5}{@{}>{\columncolor{headtint}[0pt][0pt]}l@{}}{\bandstrut\hspace{3pt}\hd{Multi-view weight, 66 images}} \\
    Rot.\ 10$^\circ$ & \hphantom{33}\llap{10}\,\rlap{\ci{7, 12}}\hphantom{\ci{24, 41}} & \hphantom{$-$80}\llap{46}\,\rlap{\ci{37, 54}}\hphantom{\ci{$-$118, $-$37}} & \hphantom{$-$34}\llap{70}\,\rlap{\ci{61, 78}}\hphantom{\ci{$-$83, 18}} & \hphantom{$-$44}\llap{72}\,\rlap{\ci{62, 81}}\hphantom{\ci{$-$93, 7}} \\
    Rot.\ 2.5$^\circ$ & \hphantom{33}\llap{2}\,\rlap{\ci{1, 3}}\hphantom{\ci{24, 41}} & \hphantom{$-$80}\llap{8}\,\rlap{\ci{4, 12}}\hphantom{\ci{$-$118, $-$37}} & \hphantom{$-$34}\llap{33}\,\rlap{\ci{27, 40}}\hphantom{\ci{$-$83, 18}} & \hphantom{$-$44}\llap{37}\,\rlap{\ci{31, 43}}\hphantom{\ci{$-$93, 7}} \\
    Rot.\ 0.6$^\circ$ & \hphantom{33}\llap{0}\,\rlap{\ci{$-$1, 1}}\hphantom{\ci{24, 41}} & \hphantom{$-$80}\llap{1}\,\rlap{\ci{$-$1, 2}}\hphantom{\ci{$-$118, $-$37}} & \hphantom{$-$34}\llap{4}\,\rlap{\ci{2, 7}}\hphantom{\ci{$-$83, 18}} & \hphantom{$-$44}\llap{4}\,\rlap{\ci{2, 7}}\hphantom{\ci{$-$93, 7}} \\
    \addlinespace[2pt]
    \multicolumn{5}{@{}>{\columncolor{headtint}[0pt][0pt]}l@{}}{\bandstrut\hspace{3pt}\hd{Closed-form correction, AUC@5$^\circ$, 602 sets}} \\
    AUC & \mbox{25.5} & \mbox{40.5} & \mbox{58.1} & \mbox{58.2} \\
    Change & \mbox{$-$0.5} & \mbox{$-$3.2} & \mbox{$-$1.3} & \mbox{$-$1.0} \\
    \rowbot 95\% interval & {\fontsize{5.5}{6.5}\selectfont\color{black!60}[$-$1.1, 0.2]} & {\fontsize{5.5}{6.5}\selectfont\color{black!60}[$-$4.2, $-$2.2]} & {\fontsize{5.5}{6.5}\selectfont\color{black!60}[$-$1.9, $-$0.8]} & {\fontsize{5.5}{6.5}\selectfont\color{black!60}[$-$1.6, $-$0.4]} \\
    \botlinex
  \end{tabular*}}

\newcommand{\STScale}{%
  \small\setlength{\tabcolsep}{3.4pt}\tabstyle\renewcommand{\arraystretch}{1}
  \begin{tabular*}{\textwidth}{@{\hspace{3pt}\extracolsep{\fill}}lllllllrr@{\hspace{3pt}}}
    \toplinex
    \rowtop  &  &  &  &  &  &  & \multicolumn{2}{c}{\hd{Passes per model}} \\
    \cmidrule[0.35pt](lr){8-9}
    \rowbot \hd{Experiment} & \hd{Dataset} & \hd{Scenes} & \hd{Sets} & \hd{Images} & \hd{Varied} & \hd{Results} & \hd{images only} & \hd{input $f$} \\
    \midlinex
    \rowtop Digital zoom & DIODE & 18 & 414 & 2 & zoom $1.95\times$ & \ref{tab:still}, \ref{tab:s:zoom}, \ref{tab:s:zoomfit} & 1{,}656 & 2{,}484 \\
    Zoom lens & SR-RAW & 41 & 82 & 2 & 24$\to$50, 35$\to$70\,mm & \ref{tab:still}, \ref{tab:s:zoom}, \ref{tab:s:zoomfit} & 532 & 654 \\
    Zoom factor & ETH3D & 11 & 33 images & 2 & zoom $1.25$ to $3\times$ & \ref{tab:s:zoomfactor} & 528 & 792 \\
    Rotation, 42$^\circ$ & DIODE & 18 & 480 & 4 & rotation 14--20$^\circ$ & \ref{tab:still}, \ref{tab:s:rotation} & 1{,}440 & 2{,}400 \\
    Rotation, 22$^\circ$ & DIODE & 18 & 822 & 4 & rotation 2.1$^\circ$, 4.2$^\circ$ & \ref{tab:still}, \ref{tab:s:rotation} & 1{,}233 & 2{,}055 \\
    Rotation, one $f$ & ETH3D & 11 & 1{,}980 & 4 & FoV 49.6, 26, 17.5$^\circ$ & \ref{tab:still}, \ref{tab:s:rotation} & 2{,}970 & 4{,}752 \\
    Moving cameras & ETH3D & 10 & 101 & 4 & FoV 42$^\circ$, 22$^\circ$ & \ref{tab:s:moving} to \ref{tab:s:movingshape} & 1{,}020 & 1{,}632 \\
    \thinlinex
    Cue weights & ETH3D & 11 & 132 images & 4 & $f$ from $0.8F$ to $1.25F$ & \ref{tab:s:cues}, \ref{tab:s:focalviews} & 10{,}296 & 10{,}296 \\
    Cue weights, rotation$^\ast$ & ETH3D & 11 & 66 images & 4 & rotation 0.6--9.9$^\circ$ & \ref{tab:weight}, \ref{tab:s:rotation} & 5{,}940 & 5{,}940 \\
    Cue weights, views & ETH3D & 11 & 33 images & 2, 4, 7 & 1, 3, 6 added views & \ref{tab:s:views} & 2{,}013 & 2{,}013 \\
    Cue weights, pairs$^\dagger$ & ETH3D & 11 & 33 images & 2, 3, 7, 13 & 1 to 12 added views & \ref{tab:s:bestpair}, \ref{tab:s:bestpairfit} & 957 & 957 \\
    Real image sets & five datasets & 51 & 1{,}086 & 2, 4, 8 & images rotated by 180$^\circ$ & \ref{tab:s:realsets} & 10{,}455 & 10{,}455 \\
    Hidden features & two datasets & 29 & 2{,}094 & 1, 4 & FoV 17.5--54$^\circ$ & \ref{tab:s:features}, \ref{tab:s:featuresgain} & 3{,}777 & 3{,}777 \\
    \thinlinex
    Intervention, static & DIODE & 18 & 180 & 4 & $f$ $\pm3\%$, size $\pm4\%$ & \ref{tab:s:response} & 1{,}980 & 3{,}960 \\
    Intervention, moving & five datasets & 46 & 126 & 4 & $f$ $\pm3\%$, size $\pm4\%$ & \ref{tab:s:responsemoving} & 1{,}386 & 2{,}772 \\
    Crops, false motion & ETH3D & 11 & 297 crops & 1, 2 & rotation 5, 10$^\circ$ & \ref{tab:s:crops}, \ref{tab:s:cropserror} & 2{,}673 & 3{,}168 \\
    Given depth, static & DIODE & 18 & 72 & 4 & changed depth maps & \ref{tab:s:told} & -- & 3{,}312 \\
    Given depth, moving & five datasets & 46 & 89 & 4 & changed depth maps & \ref{tab:s:told} & -- & 2{,}848 \\
    Shuffled image blocks & ETH3D & 11 & 66 images & 1, 4 & image content, rotation & \ref{tab:s:scrambled} & 1{,}188 & 1{,}188 \\
    Exchange, static & DIODE & 18 & 72 & 4 & $f$ $+3\%$, rotation & \ref{tab:s:held} & -- & 1{,}800 \\
    Exchange, moving & five datasets & 46 & 89 & 4 & $f$ $+3\%$, rotation & \ref{tab:s:held} & -- & 2{,}225 \\
    Correction, static & DIODE & 18 & 1{,}302 & 4 & shared, own $f$ & \ref{tab:s:staticpass} & -- & 2{,}604 \\
    Correction & five datasets & 66 & 602 & 8 & shared, own, true $f$ & \ref{tab:repair}, \ref{tab:s:perdataset} & 602 & 2{,}408 \\
    Correction, held out & four datasets & 43 & 742 & 8 & shared $f$ & \ref{tab:s:heldout} & 742 & 1{,}484 \\
    \thinlinex
    \rowbot All &  &  &  &  &  &  & 51{,}388 & 75{,}976 \\
    \botlinex
  \end{tabular*}}

\newcommand{\STCriteria}{%
  \footnotesize\setlength{\tabcolsep}{0pt}\tabstyle\renewcommand{\arraystretch}{0.95}%
  \begin{tabular*}{\textwidth}{@{\hspace{3pt}\extracolsep{\fill}}w{l}{\dimexpr\columnwidth-86pt}*{4}{w{c}{20pt}}@{\hspace{3pt}}w{c}{\columnsep}w{l}{\dimexpr\columnwidth-83pt}*{4}{w{c}{20pt}}@{\hspace{3pt}}}
    \toplinex
    \rowbot \rowtop \hd{Criterion} & \hd{$\pi$} & \hd{V} & \hd{D} & \hd{M} &  & \hspace{3pt}\hd{Criterion} & \hd{$\pi$} & \hd{V} & \hd{D} & \hd{M} \\
    \midlinex
    \multicolumn{5}{@{}>{\columncolor{headtint}[0pt][0pt]}l@{}}{\hspace{3pt}\hd{Digital zoom}} &  & \multicolumn{5}{@{}>{\columncolor{headtint}[0pt][0pt]}l@{}}{\hspace{3pt}\hd{Hidden features}} \\
    \smash{forward translation $>0$} & \yes & \yes & \yes & \yes &  & \hspace{3pt}\smash{adds to the outputs, both FoVs} & \yes & \open & \yes & \yes \\
    \smash{$R^2>0$} & \yes & \yes & \yes & \yes &  & \hspace{3pt}\smash{more accurate than outputs, 22$^\circ$} & \yes & \yes & \yes & \yes \\
    \smash{$R^2$ higher than with other depth} & \yes & \yes & \yes & \yes &  & \hspace{3pt}\smash{the same, trained on wide FoVs} & \open & \open & \yes & \yes \\
    \smash{$R^2$ higher than for a constant motion} & \yes & \yes & \yes & \yes &  & \hspace{3pt}\smash{better than shuffled, other set} & \yes & \yes & \yes & \yes \\
    \smash{true $f$ reduces the error} & \yes & \nodata & \nodata & \yes &  & \hspace{3pt}\smash{second pass, 22$^\circ$: both errors smaller} & \yes & \nodata & \nodata & \yes \\
    \smash{reversed order: backward translation} & \yes & \yes & \yes & \yes &  & \multicolumn{5}{@{}>{\columncolor{headtint}[0pt][0pt]}l@{}}{\hspace{3pt}\hd{Real image sets}} \\
    \smash{pair recovers more zoom than single images} & \yes & \yes & \open & \yes &  & \hspace{3pt}\smash{single-view weight $\geq 0.05$ at $n=8$} & \yes & \yes & \yes & \yes \\
    \multicolumn{5}{@{}>{\columncolor{headtint}[0pt][0pt]}l@{}}{\hspace{3pt}\hd{Zoom lens}} &  & \hspace{3pt}\smash{it grows with $\sigma$} & \yes & \yes & \yes & \open \\
    \smash{forward translation $>0$} & \yes & \yes & \yes & \yes &  & \hspace{3pt}\smash{it explains the focal errors} & \yes & \yes & \yes & \yes \\
    \smash{$R^2>0$} & \yes & \yes & \yes & \yes &  & \hspace{3pt}Eq.~\ref{eq:fusion} beats a constant weight & \open & \open & \open & \open \\
    \smash{$R^2$ higher than with other depth} & \open & \open & \open & \yes &  & \hspace{3pt}\smash{focal errors add to the pose errors} & \nodata & \yes & \yes & \yes \\
    \smash{$R^2$ higher than for a constant motion} & \yes & \yes & \open & \open &  & \hspace{3pt}\smash{depth errors add to the pose errors} & \nodata & \open & \open & \open \\
    \smash{true $f$ reduces the error} & \yes & \nodata & \nodata & \yes &  & \multicolumn{5}{@{}>{\columncolor{headtint}[0pt][0pt]}l@{}}{\hspace{3pt}\hd{Intervention, static camera}} \\
    \smash{reversed order: backward translation} & \yes & \yes & \yes & \yes &  & \hspace{3pt}\smash{position: $R^2>0$, input $f$} & \yes & \nodata & \nodata & \yes \\
    \smash{pair recovers more zoom than single images} & \open & \yes & \yes & \yes &  & \hspace{3pt}\smash{position: $R^2>0$, enlarged image} & \yes & \yes & \yes & \yes \\
    \smash{same translation as digital zoom ($\pm$5\%)} & \yes & \yes & \yes & \no &  & \hspace{3pt}\smash{own depth $>$ other, input $f$} & \yes & \nodata & \nodata & \yes \\
    \smash{optical centre moves $<20\%$ of the estimate} & \yes & \yes & \yes & \yes &  & \hspace{3pt}\smash{own depth $>$ other, enlarged image} & \open & \yes & \yes & \yes \\
    \multicolumn{5}{@{}>{\columncolor{headtint}[0pt][0pt]}l@{}}{\hspace{3pt}\hd{Rotation, views of one image, different $f$}} &  & \hspace{3pt}\smash{other cameras move less than a third} & \yes & \nodata & \nodata & \yes \\
    \smash{$R^2>0$} & \yes & \yes & \yes & \yes &  & \hspace{3pt}\smash{rotation: $R^2>0$, all changed} & \yes & \nodata & \nodata & \yes \\
    \smash{$R^2$ higher than with other depth} & \yes & \yes & \yes & \yes &  & \multicolumn{5}{@{}>{\columncolor{headtint}[0pt][0pt]}l@{}}{\hspace{3pt}\hd{Intervention, moving cameras}} \\
    \multicolumn{5}{@{}>{\columncolor{headtint}[0pt][0pt]}l@{}}{\hspace{3pt}\hd{Rotation, views of one image, 26$^\circ$ and 17.5$^\circ$}} &  & \hspace{3pt}\smash{position: $R^2>0$, input $f$} & \yes & \nodata & \nodata & \yes \\
    \smash{translation: $R^2>0$} & \yes & \yes & \yes & \yes &  & \hspace{3pt}\smash{position: $R^2>0$, enlarged image} & \yes & \open & \open & \yes \\
    \smash{closer to own than to other depth} & \yes & \yes & \yes & \yes &  & \hspace{3pt}\smash{3\% prior beats fixed and free depth} & \yes & \nodata & \nodata & \yes \\
    \smash{translation: beats a scaled flat scene} & \yes & \yes & \no & \yes &  & \hspace{3pt}\smash{other cameras move less than a third} & \yes & \nodata & \nodata & \yes \\
    \smash{larger than at 49.6$^\circ$} & \open & \open & \yes & \open &  & \hspace{3pt}\smash{rotation: $R^2>0$, input $f$} & \no & \nodata & \nodata & \no \\
    \smash{$R^2>0$ from image~1 alone} & \yes & \yes & \yes & \nodata &  & \multicolumn{5}{@{}>{\columncolor{headtint}[0pt][0pt]}l@{}}{\hspace{3pt}\hd{Dependence on the depth}} \\
    \smash{rotation error: $R^2>0$} & \open & \yes & \no & \yes &  & \hspace{3pt}\smash{crops: $R^2>0$} & \yes & \yes & \yes & \yes \\
    \smash{rotation error: beats a constant fraction} & \open & \yes & \no & \yes &  & \hspace{3pt}\smash{crops: own depth $>$ other crops} & \yes & \yes & \open & \open \\
    \smash{true $f$ reduces the error} & \yes & \nodata & \nodata & \yes &  & \hspace{3pt}\smash{crops: own depth $>$ scaled flat scene} & \open & \yes & \yes & \yes \\
    \smash{estimated poses fit better than true} & \yes & \open & \yes & \yes &  & \hspace{3pt}\smash{less depth variation, more motion} & \yes & \yes & \yes & \yes \\
    \smash{shared $f$ error: rotation error} & \yes & \yes & \yes & \yes &  & \hspace{3pt}\smash{given depth: position, $R^2>0$} & \yes & \nodata & \nodata & \yes \\
    \smash{individual $f$ errors: forward motion} & \yes & \yes & \no & \yes &  & \hspace{3pt}\smash{given depth: rotation, $R^2>0$} & \open & \nodata & \nodata & \open \\
    \multicolumn{5}{@{}>{\columncolor{headtint}[0pt][0pt]}l@{}}{\hspace{3pt}\hd{Rotation, tripod, 42$^\circ$}} &  & \hspace{3pt}\smash{given depth: slope scene $>$ image 1} & \yes & \nodata & \nodata & \yes \\
    \smash{translation: $R^2>0$} & \yes & \yes & \open & \yes &  & \hspace{3pt}\smash{given depth changes effect of $f$} & \yes & \nodata & \nodata & \yes \\
    \smash{true $f$ reduces the error} & \yes & \nodata & \nodata & \yes &  & \hspace{3pt}\smash{given depth: static camera stays} & \yes & \nodata & \nodata & \open \\
    \smash{estimated poses fit better than true} & \yes & \yes & \open & \yes &  & \hspace{3pt}\smash{matching $f$: static camera stays} & \yes & \nodata & \nodata & \open \\
    \multicolumn{5}{@{}>{\columncolor{headtint}[0pt][0pt]}l@{}}{\hspace{3pt}\hd{Rotation, tripod, 22$^\circ$}} &  & \hspace{3pt}\smash{matching $f$: moving camera stays} & \yes & \nodata & \nodata & \no \\
    \smash{translation: $R^2>0$} & \yes & \yes & \open & \yes &  & \multicolumn{5}{@{}>{\columncolor{headtint}[0pt][0pt]}l@{}}{\hspace{3pt}\hd{Shuffled image blocks}} \\
    \smash{rotation error: $R^2>0$} & \yes & \yes & \open & \yes &  & \hspace{3pt}\smash{estimated depth is flat} & \yes & \yes & \yes & \yes \\
    \smash{rotation error: beats a constant fraction} & \yes & \yes & \no & \yes &  & \hspace{3pt}\smash{motion closer to that of a flat scene} & \open & \open & \yes & \open \\
    \smash{true $f$ reduces the error} & \yes & \nodata & \nodata & \yes &  & \hspace{3pt}\smash{change in position: $R^2>0$} & \yes & \yes & \yes & \open \\
    \smash{estimated poses fit better than true} & \yes & \yes & \yes & \yes &  & \hspace{3pt}\smash{new depth $>$ control's depth} & \yes & \yes & \yes & \no \\
    \smash{shared $f$ error: rotation error} & \yes & \yes & \yes & \yes &  & \hspace{3pt}\smash{multi-view weight falls} & \yes & \open & \yes & \open \\
    \smash{individual $f$ errors: forward motion} & \yes & \open & \no & \yes &  & \hspace{3pt}\smash{correspondence error less than doubled} & \yes & \open & \yes & \open \\
    \multicolumn{5}{@{}>{\columncolor{headtint}[0pt][0pt]}l@{}}{\hspace{3pt}\hd{Moving cameras}} &  & \multicolumn{5}{@{}>{\columncolor{headtint}[0pt][0pt]}l@{}}{\hspace{3pt}\hd{Exchange between the images}} \\
    \smash{position, 42$^\circ$: $R^2>0$, $>$ shuffled} & \yes & \yes & \yes & \yes &  & \hspace{3pt}\smash{longer $f$: $\geq 75\%$ of motion kept} & \yes & \nodata & \nodata & \yes \\
    \smash{position, 22$^\circ$: $R^2>0$, $>$ shuffled} & \yes & \open & \yes & \open &  & \hspace{3pt}\smash{own part matters more than others} & \yes & \nodata & \nodata & \no \\
    \smash{rotation, 42$^\circ$: $R^2>0$, $>$ shuffled} & \open & \yes & \open & \open &  & \hspace{3pt}\smash{rotated image: $\geq 75\%$ kept} & \no & \nodata & \nodata & \no \\
    \smash{rotation, 22$^\circ$: $R^2>0$, $>$ shuffled} & \yes & \open & \yes & \open &  & \multicolumn{5}{@{}>{\columncolor{headtint}[0pt][0pt]}l@{}}{\hspace{3pt}\hd{Correction}} \\
    \smash{estimated poses fit better than true} & \yes & \yes & \yes & \yes &  & \hspace{3pt}\smash{closed form: gain $>0$} & \nodata & \yes & \no & \yes \\
    \smash{second pass: gain $>0$} & \yes & \nodata & \nodata & \yes &  & \hspace{3pt}\smash{reversed sign, other set: AUC falls} & \nodata & \yes & \yes & \yes \\
    \smash{second pass: mean $>$ individual $f$} & \yes & \nodata & \nodata & \yes &  & \hspace{3pt}\smash{second pass: gain $>0$} & \yes & \nodata & \nodata & \yes \\
    \multicolumn{5}{@{}>{\columncolor{headtint}[0pt][0pt]}l@{}}{\hspace{3pt}\hd{Origin of the focal length}} &  & \hspace{3pt}\smash{second pass: mean $>$ individual $f$} & \yes & \nodata & \nodata & \yes \\
    \smash{a mixture of both cues} & \yes & \yes & \yes & \no &  & \multicolumn{5}{@{}>{\columncolor{headtint}[0pt][0pt]}l@{}}{\hspace{3pt}\hd{Correction, static camera}} \\
    \smash{$w$ falls by $\geq 0.2$ at small rotations} & \yes & \yes & \yes & \no &  & \hspace{3pt}\smash{translation, 42$^\circ$: smaller} & \yes & \nodata & \nodata & \yes \\
    Eq.~\ref{eq:fusion} within 0.10 at all rotations & \yes & \open & \yes & \open &  & \hspace{3pt}\smash{translation, 22$^\circ$: smaller} & \yes & \nodata & \nodata & \yes \\
    \smash{pairs without image 1 count} & \yes & \yes & \yes & \nodata &  & \hspace{3pt}\smash{rotation, 42$^\circ$: smaller} & \yes & \nodata & \nodata & \yes \\
    \smash{12 views add $<50\%$ of prediction} & \yes & \yes & \yes & \nodata &  & \hspace{3pt}\smash{rotation, 22$^\circ$: smaller} & \yes & \nodata & \nodata & \yes \\
    \smash{widest pair predicts $w$ best of four} & \yes & \yes & \yes & \nodata &  & \hspace{3pt}\smash{mean better than individual $f$} & \yes & \nodata & \nodata & \yes \\
    \smash{widest pair better than averaged cues} & \open & \open & \open & \nodata &  & \multicolumn{5}{@{}>{\columncolor{headtint}[0pt][0pt]}l@{}}{\hspace{3pt}\hd{Correction, held-out sets}} \\
    \smash{more views in the same range add $<50\%$} & \yes & \yes & \open & \nodata &  & \hspace{3pt}\smash{closed form: gain $>0$} & \yes & \open & \no & \yes \\
    \smash{near-duplicate views lower $w$} & \yes & \yes & \yes & \nodata &  & \hspace{3pt}\smash{second pass: gain $>0$} & \yes & \nodata & \nodata & \yes \\
    \rowbot \smash{$w$ follows the precision, not the motion} & \yes & \yes & \yes & \nodata &  & \hspace{3pt}\smash{second pass: gain $>$ closed form} & \yes & \nodata & \nodata & \yes \\
    \botlinex
  \end{tabular*}}